\documentclass[10pt,twocolumn,letterpaper]{article}

\usepackage[pagenumbers]{cvpr} 

\usepackage{array}
\definecolor{cvprblue}{rgb}{0.21,0.49,0.74}
\usepackage[pagebackref,breaklinks,colorlinks,allcolors=cvprblue]{hyperref}
\usepackage{subcaption}

\def\confName{CVPR}
\def\confYear{2027}

\title{GeoSeek: Are We Ready for Planetary-Scale Earth Observation?}

\author{
Mario Markov$^{1, \dagger}$ \,\,\,
Stefan Maria Ailuro$^{1}$ \,\,\,
Aman Verma$^{1,2}$ \,\,\,
Luc Van Gool$^{1}$ \,\,\,
Danda Pani Paudel$^{1}$
\\
$^{1}$ INSAIT, Sofia University ``St. Kliment Ohridski'' $\quad$
$^{2}$ Indian Institute of Technology Bombay\\
{$^{\dagger}$ \tt\small mario.markov@insait.ai}\\
}

\begin{document}
\twocolumn[{%
\renewcommand\twocolumn[1][]{#1}%
\maketitle
\begin{center}
\vspace{-7mm}
    \includegraphics[width=\linewidth]{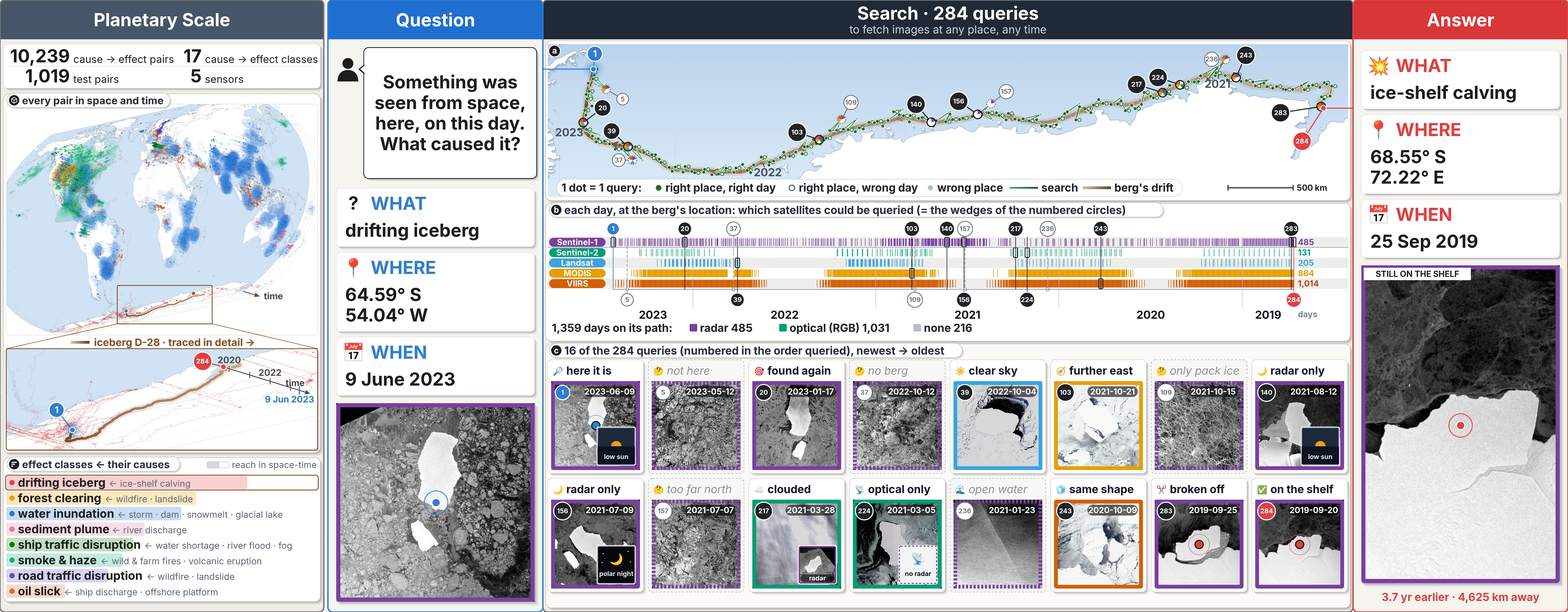}
    \captionof{figure}{GeoSeek at a glance. \textbf{Planetary scale}: the 10{,}239 cause--effect pairs of 17 classes in space and time, with the median delay and distance between cause and effect per class. \textbf{Question}: a solver is given an effect, here a drifting iceberg, at a place and on a day, and is asked what caused it (coordinates and dates are shown for the reader; the solver sees neither). \textbf{Search}: an example of 284 image requests that follow the iceberg back along its drift~(a), choosing among the sensors that imaged it on each day~(b), through cloud, polar night and pack ice~(c). \textbf{Answer}: the type, place and day of the cause, here the calving from an ice shelf 3.7 years earlier and 4{,}625\,km away. Finding a cause is a long, guided search across space, time and sensors, not the reading of a single image.}
    \label{fig:teaser}
\end{center}%
}]
\begin{abstract}
The Earth is a connected system: what is observed in one place is often shaped by events far away, days, months or years before. Satellites have recorded the planet for decades, but tracing these long-range links through their archives is still done by experts searching them manually, one incident at a time. We call this \emph{planetary search}: answering questions about events on Earth by searching its observation archives and \emph{reasoning} about where, when, and with which sensor to look. The records exist, but they are incomplete and heterogeneous; we locate, link and verify the events of 57 sources into 10{,}239 cause--effect pairs, spanning 8 effects and 17 cause types. Each event is tracked in space and time and each link attributed by its source or reliably verified. On this foundation, we define the GeoSeek task: given an observed effect, locate its cause. The GeoSeek benchmark evaluates solvers on the GeoSeek task over a test set of 1{,}019 pairs reviewed by two independent reviewers, in an interactive environment that serves the live archives of five satellite sensors. We evaluate a broad range of open and proprietary vision--language models alongside non-expert human solvers solve the same, and provide valuable insights regarding behaviors, challenges, and opportunities. Our dataset and benchmark is available at \url{https://github.com/insait-institute/GeoSeek-interface}.
\end{abstract}

\vspace{-5mm}
\section{Introduction}
\label{sec:intro}


On 26 August 2026, Nepal's Trishuli river rose by as much as nine meters in half an hour, on a day without heavy rain~\cite{ktmpost2026avalanche,colucci2026flood}. The flood swept away roads, bridges and hydropower plants along the Bhote Koshi--Trishuli valley; two weeks later, 1{,}377 people had been confirmed dead and 5{,}130 were still missing~\cite{nepalnews2026toll}. Nothing at the river explained it. The cause lay upstream, near the border with Tibet: satellite observations showed that an ice and rock avalanche had fallen into the Lhende Khola, a tributary, dammed it, and that the dam had burst~\cite{colucci2026flood}. The evidence was in the satellite archives. Finding it meant knowing where to look, when, and with which sensor.

Questions like this are asked thousands of times a year. Natural disasters alone killed about 17,200 people in 2025 and caused \$224 billion in losses~\cite{munichre2026natcat}, and behind each of them stands the same work: tracing what happened, where it began and why. Much of that work is done by people reading satellite images. In 2024 the nine Volcanic Ash Advisory Centres issued 14,160 advisories on 1,460 ash events~\cite{icao2025vaac}, the International Charter: Space and Major Disasters was activated for 85 disasters~\cite{charter2025report}, and analysts at NOAA drew the day's smoke plumes over North America, as they have every day for two decades~\cite{noaa_hms}. The imagery they rely on is not the scarce resource. Governments invest heavily in it, the European Union alone committing \texteuro5.4 billion to its Copernicus Earth observation programme for 2021--2027~\cite{eu2021space}, and public satellites now image every place on Earth every few days~\cite{torres2012sentinel1,drusch2012sentinel2,roy2014landsat8,masek2020landsat9}. The bottleneck is the expert attention needed to search them.

These works offer many valuable records, yet they are not suitable for machine learning or visual reasoning. Reports describe one incident at a time, in text, maps and bulletins written for people. A smoke analysis does not say which fire made the plume, and a flood report rarely says where the water came from. Many records give a name or a point in place of a footprint, and some events are recorded by no one and must be found in measurements. We turn these records and measurements into usable data. We unify events provided by 57 sources kept by agencies and research groups, giving each a class, a window of days and a footprint tracked over them, reconstructed where the source does not draw it. We then link them into 10,239 cause–effect pairs. A pair is kept only when the source attributes the effect to the cause, or when a physical rule, tested on held-out data, links them.

Such events define a family of tasks we call \emph{planetary search}: answering a question about events on Earth by searching its observation archives and reasoning about where, when, and with which sensor to look. Given an effect, find its cause; given a cause, predict where and when its effects will appear; follow either through time, or chain them. These are not needle-in-a-haystack problems: the known event, and how events of its kind are linked, narrow where and when to look, so the answer is reached by guided search rather than by scanning the archives exhaustively. Each step is a choice of place, date, sensor and scale, and each image is partial evidence. The search resembles agentic search on the web~\cite{jin2025search,wei2025browsecomp}, except that the corpus is the planet itself.

We study the first of these problems, which we call the \emph{GeoSeek task} (\cref{fig:teaser}): the solver is shown an effect observed at one place and time and must locate the event that caused it. \emph{The GeoSeek benchmark} evaluates solvers on the GeoSeek task over a test set of 1{,}019 pairs. It spans 8 effects and 17 cause types: smoke from wildfires and volcanic eruptions; oil slicks from vessels and offshore installations; water inundation from dams, glacial lake outbursts, storms and snowmelt; sediment plumes from river discharge; forest clearing from wildfires and landslides; icebergs from ice-shelf calving; halted shipping from river floods, fog and water shortage; and closed roads from landslides and wildfires. Some causes are visible only to radar, through cloud or in the polar night, and some effects are absences, such as barges that stopped moving. The solver can request and view images of any place, extent and day through an interactive environment backed by live satellite archives, Sentinel-1, Sentinel-2, Landsat, MODIS and VIIRS. The solver starts from a point on the effect and knows distances and days only relative to it, never coordinates, dates or place names, so it cannot answer from memory. It predicts the type of the cause and grounds it in space and time, and is scored on both. The test set is reviewed by 4 experts in remote sensing, non-experts subsequently solve it.

Alongside the non-expert humans, we evaluate 43 open and five proprietary vision--language models. None of the models matches the humans, and most open models score no better than a baseline that answers at the start without searching. Much of the gap lies in search rather than recognition. The strongest models name the right kind of cause nearly as often as humans, and when shown the reviewer provided images of the cause, models perform similarly to humans. On their own, however, they request three to six times the imagery and still find the cause location less often, and they fall short when the cause lies far back in time. We further show that analysing the human solvers' search logs lets a model improve its own search. Our findings suggest that today's models can describe what they are shown, but need to improve at finding it.

In summary, our contributions are:
\begin{itemize}
\item \textbf{Planetary search}, a family of problems in which answering questions about events on Earth requires searching across space, time and sensors. We support this family with 10{,}239 cause--effect pairs from 57 sources, with both events tracked in space and time and every link attributed by its source or tested against held-out data.

\item \textbf{The GeoSeek task}, an effect-to-cause search problem: given an observed effect, a point on it and a day, identify the type of its cause and locate it in space and time.

\item \textbf{The GeoSeek benchmark}, an evaluation of this task over 1{,}019 test pairs checked by two reviewers, using an interactive environment that serves live archives from five satellite sensors on demand and measures both cause-type accuracy and spatial and temporal localization.

\item \textbf{An evaluation of models and human solvers} through the same interface, providing insights into their search behaviors, challenges, and opportunities.
\end{itemize}

\begin{table*}[t]
\centering
\begin{minipage}[t]{0.585\textwidth}
\vspace{0pt}\centering
\footnotesize
\setlength{\tabcolsep}{2.2pt}
\renewcommand{\arraystretch}{1.3}
\resizebox{\linewidth}{!}{%
\begin{tabular}{@{}lllllr@{}}
\toprule
Effect & Cause & Effect source & Cause source & Link & Pairs \\
\midrule
Smoke & Wildfire & NOAA HMS smoke analyses~\cite{noaa_hms} & NOAA HMS fire detections~\cite{noaa_hms} & Rule & 2{,}000 \\
 & Volcano & VAAC ash advisories~\cite{noaa_vaac} & GVP volcano catalogue~\cite{gvp_votw} & Source & 2{,}279 \\
Oil Slick & Vessel & Cerulean slicks (Sentinel-1)~\cite{skytruth_cerulean,torres2012sentinel1} & AIS ship positions~\cite{skytruth_cerulean} & Source & 1{,}294 \\
 & Installation & Cerulean slicks (Sentinel-1)~\cite{skytruth_cerulean,torres2012sentinel1} & Offshore infrastructure~\cite{skytruth_cerulean} & Source & 1{,}305 \\
Water Inund. & Storm & DFO / GFD flood maps, NASA~\cite{dfo_archive,tellman2021gfd,nasa_mcdwd} & IMERG daily rain~\cite{huffman2023imerg} & Rule & 352 \\
 & Dam & GDW reservoir, Sentinel-1 water~\cite{lehner2024gdw,torres2012sentinel1} & GDW dam record~\cite{lehner2024gdw} & Source & 102 \\
 & Snowmelt & Gauge flow (Caravan)~\cite{kratzert2023caravan,farber2025grdccaravan} & ERA5-Land snowpack~\cite{munozsabater2021era5land} & Rule & 159 \\
 & Glacial Lake & River path (HydroRIVERS)~\cite{lehner2013hydrosheds} & GLOF DB V3, HMAGLOFDB~\cite{lutzow2023glof,shrestha2023hmaglofdb} & Source & 706 \\
Sediment & River & CMEMS suspended matter~\cite{cmems_globcolour} & Gauge discharge~\cite{usgs_nwis,bom_waterdata,farber2025grdccaravan} & Rule & 265 \\
Forest Loss & Wildfire & Hansen, LCMS, GEDI loss~\cite{hansen2013forest,usfs_lcms,dubayah2020gedi} & MTBS perimeters~\cite{eidenshink2007mtbs} & Rule & 279 \\
 & Landslide & Hansen forest loss~\cite{hansen2013forest} & Copernicus EMS slides~\cite{copernicus_ems} & Rule & 160 \\
Drifting Iceberg & Calving & BYU/NIC iceberg tracks~\cite{budge2018iceberg} & NIC calving releases~\cite{usnic_icebergs} & Source & 54 \\
Ship Disr. & River Flood & AIS traffic~\cite{marinecadastre_ais} & USACE lock stoppages~\cite{usace_lpms} & Source & 48 \\
 & Fog & AIS traffic~\cite{marinecadastre_ais} & NWS dense fog advisories~\cite{iem_vtec} & Rule & 23 \\
 & Water Short. & VNF notices to skippers~\cite{vnf_avis} & VNF notices (feeders)~\cite{vnf_avis} & Source & 267 \\
Road Disr. & Wildfire & Traffic counters (US, BC, NSW)~\cite{fhwa_tmas,bc_trafficdata,tfnsw_counts} & WFIGS, NBAC, NPWS fires~\cite{nifc_wfigs,hall2020nbac,nsw_npws_fire} & Rule & 51 \\
 & Landslide & NVDB closures, EMS damage~\cite{vegvesen_nvdb,copernicus_ems} & NVDB, EMS slides~\cite{vegvesen_nvdb,copernicus_ems} & Both & 895 \\
\midrule
\multicolumn{5}{@{}l}{Total} & 10{,}239 \\
\bottomrule
\end{tabular}}
\caption{The 8 effects and 17 cause types of GeoSeek. \emph{Link}: stated by the source or tested by a rule; \emph{Pairs}: linked pairs (abbr: inundation, disruption; Short).}
\label{tab:classes}
\end{minipage}\hfill
\begin{minipage}[t]{0.40\textwidth}
\vspace{0pt}\centering
\scriptsize
\setlength{\tabcolsep}{2.5pt}
\renewcommand{\arraystretch}{0.95}
\begin{tabular}{@{}>{\raggedright\arraybackslash}p{0.14\linewidth}>{\raggedright\arraybackslash}p{0.42\linewidth}>{\raggedright\arraybackslash}p{0.37\linewidth}@{}}
\toprule
Action & Models (agent API) & Humans (web interface) \\
\midrule
Read the case & brief as the first message: effect, start at 0\,km \& day 0, cause types, days with images near start, picture budget & the same brief on screen; the start as a dot on a blank map, day 0 on a timeline \\
Find days & \texttt{list\_days}: sensors, area, span of days $\rightarrow$ days with a scene, cloud cover & timeline ticks for the selected sensors over the current box \\
Get an image & \texttt{fetch\_image}: one sensor, a rectangle in km from the start, one day & drag a box on the map, pick a day and sensors, press \emph{request} \\
Look again & \texttt{view\_map}: an area and a day $\rightarrow$ all images received, at their footprints & pan and zoom the map, step through days \\
Answer & \texttt{answer}: cause type or \emph{cannot tell}, a point (km, or a pixel of an image), a day or window & choose the cause, drop a pin, set the day or window \\
\bottomrule
\end{tabular}
\caption{How models and humans take each step of a search. Both act on the same backend and imagery, so their searches are directly comparable.}
\label{tab:actions}
\end{minipage}
\end{table*}
\section{Related Work}
\label{sec:related}

\noindent\textbf{Earth Observation with fixed input.}
Benchmarks~\cite{danish2025geobenchvlm,li2024vrsbench,wang2025xlrs,gaiadataset} and models~\cite{kuckreja2024geochat,lhrsbot} answer questions about images chosen for them. Tool-using agents~\cite{shabbir2025thinkgeo,shabbir2026openearthagentunifiedframeworktoolaugmented,earthagent2025,zhang2026earthrecord} chain analysis operations on the supplied area of interest. Contrary, real data lives without fixed bounds.

\noindent\textbf{Agents that request imagery.}
Closest to GeoSeek are agents that fetch their own data: from a fixed pool of images~\cite{ma2026eogym,singh2024geollmenginerealisticenvironmentbuilding}, from map services~\cite{singh2024geollmenginerealisticenvironmentbuilding,qian2025earthvisionlanguagebenchmarkprobing}, or from real archives~\cite{kao2026univearth,danish2026geofahamdomainspecializedmultiagentgeospatial}. They are applied across scene understanding~\cite{sarkar2023visualactivesearchframework,Wu_2024_CVPR,wang2026geoeyesondemandvisualfocusing}, navigation~\cite{anderson2018vision,thomason2019vision,krantz2020navgraphvisionandlanguagenavigationcontinuous,jiang2026satnav}, and data analysis. However, even with archive access, their tasks stay localized in space and time, and the target is named or placed by the question. In GeoSeek, only the effect is given. The cause must be located across the planet by reasoning about how one event produces another.

\noindent\textbf{Reasoning retrieval.}
Over large-scale corpora with complex queries one commonly uses retrieval with reasoning~\cite{su2025brightrealisticchallengingbenchmark,ouerghemi2026skyspector,li2026rmir,zhang2026mrmrrealisticexpertlevelmultidisciplinary,abdallah2026mmbrightmultitaskmultimodalbenchmark}. However, by design, they only retrieve examples, not imposing causal connections.

\noindent\textbf{Agentic Search.}
Prior agentic search works consider a text corpus~\cite{wu2026agentsearchbenchbenchmarkaiagent,jin2025search,jin2025empirical}, multimodal datasets~\cite{ning2026mcsearch}, and the web~\cite{wei2025browsecomp,li2026deepresearchbenchiidiagnosing}. Several works consider search over interconnected visual data: context-annotated images~\cite{wang2026merrinbenchmarkmultimodalevidence}, and grounding in web audio and video~\cite{deng2026deepimagesearchbenchmarkingmultimodalagents}. Earth observation, however, can only be addressed by coordinates and dates, not by keywords, requiring geographic knowledge.

\noindent\textbf{Planetary Data}
Prior works have suggested the use of heterogeneous textual reports for events aggregation and assertion, co-registration with satellite imagery~\cite{gaiadataset,Zhang03072025,Gupta2019xbd,kao2026univearth}, and automated event polygon extraction~\cite{tellman2021gfd,andela2019fireatlas}. Scientific datasets commonly infer events and long-range relations from raster data~\cite{andela2019fireatlas,budge2018iceberg}. And domain-specific efforts have been spent on harmonization~\cite{mancino2026uglc,lutzow2023glof}. We incorporate those established methods to produce complete and unified causal pairs across eight effect domains from 57 heterogeneous text and raster sources.
\section{Planetary Search}
\label{sec:task}


We write an event as $E = (k, W, \{F_t\}_{t \in W})$: a class $k$, a window of days $W = [t_s, t_e]$ and a footprint $F_t$, the region it covers on day $t$. An image taken on a day in $W$ that covers part of $F_t$ may show the event. \emph{Planetary search} is the family of tasks in which a question about such events is answered by reasoning about where, when and with which sensor to for the cause. By definition, they are solvable by guided search: what is known, together with knowledge of how events evolve and are linked, narrows where and when to look. Problems that can only be solved by scanning the archives exhaustively are out of scope. 

\noindent\textbf{Cause--effect pairs.} A cause--effect pair $(E^{c}, E^{e})$ records that $E^{c}$ produced $E^{e}$. A pair $(E^{c}, E^{e})$ obeys three principles. Both events are real and recorded by an agency or research group. Both are located, with a footprint $\{F_t\}_{t \in W}$ and a window $W$ taken from the source or reconstructed from it. And the link is confirmed: the source attributes the effect to the cause, or a physical rule connects them whose false-link rate is estimated on data held out in space and time. Following these principles we collect 10{,}239 pairs, covering 8 effects and 17 cause types (\cref{tab:classes}).

\begin{figure*}[t]
\centering
\includegraphics[width=\textwidth]{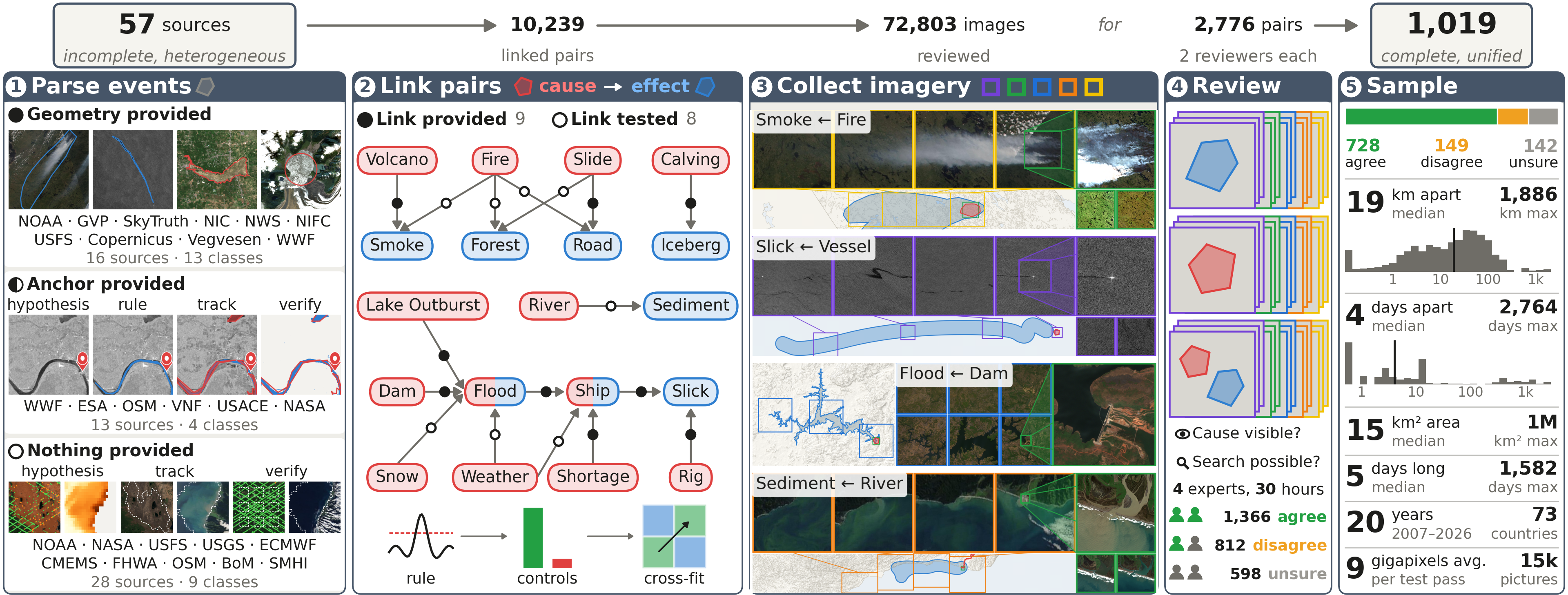}
\caption{Building GeoSeek in five stages; the counts above each stage are what it passes on. \textbf{(1)}~Events are parsed, located or detected, by what their source provides (\cref{sec:method:events}). \textbf{(2)}~Links are stated by the source ($\bullet$) or tested by a rule ($\circ$; \cref{sec:method:links}) for verification. \textbf{(3)}~Imagery of five sensors is collected (colour marks the sensor). \textbf{(4)}~Two expert reviewers judge each pair. \textbf{(5)}~The test set is sampled (\cref{sec:method:sample} for stages 3--5). Every claim of a pair is thus stated by a source or reliably verified, and each test sample is reviewed  experts in 30hrs altogether. }
\label{fig:construction}
\end{figure*}

\subsection{The GeoSeek task}
\noindent\textbf{The GeoSeek task} goes from effect to cause. Given the class $k^{e}$ of an effect $E^{e}$, a point $s_0 \in F^{e}_{t_0}$ on it and a day $t_0 \in W^{e}$, find the event $E^{c}$ that caused it: name its class $k^{c}$ and give a point $p$ and days $D$ such that $p \in F^{c}_t$ for $t \in D \subseteq W^{c}$. This task requires multi-hop reasoning.

\subsection{The GeoSeek benchmark}
\label{sec:task:benchmark}

The GeoSeek benchmark evaluates solvers on the GeoSeek task over a test set of 1{,}019 pairs whose construction is described in \cref{sec:method}, in an environment that serves imagery from five satellite sensors. It fixes what a solver is given, what it must answer and how the answer is scored.

\noindent\textbf{The environment.} The only evidence is imagery, and the solver must ask for it. The environment serves the five sensors from live archives for any place and any day since each began: daily optical images at 250--350\,m (MODIS, from 2000, and VIIRS, from 2018), optical images every few days at 10--30\,m (Landsat 8/9, from 2013, and Sentinel-2, from 2015), and radar at 10\,m that sees through cloud and darkness (Sentinel-1, from 2015). The solver has three tools: a \textbf{catalogue} of the days each sensor imaged an area, with cloud cover where available; \textbf{fetch}, one image of one sensor and day for any rectangle from 2\,m to 4{,}000\,km on a side, at most 1{,}000 pixels across; and a \textbf{map} that draws all images of a day at their true footprints. Humans use a web interface and models tool calls to the same backend; \cref{tab:actions} gives each step of a search for both.

\noindent\textbf{Input and output.} A case starts with a brief: the effect class and its description, a start point $s_0$ on the effect footprint and a start day $t_0$ in its window, the possible cause types plus \emph{cannot tell}, the days with imagery near the start, and the tools. Positions are given in kilometers from the start point and dates in days from the start day; the solver never sees coordinates, calendar dates, place names, a basemap or sensor names, so it cannot recall a known event from memory. It answers with a cause type, a point $p$ on the cause, and a day or window $D = [d_1, d_2]$.

\noindent\textbf{Cause score.} A right cause type scores $+1$, \emph{cannot tell} $0$ and a wrong type $-1$, the rule of Kalai~\etal~\cite{kalai2025hallucinate} at confidence one half, so that guessing pays only off when the solver is more likely right than wrong. Effects with a single cause type are left out.

\noindent\textbf{Locating the cause.} An answer counts on the days the point lies on the cause, and only if the cause type is right:
\begin{equation}
\mathrm{vIoP} = \frac{1}{|D|} \sum_{t \in D} \mathbf{1}\left[\, t \in W^{c} \wedge p \in F^{c}_t \,\right].
\label{eq:viop}
\end{equation}
It extends pointing metrics~\cite{yuan2024robopoint,cheng2025pointarena} to time: days outside the cause lower the score, and a single point on a large cause is not penalised. vIoP is our headline metric, but it gives no credit for near misses. As the distance-sensitive score we take goal progress from vision-and-language navigation~\cite{anderson2018vision,thomason2019vision}: the share of the distance from the start $(s_0, t_0)$ to the cause that the answer covers, in space and time. On each answered day $t$,
\begin{equation}
g_t = \min\left(1 - \frac{\delta(p, F^{c}_t)}{\delta(s_0, F^{c}_{t_0})},\; 1 - \frac{\delta(t, W^{c})}{\delta(t_0, W^{c})}\right),
\label{eq:progress}
\end{equation}
with $\delta$ the distance in kilometers to a footprint or in days to the window (0 inside), $F^{c}_t$ the cause's footprint on day $t$, or its recorded footprint nearest in time when day $t$ has none (as for a start day outside the cause window), and each term clipped to $[0, 1]$; where the start already lies on the cause, the term is 1 if the answer does, else 0. Goal progress is the mean of $g_t$ over $D$ (0 for a wrong cause type): 1 on the cause, 0 at the start, with no tolerance to set. All metrics are averaged over the cases of each cause type, then over cause types, then over effects.

\section{Building GeoSeek}
\label{sec:method}


We build GeoSeek from the records of 57 sources, 2.2 million candidate events in heterogeneous formats, in five stages (\cref{fig:construction}), following the design of benchmarks that pair an automatically labelled corpus with a human-verified test set~\cite{xiao2015clothing1m,li2017webvision,bonafilia2020sen1floods11}. Three rules hold throughout. Every claim of a pair, that the effect happened, that the cause happened and that one produced the other, is stated by a source or established by a rule whose error is estimated on held-out data. Outside three classes that are defined by Sentinel-1 detections (oil slicks, dam fillings and river-flood closures), no step that decides whether a pair exists looks at the imagery GeoSeek serves, so the corpus is not biased toward events that were photographed clearly. And every test case is drawn from pairs that two reviewers checked on the imagery (\cref{sec:method:sample}). Per-class sources, rules, precedents and error estimates are in the supplementary.

\subsection{Events}
\label{sec:method:events}

Every record becomes an event $E = (k, W, \{F_t\})$. Sources are handled by what they give rather than by class (\cref{fig:construction}, stage~1), and points and lines become footprints of their known extent or of their source's precision.

\noindent\textbf{Geometry provided} (16 sources, 13 event classes). The source draws the event, such as an analyst's smoke plume or a mapped landslide. We only parse it, so the decision that the event happened, and where, is the source's.

\noindent\textbf{Anchor provided} (13 sources, 4 classes). The source states that an event happened and roughly where and when, such as a lock closure or a lake outburst, but draws no footprint. A class rule derives a footprint from measurement data, the footprint is tracked over the event's days, and it is verified against an independent dataset the rule did not use.

\noindent\textbf{Nothing provided} (28 sources, 9 classes). Event is not recorded, so a class rule detects it in measurements, such as forest loss~\cite{hansen2013forest}, a drop in traffic~\cite{verschuur2020ports} or a discharge pulse~\cite{richter1996iha}, and tracks it. With no second source to check against, each detector is verified with controls, as detectors of rare events~\cite{abbott2016gw,rouetleduc2024methane}: run on cases where the event cannot be, its acceptance rate estimates false detections.

\subsection{Links}
\label{sec:method:links}

Linking yields 10{,}239 pairs, with wildfire smoke capped at 2{,}000 of 73{,}893 by a stratified random sample. A class whose pairs mix routes counts under its majority, giving 9 classes with the link provided and 8 with it tested.

\noindent\textbf{Link provided.} The record states the link, as when an ash advisory names the volcano or an authority states why it closed a waterway. We take it as stated, the evidence an expert would accept.

\noindent\textbf{Link tested.} Where no source states the link, a physical rule establishes it and we estimate the false-detection rate, in three steps. \emph{Rule}: each rule assembles ingredients of published attribution, such as wind trajectories from smoke to fires~\cite{brey2018smoke,wen2023firesmoke}, a window of heavy rain before a flood~\cite{stein2020floods}, snowpack correlated with peak flow~\cite{berghuijs2016floods} and forest loss attributed to fire~\cite{tyukavina2022fire}; its thresholds are standard definitions, follow from a physical reason, or are tuned as below. \emph{Controls}: the rule is applied unchanged to real cases with the cause removed, such as the plume rotated about the fire or the same window in a year without the cause, as with negative controls~\cite{schuemie2014interpreting}. \emph{Cross-fit}: each class is split into two regions and two periods; the rule is tuned on one cell and evaluated on the cell that differs in both~\cite{Otto_2024geocrossfit,ploton2020spatial}. The held-out estimate is 9.8\% on average. This lies between the label error of curated test sets~\cite{northcutt2021pervasive} and that of rule-built corpora~\cite{riedel2010modeling,xiao2015clothing1m,li2017webvision} and of the map products that Earth-observation benchmarks take labels from~\cite{tsendbazar2022worldcover,schmitt2019sen12ms}. Outside the three Sentinel-1 classes, the rules read reanalyses, gauges and catalogues only.

\begin{figure*}[t]
\centering
\includegraphics{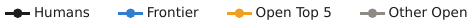}\\[1pt]
\begin{subfigure}[b]{0.453\textwidth}\includegraphics{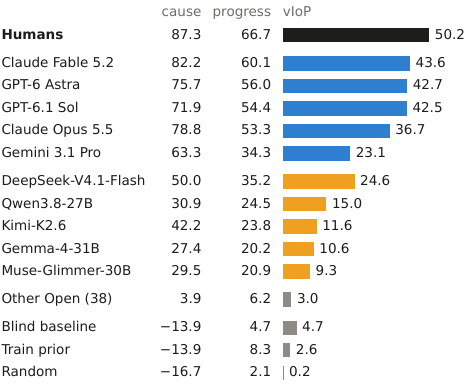}\caption{Scores ($\times 100$)}\label{fig:main:table}\end{subfigure}\hspace{1pt}
\begin{subfigure}[b]{0.342\textwidth}\includegraphics{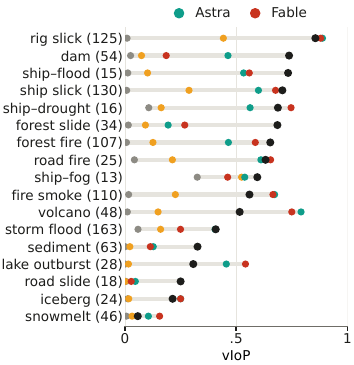}\caption{vIoP per cause class}\label{fig:main:perclass}\end{subfigure}\hfill
\begin{minipage}[b]{0.1823\textwidth}\centering
\begin{subfigure}{\linewidth}\centering\includegraphics{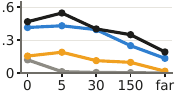}\caption{vIoP by km to the cause}\label{fig:main:dist}\end{subfigure}\\[1pt]
\begin{subfigure}{\linewidth}\centering\includegraphics{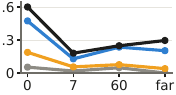}\caption{vIoP by days to the cause}\label{fig:main:time}\end{subfigure}\\[1pt]
\begin{subfigure}{\linewidth}\centering\includegraphics{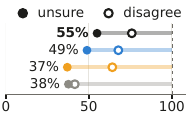}\caption{vIoP kept by review (\%)}\label{fig:main:review}\end{subfigure}
\end{minipage}
\caption{Results on all 1{,}019 test cases ($\times 100$, macro over classes). \textbf{(a)}~Cause score, goal progress and vIoP of each solver and baseline: non-expert humans surpass every model, and most open models score near the baselines that do not search. \textbf{(b)}~vIoP per cause class: the two best models fail on different classes and exceed humans in only six (out of 17). \textbf{(c, d)}~vIoP by the distance and the time from the start to the cause: every group scores lower from distant starts, and  their performance drops sharply with time separation of the start and cause; open models drop to near zero. \textbf{(e)}~Share of agreed-case vIoP kept on disagreed (hollow) and unsure (filled) cases: humans keep the most.}
\label{fig:main}
\end{figure*}

\begin{figure}[t]
\centering
\includegraphics[width=\columnwidth]{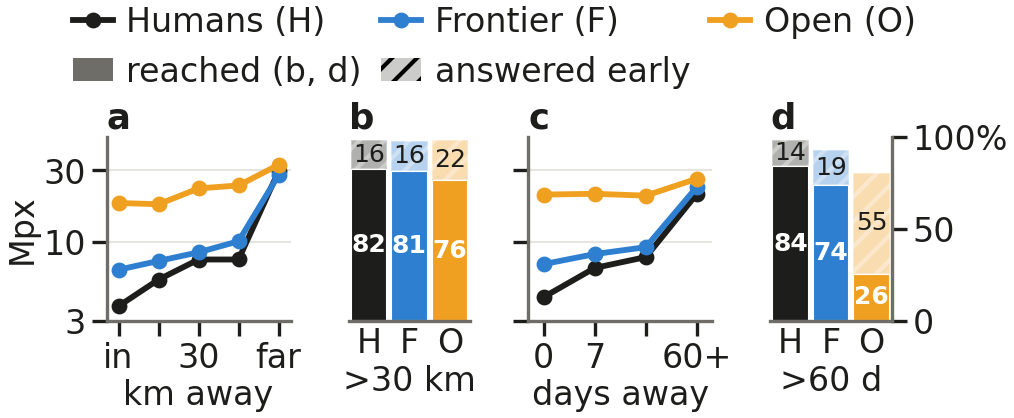}
\caption{Search effort (megapixels viewed; \textbf{a, c}) and persistence (share of cases that reach the cause; \textbf{b, d}), by how far the start lies from the cause in space and in time. Humans persevere more with distant (time \& space) challenges, frontier models match humans over spaces but not over time, and open models fall short in both.}
\label{fig:search}
\end{figure}

\begin{figure}[t]
\centering
\includegraphics[width=\columnwidth]{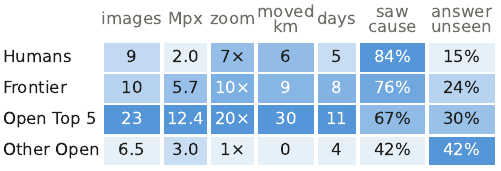}
\caption{Search behaviour in a typical episode, per group: images and megapixels requested, zoom range, distance moved, days visited, how often the cause was seen, and how often a cause was named unseen. Humans see the cause most often with the least imagery; models request more, up to six times the pixels, yet find it less often, and the weaker open models neither zoom nor move.}
\label{fig:behaviour}
\end{figure}

\begin{figure}[t]
\centering
\includegraphics{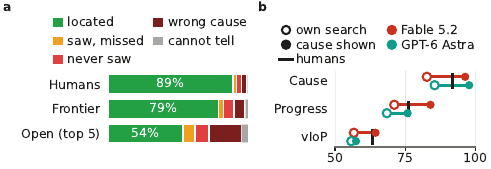}
\caption{Much of the gap to humans is in finding the cause. \textbf{(a)}~Outcome of each answer: humans locate the cause more often than models, which tend to misname it or not find it at all. \textbf{(b)}~Search oracle: models answering after their own search, against answering directly from the reviewers' images of the cause, compared with humans. Shown the cause, both models name it and get as close to it as humans.}

\label{fig:outcomes}
\end{figure}


\begin{figure*}[t]
\centering
\begin{subfigure}[t]{.71\textwidth}
  \centering
  \includegraphics[width=\linewidth]{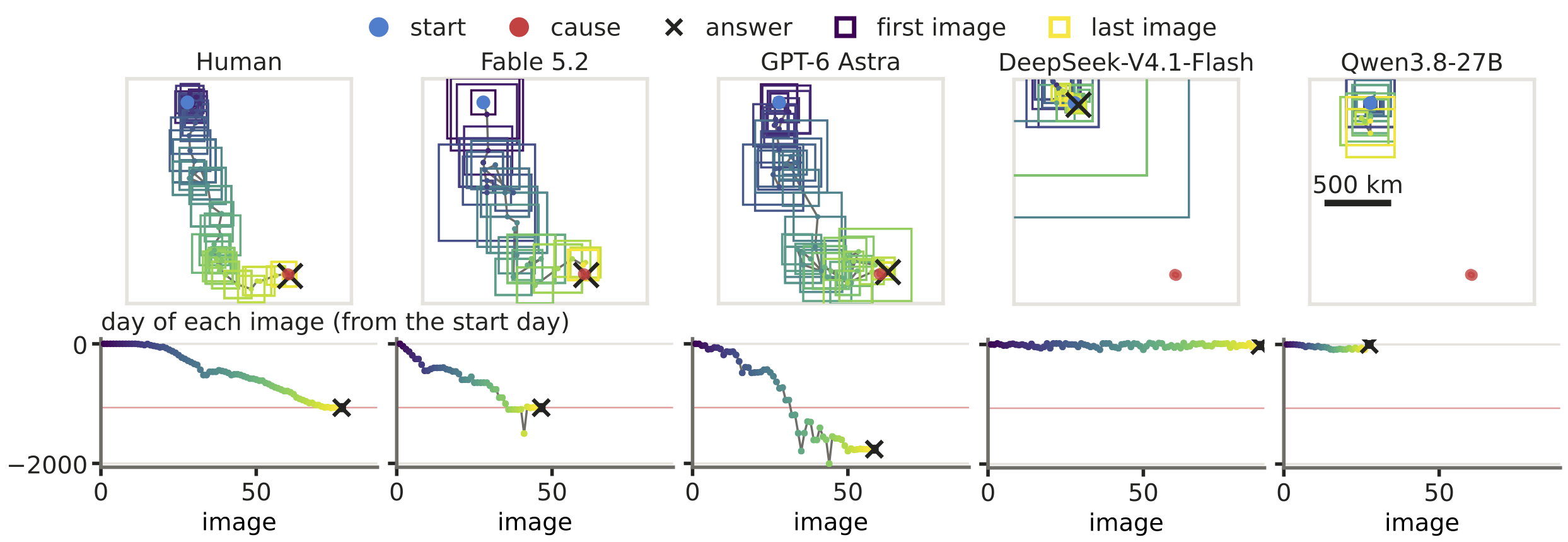}
  \caption{How models search}
  \label{fig:traces}
\end{subfigure}
\begin{subfigure}[t]{.233\textwidth}
  \centering
  \includegraphics[width=\linewidth]{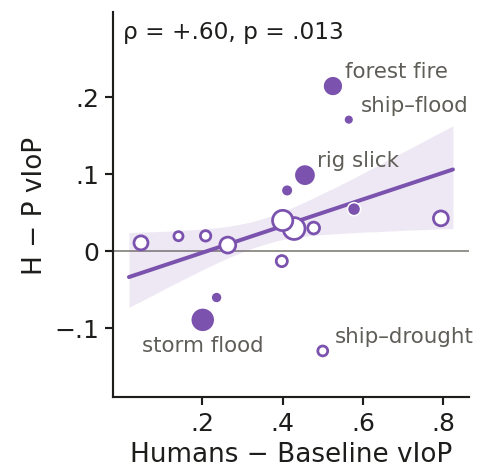}
  \caption{Humans gain vs Derived gain}
  \label{fig:harness}
\end{subfigure}
\hfill
\caption{a) One search example of an iceberg whose start lies 1{,}660\,km and 1{,}060 days from its calving. Top:images requested by each solver, with the start, the cause and the answer. Bottom: the days of those images against the cause window (red). Human refines the search in small steps, while models request larger images and only two of the six answer correctly. 
(b) Human gain vs.\ \emph{agent gain from human traces} ($H-P$). Gains are positive on average and scale with human skill across classes. Marker sizes are proportional to the number of samples. Filled circles indicate significant improvement; empty circles denote inconclusive results (below the 95\% CI).}
\label{fig:traces_harness}
\end{figure*}

\subsection{Imagery, review and sample}
\label{sec:method:sample}

\noindent\textbf{Imagery and review.} For every pair we list the scenes of all five sensors over both windows and a padding around them, and download frames with cloud measured over the footprint, more than 125{,}000 in all, without filtering. Four reviewers, doctoral researchers in geospatial AI, independently judge 2{,}776 pairs on 72{,}803 frames of cause, effect and both, as reference labels are obtained in the accuracy assessment of satellite products~\cite{olofsson2014good,stehman2019key,tyukavina2022fire}. Two reviewers judge each pair and independently verify: does the evidence confirm that this cause produced this effect, is the cause visible, and could a guided search from the effect reach it? They also mark the sensors in which the cause is visible. The reviewers \emph{agree} that the pair is real and the cause can be traced in 1{,}366 pairs, \emph{disagree} with each other in 812, and are \emph{unsure} in 598, where neither could confirm and trace it; counting as agreed only what every reviewer confirms is the strict form of such labelling~\cite{brown2022dynamic}. The review thus checks each link a second time, on the imagery, after it was established from the sources, so the agreed pairs carry both confirmations. Pairs whose cause no suitable image could show are left unreviewed and kept.

\noindent\textbf{Sample.} We start from the pairs on which the reviewers agree. For realism we add a stratified sample of pairs on which they disagree or are unsure, drawn per class in proportion with a fixed seed, so that the benchmark is not limited to cases that are easy to trace: a test set restricted to the cases annotators agree on most is easier and overstates performance~\cite{recht2019imagenet}, as is an accuracy assessment restricted to unambiguous locations~\cite{olofsson2014good,stehman2019key}. From this pool we take the test set: within each class the pairs are ordered by date, keeping the records of one physical event together, and the later events form the test set of 1{,}019 pairs (728 agreed, 149 disagreed, 142 unsure), all reviewed, so that it follows the training pairs in time; recurring volcanoes and road landslides are split by site instead. The 861 earlier pairs of the pool, with a similar share of agreed pairs, are released for training within the same protocol, together with all other linked pairs, 9{,}220 in total, each with its review status and distance to the nearest test site.

\noindent\textbf{Start points.} The start is placed far into the effect from the cause, at the 0.9-quantile of its days and of that day's footprint by distance to the cause, for four of five records; the fifth starts at a random point and day, so the start alone does not reveal the direction to search.


\section{Experiments}
\label{sec:results}


\subsection{Evaluations}
\label{sec:results:evals}

Every solver plays the 1{,}019 test cases once, in the environment of the benchmark (\cref{sec:task:benchmark}), and is scored by the same scorer. Models receive a system prompt that describes the task and the tools and includes the search guide the human solvers read, then the brief; they call the tools in a loop until they answer, and an unanswered case scores as \emph{cannot tell}. See supplementary for budgets, stopping rules, settings.

\noindent\textbf{Open models.} To cover what is openly available, we evaluate 43 open-weight vision--language models of nine families, from 1B to 1T parameters: Qwen3-VL, Qwen3.5--3.8, InternVL3.5, Intern-S1, Gemma~4, DeepSeek-V4, Kimi-K2.6, Molmo~2, and Muse Glimmer.

\noindent\textbf{Frontier models.} As the strongest solvers available, we evaluate five proprietary models under the same protocol: Gemini 3.1 Pro, GPT-6.1 Sol and GPT-6 Astra, and Claude Opus 5.5 and Claude Fable 5.2, each at its provider's default reasoning effort.

\noindent\textbf{Humans.} As a reference, five computer-science undergraduate students without training in remote sensing solve every case once in the GeoSeek web interface, with the same search guide as the models, in about 90 active hours.

\noindent\textbf{Analysis.} Two ablationsOrp test what the scores rest on. \emph{Recall}: a model that saw an event in training may recognise the place in the imagery and remember what happened there, so a language-model reader (Claude Sonnet) judges, for every episode of the two strongest models, GPT-6 Astra and Claude Fable 5.2, whether the model's reasoning mentions the actual event; the models expose only summaries of their reasoning, so the rates are lower bounds. \emph{Search oracle}: to separate finding the evidence from reading it, the same two models receive the reviewers' pictures of the cause, for the 714 agreed cases whose review marks the sensors that show the cause. They directly answer, and we score location only and compare with their own searches and with the humans'.

\noindent\textbf{Can the human solutions help build a better solver?} We separate 386 test set cases as a validation split. An autonomous coding agent (Opus 5.5 through Claude Code) improves the baseline harness (with Qwen3.8-27B) in a closed sandbox, and can evaluate intermediate setups on the validation cases. We run two arms: P-arm gets the case records with all labels; H-arm also gets the humans’ play on the validation cases. Labels are the same in both arms, so H$-$P isolates what the human solutions add.

\subsection{Results}
\label{sec:results:main}

\noindent\textbf{Recall.} GPT-6 Astra mentions the actual event in none of its 1{,}019 episodes and Claude Fable~5.2 in 4.

\noindent\textbf{Overall.} Humans reach 50.2 vIoP (\cref{fig:main:table}). Frontier models range from 43.6 (Claude Fable~5.2) to 23.1 (Gemini 3.1 Pro). The best open model, DeepSeek-V4.1-Flash, reaches 24.6; the median open model reaches 3.0, below a blind baseline that answers the effect's most common cause type at the start without searching (4.7). On cases the reviewers were unsure of, humans keep 55\% of their agreed-case vIoP, frontier models 49\% and open models under 40\% (\cref{fig:main:review}).

\noindent\textbf{Search.} From a start inside the cause to one far from it, humans view $8\times$ the pixels, frontier models $4\times$ and open models under $2\times$ (\cref{fig:search}). Frontier models reach a distant cause's location as often as humans, but a cause far back in time less often (74\% vs.\ 84\%). In a typical episode humans see the cause in 84\% of cases; frontier models request three times the pixels and see it in 76\%, the top open models six times and see it in 67\%, and the other open models neither zoom nor move (\cref{fig:behaviour}). \Cref{fig:traces} shows one case.

\noindent\textbf{How answers end.} Where a reviewed sensor shows the cause, frontier models lose to humans mainly by not finding the cause (7.6\% vs.\ 3.7\%) or naming the wrong one (7.6\% vs.\ 3.8\%), rarely by failing once it is found (\cref{fig:outcomes}a). Given the reviewers' cause pictures, Fable~5.2 and GPT-6 Astra name the cause more reliably than humans and come as close to it; only Fable matches humans in vIoP (\cref{fig:outcomes}b).

\noindent\textbf{Per class.} Claude Fable~5.2 and GPT-6 Astra each lead the other in 8 classes (\cref{fig:main:perclass}). Both exceed humans in six and fall far below them in sediment plumes, landslides and dams; the better of the two per class reaches 0.49 against 0.53 for humans.

\noindent\textbf{Human-guided harness.} The human-guided arm ($H$) outperforms the standalone arm ($P$), $24.2$ vs.\ $21.4$ from a $17.8$ baseline ($p=.018$). The gain $H-P$ grows with the humans' lead over the baseline (\cref{fig:harness}) and shows no correlation with baseline scores ($p=.55$) or with $P$'s gains ($p=.26$).
\section{Discussion}
\label{sec:discussion}


\noindent\textbf{Short of non-expert humans.} Every frontier model stays below non-expert humans (\cref{fig:main:table}), and open models are far behind. The gap widens where the link is less clear: on the cases the reviewers disagreed on or were unsure of, humans keep more of their agreed-case vIoP than any group of models \cref{fig:main:review}). Humans thus cope better with ambiguous evidence, which real planetary search will often present. Most open models rarely place a cause correctly at all. The human baseline, based on undergraduate students without remote-sensing training, is modest; the gap to expert analysts is therefore likely larger.

\noindent\textbf{Much of the gap lies in search.} Models find where to look more readily than when, and they adapt their effort to the case less than humans do. From starts far away in space, frontier models reach the cause's location as often as humans, but from starts far away in time they reach a day of the cause less often and more often answer before reaching one (\cref{fig:search}); GPT-6 Astra reaches the right ice shelf but answer an earlier calving (\cref{fig:traces}). Humans scale the imagery they inspect to the difficulty of the case, $8\times$ from the nearest starts to the farthest, frontier models only $4\times$; open models search much the same way regardless of the case: the top five request more images than humans yet find the cause less often, and the others rarely leave the start (\cref{fig:behaviour}). The searches also differ in kind (\cref{fig:traces}): the human refines the search step by step with small, closely spaced images along the iceberg's drift, whereas models request larger images and some jump back and forth in time. Once the cause is in view, frontier models rarely misplace it (\cref{fig:outcomes}a), and given the cause pictures they name it similarly to humans (\cref{fig:outcomes}b). Thus, much of what separates them from humans is reaching the evidence, though not all of it: even with the cause pictures, only Fable~5.2 matches humans in vIoP.

\noindent\textbf{The gap can be reduced.} The models can be improved via training-free approaches even by an autonomous coding agent, and revealing human solutions helps significantly (see Fig.~\ref{fig:harness}). The gains follow human advantage, though they close only a quarter of the gap with open models. 


\noindent\textbf{No model is consistently competent.} The two best frontier models fail on different event types (\cref{fig:main:perclass}). A system that monitors the planet needs to handle all kind of events it may encounter, so consistency across event types is important.

\noindent\textbf{Limitations.} Because GeoSeek is built from real, documented events, a model trained on reports of these events may solve a case by recalling it rather than searching: recognising a place in the imagery can be enough to remember what happened there and when. Hiding coordinates, dates and place names narrows this shortcut but cannot eliminate it. Grounding the pairs in recorded events, which makes the links trustworthy, also makes them memorable. The best models we evaluate show no significant recall (\cref{sec:results}), but they expose only summaries of their reasoning, leaving any recall omitted from these summaries unseen. Also, the construction pipeline introduces noise in the targets: some footprints are grown from anchors or estimated from the precision of the source rather than drawn, and for days along a track without a recorded footprint, we use the nearest day that has one. A correct answer can therefore sometimes fall outside the recorded footprint.


\section{Conclusion}
\label{sec:conclusion}

We introduced planetary search, a family of problems in which answers about the Earth must be found by searching its observation archives across space, time and sensors, supported by 10{,}239 cause--effect pairs from 57 sources. Within this broader vision, we posed GeoSeek: finding the cause of an observed effect, and established a benchmark comprising 1{,}019 reviewed pairs. Our extensive study of 43 open models, five frontier models and non-expert humans shows that every frontier model still falls short of human performance, while most open models lag far behind. The gap lies not simply in interpreting imagery, but in finding the right evidence: models struggle to adapt their search effort to the difficulty of a case, trace causes far back in time, and generalize reliably across event types. \emph{So, are we ready? The evidence suggests that we are, in some respects, but significant challenges remain.} Current models are not yet ready for reliable planetary-scale search, but our results also reveal a promising starting point and a rich set of challenges to pursue. More broadly, planetary search opens up a new research direction beyond GeoSeek, towards answering a much wider range of questions by connecting observations across the Earth's space-time-sensor continuum. We believe this direction holds tremendous potential, and look forward to advancing it through future research.

\section{Acknowledgments}
This research was partially funded by the Ministry of Education and Science of Bulgaria (support for INSAIT, part of the Bulgarian National Roadmap for Research Infrastructure)

{
    \small
    \bibliographystyle{ieeenat_fullname}
    \bibliography{main,geoseek}
}

\newpage
\appendix

\section{Full results}
\label{sec:supp:results}

This section gives the scores of every solver, detailed definitions, and the uncertainty of the gaps to humans.

\subsection{Definitions}

\noindent\textbf{Baselines.} Besides the blind baseline of the main paper, Fig.~3a shows two more that answer without searching. The \emph{train prior} gives the effect's most common cause type, with the point and the day moved by the median offset from start to cause over the training pairs of that effect and cause. \emph{Random} draws a cause type of the effect uniformly, a point in a random direction at a distance up to the 95th percentile of the training distances, and a day between the 5th and 95th percentile of the training lags. Both are computed from the 861 earlier pairs of the pool (Sec.~4 of the main paper), not from all 9{,}220 training pairs.

\noindent\textbf{Groups.} \emph{Frontier}: Claude Fable~5.2, Claude Opus~5.5, GPT-6 Astra, GPT-6.1 Sol and Gemini 3.1 Pro. \emph{Open top 5}: DeepSeek-V4.1-Flash, Qwen3.8-27B, Kimi-K2.6, Gemma-4-31B and Muse-Glimmer-30B. \emph{Other open}: the other 38 open models. A group's value is the mean over its members.

\noindent\textbf{Seeing and locating the cause} (Figs.~5 and 6a of the main paper). A solver has \emph{seen} the cause when one of its requests is in a sensor marked in the review, on a day of the cause, with a box that contains the cause. It has \emph{located} the cause when it names the right cause type and its point lies on the cause grown a hundredfold in area and duration.

\subsection{All solvers}

\Cref{tab:supp:full} lists the humans, the five frontier models, the 43 open models and the three baselines.

\subsection{Scores by review class}

\Cref{tab:supp:review} gives each solver's scores on the cases the two reviewers agreed on (728), disagreed on (149) and were unsure of (142). The 9{,}220 training pairs hold 638 agreed, 663 disagreed and 456 unsure pairs, and 7{,}463 that were not reviewed.

\subsection{Uncertainty of the gaps to humans}

We test each gap between humans and a model with a paired bootstrap over events. Cases that share a cause, such as several advisories of one volcano, are resampled together, which gives 885 events for the 1{,}019 test cases. In each of 10{,}000 draws the events of every cause type are drawn with replacement, so that all 17 cause types stay in the mean, and the same draw is used for humans and for every model. The statistic is the score of \cref{tab:supp:full}. \Cref{tab:supp:bootstrap} gives the gap, its 95\% percentile interval and the one-sided $p$, the share of draws in which the gap is at most zero, corrected for testing six models at once by Holm's method~\cite{holm1979simple}.

Every frontier model, and the best open model, is below humans in vIoP and in goal progress (all corrected $p \le 0.0022$). In cause score every gap is significant except that of Claude Fable~5.2, whose interval reaches zero.

\begin{table}[t]
\centering
\scriptsize
\setlength{\tabcolsep}{2pt}
\begin{tabular}{@{}llrrlr@{}}
\toprule
Metric & Model & Model & Gap & 95\% interval & Holm $p$ \\
\midrule
vIoP & Claude Fable 5.2 & 43.6 & $+6.6$ & [$+2.3$, $+10.9$] & 0.0022 \\
(humans 50.2) & GPT-6 Astra & 42.7 & $+7.6$ & [$+2.9$, $+12.1$] & 0.0022 \\
 & GPT-6.1 Sol & 42.5 & $+7.7$ & [$+3.1$, $+12.7$] & 0.0021 \\
 & Claude Opus 5.5 & 36.7 & $+13.6$ & [$+9.1$, $+17.5$] & 0.0006 \\
 & Gemini 3.1 Pro & 23.1 & $+27.1$ & [$+22.7$, $+32.6$] & 0.0006 \\
 & DeepSeek-V4.1-Flash & 24.6 & $+25.6$ & [$+21.1$, $+30.0$] & 0.0006 \\
\midrule
Progress & Claude Fable 5.2 & 60.1 & $+6.6$ & [$+2.4$, $+10.9$] & 0.0006 \\
(humans 66.7) & GPT-6 Astra & 56.0 & $+10.7$ & [$+6.1$, $+15.0$] & 0.0006 \\
 & GPT-6.1 Sol & 54.4 & $+12.3$ & [$+7.5$, $+16.9$] & 0.0006 \\
 & Claude Opus 5.5 & 53.3 & $+13.4$ & [$+8.9$, $+17.4$] & 0.0006 \\
 & Gemini 3.1 Pro & 34.3 & $+32.3$ & [$+27.6$, $+37.9$] & 0.0006 \\
 & DeepSeek-V4.1-Flash & 35.2 & $+31.5$ & [$+26.8$, $+35.8$] & 0.0006 \\
\midrule
Cause & Claude Fable 5.2 & 82.2 & $+5.1$ & [$-0.2$, $+11.6$] & 0.0297 \\
(humans 87.3) & GPT-6 Astra & 75.7 & $+11.7$ & [$+6.2$, $+17.2$] & 0.0006 \\
 & GPT-6.1 Sol & 71.9 & $+15.4$ & [$+10.1$, $+21.7$] & 0.0006 \\
 & Claude Opus 5.5 & 78.8 & $+8.5$ & [$+2.1$, $+13.9$] & 0.0114 \\
 & Gemini 3.1 Pro & 63.3 & $+24.0$ & [$+17.3$, $+31.9$] & 0.0006 \\
 & DeepSeek-V4.1-Flash & 50.0 & $+37.3$ & [$+30.6$, $+43.9$] & 0.0006 \\
\bottomrule
\end{tabular}
\caption{Gap between humans and each model ($\times 100$) under a paired bootstrap over 885 events, with $p$-values corrected for testing six models at once~\cite{holm1979simple}.}
\label{tab:supp:bootstrap}
\end{table}

\begin{table*}[!p]
\centering
\scriptsize
\setlength{\tabcolsep}{4pt}
\begin{tabular}{@{}llrrrrrrrr@{}}
\toprule
Solver & Size & Cost (\$) & Cause & vIoP & Progress & Zero & No answer & Images & Mpx \\
\midrule
Humans & -- & -- & 87.3 & 50.2 & 66.7 & 0 & 0 & 16.8 & 9.2 \\
\midrule
Claude Fable 5.2 & -- & 112 & 82.2 & 43.6 & 60.1 & 0 & 0 & 11.7 & 9.7 \\
Claude Opus 5.5 & -- & 37 & 78.8 & 36.7 & 53.3 & 1 & 0 & 11.4 & 8.8 \\
GPT-6 Astra & -- & 187 & 75.7 & 42.7 & 56.0 & 0 & 0 & 14.8 & 10.4 \\
GPT-6.1 Sol & -- & 50 & 71.9 & 42.5 & 54.4 & 0 & 0 & 17.4 & 11.4 \\
Gemini 3.1 Pro & -- & 48 & 63.3 & 23.1 & 34.3 & 0 & 2 & 24.0 & 12.1 \\
\midrule
DeepSeek-V4.1-Flash & 552B (16B) & 1{,}167 & 50.0 & 24.6 & 35.2 & 1 & 11 & 65.3 & 45.1 \\
Qwen3.8-27B & 27B & 104 & 30.9 & 15.0 & 24.5 & 2 & 0 & 31.2 & 17.1 \\
Kimi-K2.6 & 1T (32B) & 873 & 42.2 & 11.6 & 23.8 & 4 & 47 & 26.7 & 15.7 \\
Gemma-4-31B & 31B & 104 & 27.4 & 10.6 & 20.2 & 2 & 0 & 15.2 & 9.6 \\
Muse-Glimmer-30B & 30B & 33 & 29.5 & 9.3 & 20.9 & 3 & 26 & 24.4 & 15.7 \\
DeepSeek-V4-Flash-Vision-Exp & 305B & 839 & 23.5 & 8.5 & 18.5 & 5 & 83 & 47.6 & 36.4 \\
Qwen3.6-27B & 27B & 88 & 24.9 & 8.4 & 17.7 & 4 & 1 & 18.1 & 8.2 \\
Qwen3.5-397B-A17B & 397B (17B) & 275 & 24.7 & 7.0 & 17.4 & 4 & 0 & 40.2 & 23.5 \\
Qwen3.6-35B-A3B & 35B (3B) & 32 & 17.6 & 4.9 & 11.2 & 6 & 0 & 14.4 & 9.3 \\
Qwen3-VL-235B-A22B-Thinking & 235B (22B) & 47 & 3.9 & 4.2 & 9.3 & 7 & 0 & 3.7 & 2.8 \\
InternVL3.5-38B & 38B & 20 & 1.9 & 4.0 & 5.9 & 10 & 48 & 3.1 & 2.5 \\
Qwen3.5-122B-A10B & 122B (10B) & 90 & 14.6 & 3.9 & 10.7 & 5 & 0 & 24.0 & 16.9 \\
Qwen3-VL-235B-A22B-Instruct & 235B (22B) & 1{,}234 & $-$1.8 & 3.8 & 6.7 & 9 & 54 & 21.0 & 11.3 \\
Qwen3.5-35B-A3B & 35B (3B) & 19 & 13.8 & 3.7 & 9.4 & 8 & 0 & 14.8 & 10.6 \\
Intern-S1 & 241B (28B) & 89 & 5.1 & 3.7 & 4.9 & 11 & 1 & 2.8 & 2.3 \\
Qwen3-VL-30B-A3B-Thinking & 30B (3B) & 17 & 3.9 & 3.5 & 8.3 & 8 & 0 & 2.6 & 2.1 \\
Gemma-4-E4B & 8B (4.5B) & 18 & 3.4 & 3.5 & 5.4 & 12 & 2 & 7.1 & 5.6 \\
Intern-S1-Pro & 1T (22B) & 657 & 7.1 & 3.4 & 6.7 & 8 & 18 & 11.5 & 7.5 \\
Qwen3.5-27B & 27B & 63 & 18.1 & 3.4 & 11.0 & 6 & 0 & 14.6 & 9.2 \\
Gemma-4-12B & 12B & 122 & $-$7.2 & 3.2 & 5.8 & 12 & 10 & 9.6 & 7.6 \\
Gemma-4-26B-A4B & 26B (4B) & 172 & 23.9 & 3.1 & 13.2 & 7 & 1 & 9.8 & 7.0 \\
Qwen3-VL-32B-Thinking & 32B & 26 & 6.4 & 3.0 & 7.0 & 12 & 0 & 2.8 & 2.2 \\
InternVL3.5-241B-A28B & 241B (28B) & 59 & 2.0 & 3.0 & 7.8 & 14 & 3 & 3.8 & 3.1 \\
Qwen3-VL-8B-Instruct & 8B & 836 & $-$3.7 & 2.9 & 4.3 & 9 & 268 & 68.1 & 50.8 \\
InternVL3.5-30B-A3B & 30B (3B) & 17 & $-$0.3 & 2.9 & 4.4 & 12 & 2 & 2.8 & 2.5 \\
Qwen3-VL-4B-Thinking & 4B & 61 & $-$1.2 & 2.8 & 4.7 & 14 & 0 & 3.2 & 2.7 \\
Qwen3-VL-8B-Thinking & 8B & 66 & $-$2.2 & 2.6 & 5.4 & 14 & 0 & 6.7 & 5.4 \\
InternVL3.5-14B & 14B & 14 & $-$3.0 & 2.5 & 3.8 & 9 & 7 & 3.4 & 2.6 \\
InternVL3.5-8B & 8B & 18 & $-$9.7 & 2.5 & 3.2 & 11 & 27 & 2.0 & 1.7 \\
InternVL3.5-GPT-OSS-20B-A4B & 20B (4B) & 15 & $-$4.1 & 2.5 & 4.7 & 10 & 50 & 2.0 & 1.6 \\
Qwen3.5-9B & 9B & 21 & 4.1 & 2.2 & 6.1 & 10 & 0 & 10.3 & 7.1 \\
InternVL3.5-4B & 4B & 15 & $-$4.4 & 2.2 & 3.4 & 12 & 93 & 1.9 & 1.6 \\
Qwen3-VL-4B-Instruct & 4B & 534 & $-$1.1 & 1.7 & 2.2 & 15 & 493 & 40.1 & 36.4 \\
Qwen3-VL-32B-Instruct & 32B & 263 & 0.2 & 1.7 & 4.0 & 9 & 71 & 30.7 & 20.0 \\
Qwen3.5-4B & 4B & 5 & $-$1.7 & 1.7 & 3.7 & 10 & 0 & 8.9 & 4.2 \\
Intern-S1-mini & 8B & 52 & $-$0.2 & 1.3 & 2.4 & 12 & 6 & 2.3 & 2.0 \\
InternVL3.5-2B & 2B & 23 & 0.5 & 1.2 & 1.3 & 13 & 550 & 0.7 & 0.1 \\
Qwen3-VL-30B-A3B-Instruct & 30B (3B) & 417 & 2.9 & 1.1 & 1.5 & 13 & 614 & 22.4 & 16.7 \\
Qwen3.5-2B & 2B & 31 & $-$5.0 & 0.7 & 1.8 & 12 & 5 & 7.4 & 3.7 \\
Gemma-4-E2B & 5.1B (2.3B) & 31 & $-$7.0 & 0.7 & 1.3 & 14 & 5 & 2.4 & 1.2 \\
Molmo2-4B & 4B & 14 & 1.2 & 0.7 & 0.8 & 13 & 742 & 1.3 & 0.7 \\
Molmo2-8B & 8B & 14 & $-$0.0 & 0.6 & 0.9 & 15 & 836 & 0.8 & 0.7 \\
InternVL3.5-1B & 1B & 16 & $-$3.1 & 0.1 & 0.5 & 14 & 567 & 1.6 & 0.7 \\
\midrule
Blind baseline & -- & -- & $-$13.9 & 4.7 & 4.7 & 13 & -- & -- & -- \\
Train prior & -- & -- & $-$13.9 & 2.6 & 8.3 & 12 & -- & -- & -- \\
Random & -- & -- & $-$16.7 & 0.2 & 2.1 & 16 & -- & -- & -- \\
\bottomrule

\end{tabular}
\caption{Scores of every solver on all 1{,}019 test cases ($\times 100$). \emph{Size}: parameters, with the active parameters of mixture-of-experts models in brackets. \emph{Cost}: the cost of the solver's pass over the test set, in US dollars: the API cost for frontier models, and for open models the GPU hours used at \$4.44 per H200 hour, the median rental price. \emph{Zero}: cause types, of 17, on which the solver's vIoP is zero. \emph{No answer}: cases that ended without an answer. \emph{Images} and \emph{Mpx}: mean images and megapixels received per case. Open models are ordered by vIoP.}
\label{tab:supp:full}
\end{table*}

\begin{table*}[!p]
\centering
\scriptsize
\setlength{\tabcolsep}{4pt}
\begin{tabular}{@{}lrrrrrrrrr@{}}
\toprule
 & \multicolumn{3}{c}{vIoP} & \multicolumn{3}{c}{Progress} & \multicolumn{3}{c}{Cause} \\
\cmidrule(lr){2-4}\cmidrule(lr){5-7}\cmidrule(l){8-10}
Solver & Agree & Disagree & Unsure & Agree & Disagree & Unsure & Agree & Disagree & Unsure \\
\midrule
Humans & 56.9 & 43.2 & 31.3 & 71.4 & 72.2 & 52.8 & 91.6 & 91.7 & 63.8 \\
\midrule
Claude Fable 5.2 & 49.9 & 43.5 & 27.2 & 65.0 & 66.4 & 47.6 & 82.6 & 90.0 & 74.9 \\
Claude Opus 5.5 & 42.9 & 28.0 & 18.2 & 60.1 & 49.0 & 35.3 & 82.8 & 77.2 & 59.0 \\
GPT-6 Astra & 48.4 & 31.5 & 25.9 & 62.1 & 53.2 & 39.2 & 85.6 & 72.2 & 53.7 \\
GPT-6.1 Sol & 48.5 & 31.5 & 25.5 & 59.6 & 54.2 & 39.8 & 81.3 & 70.6 & 51.9 \\
Gemini 3.1 Pro & 28.7 & 13.5 & 10.0 & 40.8 & 23.3 & 19.0 & 68.9 & 54.7 & 40.7 \\
\midrule
DeepSeek-V4.1-Flash & 27.9 & 20.7 & 11.1 & 38.4 & 31.3 & 23.7 & 53.2 & 40.3 & 31.0 \\
Qwen3.8-27B & 17.0 & 7.5 & 6.9 & 27.5 & 13.4 & 16.1 & 34.2 & 28.3 & 13.4 \\
Kimi-K2.6 & 12.3 & 11.2 & 5.5 & 26.4 & 19.2 & 13.7 & 46.3 & 33.5 & 23.2 \\
Gemma-4-31B & 11.2 & 6.7 & 4.3 & 22.4 & 17.1 & 8.9 & 29.2 & 34.0 & 7.6 \\
Muse-Glimmer-30B & 11.5 & 5.2 & 1.9 & 23.9 & 14.3 & 12.3 & 36.2 & 17.8 & 15.3 \\
DeepSeek-V4-Flash-Vision-Exp & 10.1 & 5.4 & 4.6 & 21.3 & 10.9 & 14.6 & 17.8 & 13.7 & 14.5 \\
Qwen3.6-27B & 9.8 & 6.3 & 1.4 & 21.5 & 10.6 & 7.0 & 34.1 & 21.8 & $-$8.4 \\
Qwen3.5-397B-A17B & 8.5 & 4.2 & 3.9 & 20.0 & 15.1 & 10.0 & 28.8 & 12.8 & 9.7 \\
Qwen3.6-35B-A3B & 5.5 & 2.1 & 1.4 & 12.7 & 6.7 & 5.7 & 24.7 & 10.7 & $-$13.1 \\
Qwen3-VL-235B-A22B-Thinking & 4.7 & 1.8 & 0.9 & 10.2 & 6.0 & 5.3 & 0.9 & 12.4 & $-$21.2 \\
InternVL3.5-38B & 4.6 & 1.2 & 1.5 & 6.9 & 2.1 & 2.7 & 2.6 & $-$9.6 & $-$12.8 \\
Qwen3.5-122B-A10B & 4.2 & 1.6 & 0.4 & 11.7 & 7.9 & 5.4 & 18.4 & $-$3.0 & $-$6.0 \\
Qwen3-VL-235B-A22B-Instruct & 4.4 & 0.7 & 0.4 & 7.5 & 1.7 & 3.2 & 1.4 & $-$18.3 & $-$13.9 \\
Qwen3.5-35B-A3B & 5.6 & 0.2 & 0.1 & 11.7 & 4.4 & 4.4 & 20.0 & 8.5 & $-$17.6 \\
Intern-S1 & 4.6 & 0.3 & 1.5 & 6.1 & 1.0 & 2.3 & 4.6 & 1.5 & 2.1 \\
Qwen3-VL-30B-A3B-Thinking & 4.8 & 3.4 & 0.0 & 10.4 & 6.4 & 3.1 & 11.5 & 4.4 & $-$20.2 \\
Gemma-4-E4B & 3.7 & 3.3 & 1.7 & 5.1 & 5.1 & 4.7 & 4.0 & 0.8 & $-$9.5 \\
Intern-S1-Pro & 3.5 & 0.8 & 1.7 & 7.2 & 3.0 & 3.9 & 10.9 & $-$0.8 & $-$10.1 \\
Qwen3.5-27B & 3.8 & 2.6 & 0.6 & 11.9 & 10.4 & 6.1 & 20.7 & 21.6 & 1.0 \\
Gemma-4-12B & 3.2 & 1.8 & 0.0 & 5.8 & 5.0 & 1.1 & $-$10.2 & 2.8 & $-$18.8 \\
Gemma-4-26B-A4B & 4.1 & 0.9 & 1.7 & 15.2 & 8.3 & 11.1 & 27.9 & 21.8 & 13.3 \\
Qwen3-VL-32B-Thinking & 3.8 & 1.6 & 0.0 & 8.1 & 5.9 & 2.0 & 9.3 & 7.6 & $-$7.2 \\
InternVL3.5-241B-A28B & 2.9 & 2.0 & 0.6 & 8.0 & 4.6 & 5.1 & 7.3 & $-$5.5 & $-$19.5 \\
Qwen3-VL-8B-Instruct & 2.4 & 1.4 & 1.7 & 4.4 & 1.7 & 1.9 & $-$7.0 & $-$2.4 & $-$9.7 \\
InternVL3.5-30B-A3B & 4.6 & 0.2 & 0.1 & 6.4 & 1.2 & 1.5 & 2.5 & $-$1.7 & $-$7.2 \\
Qwen3-VL-4B-Thinking & 2.3 & 0.1 & 1.4 & 4.1 & 1.9 & 3.6 & $-$0.3 & $-$11.0 & $-$14.6 \\
Qwen3-VL-8B-Thinking & 2.7 & 1.1 & 3.1 & 5.7 & 2.6 & 6.6 & 1.1 & $-$6.9 & $-$17.7 \\
InternVL3.5-14B & 2.8 & 1.4 & 0.1 & 4.0 & 1.6 & 1.7 & $-$2.6 & $-$7.8 & $-$3.5 \\
InternVL3.5-8B & 2.7 & 0.1 & 1.6 & 3.5 & 0.5 & 2.0 & $-$7.6 & $-$19.9 & $-$22.8 \\
InternVL3.5-GPT-OSS-20B-A4B & 2.6 & 0.0 & 3.3 & 5.0 & 1.3 & 5.9 & $-$3.3 & $-$21.1 & $-$7.2 \\
Qwen3.5-9B & 2.5 & 0.2 & 0.2 & 6.9 & 1.9 & 2.2 & 11.1 & $-$11.0 & $-$2.4 \\
InternVL3.5-4B & 1.8 & 3.8 & 3.1 & 3.5 & 4.1 & 3.6 & $-$5.4 & $-$4.7 & $-$8.5 \\
Qwen3-VL-4B-Instruct & 1.8 & 0.0 & 0.1 & 2.2 & 0.2 & 0.5 & 2.3 & $-$13.7 & $-$13.3 \\
Qwen3-VL-32B-Instruct & 1.4 & 0.3 & 1.8 & 4.2 & 2.3 & 2.3 & $-$0.0 & $-$5.3 & $-$0.2 \\
Qwen3.5-4B & 2.3 & 0.1 & 0.0 & 3.9 & 1.6 & 1.9 & $-$10.2 & 1.0 & $-$3.6 \\
Intern-S1-mini & 1.3 & 0.0 & 3.1 & 2.8 & 0.6 & 3.3 & $-$3.2 & 1.4 & 4.7 \\
InternVL3.5-2B & 1.0 & 2.1 & 3.2 & 1.1 & 2.3 & 3.8 & $-$1.3 & 2.0 & 2.6 \\
Qwen3-VL-30B-A3B-Instruct & 0.9 & 1.0 & 0.0 & 1.4 & 1.4 & 0.4 & 2.5 & 9.4 & $-$5.0 \\
Qwen3.5-2B & 1.4 & 0.0 & 1.6 & 2.6 & 0.5 & 2.8 & $-$6.8 & 1.5 & $-$8.6 \\
Gemma-4-E2B & 0.7 & 0.0 & 0.0 & 1.3 & 0.5 & 0.3 & $-$12.7 & 3.5 & $-$8.3 \\
Molmo2-4B & 0.4 & 0.6 & 1.6 & 0.6 & 0.7 & 1.6 & $-$0.3 & 12.4 & $-$3.9 \\
Molmo2-8B & 0.7 & 0.0 & 0.0 & 1.1 & 0.1 & 0.2 & $-$1.2 & $-$0.1 & 1.9 \\
InternVL3.5-1B & 0.1 & 0.5 & 0.1 & 0.3 & 0.7 & 1.0 & $-$5.3 & $-$2.2 & 5.5 \\
\bottomrule

\end{tabular}
\caption{Scores by review class ($\times 100$): the cases the two reviewers agreed on (728), disagreed on (149) and were unsure of (142). Each subset is scored on its own, as in \cref{tab:supp:full}.}
\label{tab:supp:review}
\end{table*}

\clearpage

\section{Sensors and data sources}
\label{sec:supp:data}

\noindent\textbf{Sensors.} The environment serves imagery from five sensors (\cref{tab:supp:sensors}). A solver sees them under neutral names that state their kind and sharpness, not the mission (\cref{sec:supp:protocol}).

\begin{table}[t]
\centering
\small
\setlength{\tabcolsep}{4pt}
\begin{tabular}{@{}lrrl@{}}
\toprule
Sensor & m/px & Revisit & Since \\
\midrule
MODIS & 250 & daily & 2000 \\
VIIRS & 350 & daily & 2018 \\
Landsat (RGB) & 30 & 8--16 d & 2013 \\
Sentinel-2 (RGB) & 10 & ${\sim}5$ d & 2015 \\
Sentinel-1 (SAR) & 10 & 6--12 d & 2015 \\
\bottomrule
\end{tabular}
\caption{Sensors served by the environment.}
\label{tab:supp:sensors}
\end{table}

\noindent\textbf{Attribution.} The pairs are built from the records of 57 sources, cited where each class is described (\cref{sec:supp:classes}). Several of them ask for a credit line beyond a citation, which we give here.
\begin{itemize}
\item OpenStreetMap (waterways, roads): \copyright\ OpenStreetMap contributors, data under the Open Database License.
\item SkyTruth Cerulean (oil slicks and their sources): licensed CC BY-SA 4.0; the records derived from it carry the same licence.
\item Statens vegvesen (NVDB, Trafikkdata): contains data under the Norwegian Licence for Open Government Data (NLOD) distributed by Statens vegvesen.
\item VigiEau drought orders: Licence Ouverte v2, Minist\`ere de la Transition \'ecologique, data.gouv.fr.
\item Voies navigables de France: notices to skippers; the records carry facts and the notice reference only.
\item MTBS: USDA Forest Service / U.S. Geological Survey, Monitoring Trends in Burn Severity, thematic burn severity.
\item LCMS: USDA Forest Service, Landscape Change Monitoring System.
\end{itemize}

\section{Class pipelines}
\label{sec:supp:classes}

This section describes how each of the 17 classes is built, in the order of the construction figure of the main paper (Fig.~2). For the cause and for the effect we state what the source provides (Sec.~4.1 of the main paper): the \emph{geometry} (we parse it), an \emph{anchor} (a \emph{hypothesis} of how the event shows in measurements, a \emph{rule} that grows the anchor into a footprint, a \emph{track} over the event's days, and a step to \emph{verify} it), or \emph{nothing} (hypothesis, track, verify with controls). For the link we state who \emph{provides} it, or how it is \emph{tested}: the \emph{rule}, the \emph{controls} and the \emph{cross-fit} (Sec.~4.2 of the main paper). A false-link rate is the rate at which a rule links control cases divided by the rate at which it links real candidates, on cells the rule was not tuned on: each rule is tuned on one cell of regions and periods and tested on the cell that differs in both, because an error measured on data that share space or time with the tuning data is optimistic~\cite{roberts2017cross,ploton2020spatial}. As good practice requires~\cite{olofsson2014good,stehman2019key}, we report each rate with a 95\% interval: a percentile bootstrap over the independent units (events, fires, rivers, places), with an exact or Wilson bound where a count is zero and the bootstrap is degenerate. It is an estimate, not a count of adjudicated errors. If wrong candidates are linked as often as controls, the share of wrong links among those accepted equals this ratio times the share of candidates that are wrong, so the ratio is an upper bound on it~\cite{storey2003fdr}, the logic by which matches to decoys estimate false identifications~\cite{elias2007target}; the bound holds only as far as the controls represent the ways a rule fails~\cite{schuemie2014interpreting}, which is why each class states what its controls remove. The ingredients of each rule, its data, its physical mechanism, the kind of threshold and its time scale, follow established practice; its threshold values are standard definitions, follow from a stated physical reason, or are set by the cross-fit; and every rule is tested on cases where the cause is absent. We report the held-out rate of each tested link as measured, with its interval. Regimes in which a rule does worse are not linked, as stated per class. Intervals are wide for the classes with few pairs; this reflects their sample size and is reported as such. Counts are linked pairs.

\subsection{Smoke and ash}

\noindent\textbf{Smoke $\leftarrow$ wildfire} (73{,}893 pairs, 2{,}000 kept). \emph{Effect, geometry provided}: analysts of NOAA's Hazard Mapping System (HMS) draw smoke polygons every day over North America~\cite{noaa_hms}; we merge a day's overlapping polygons and chain consecutive days into one episode. \emph{Cause, geometry provided} as points: the HMS fire detections of a day are clustered (5\,km, at least 3 points), each cluster's hull is the fire's footprint, and hulls are chained over days. \emph{Link tested}. \emph{Rule}: 60 wind back-trajectories leave each smoke polygon (5 points, 3 times, 4 heights) and run 72\,h on ERA5 winds~\cite{hersbach2020era5}; a trajectory reaches a fire when it passes within $\min(100, 25 + 0.2\,d)$\,km of its hull while it burns, $d$ being the distance travelled and 20\% of it the typical trajectory error.
The pair is linked when at least a minimum share of the trajectories reach the fire and no other fire of comparable reach and power is reached; where smoke and fire are closer than the trajectory error, the smoke must also lie downwind. Linking HMS smoke to fires by trajectories is established practice~\cite{brey2018smoke,pan2022wildfire,wen2023firesmoke}; those works accept a single trajectory or share the smoke among fires, whereas we require a share of trajectories and drop contested pairs. \emph{Controls}: the plume rotated by 90--270$^\circ$ about the fire. \emph{Cross-fit}: west and east of 100$^\circ$\,W, before and from 2016; the share (0.10--0.15), the near distance (50\,km) and the upwind limit (0.3) are tuned. The held-out false-link rate is 11.5\% [10.4, 12.5] over 4{,}269 linked pairs.

\noindent\textbf{Ash $\leftarrow$ volcanic eruption} (2{,}279 pairs). \emph{Effect, geometry provided}: each advisory of the Washington Volcanic Ash Advisory Center draws the observed ash cloud; per day we keep one cloud, a daylight satellite observation where there is one. \emph{Cause, geometry provided} as a point: the vent, from the Smithsonian Global Volcanism Program where its coordinate is precise to 100\,m and from the advisory otherwise, as a 2\,km circle. Consecutive advised days of one volcano form one eruption episode, bridging at most 2 missing days; 99.3\% of the 16{,}057 advised days fall in an eruption the Smithsonian catalogue records as ongoing. \emph{Link provided}: the advisory is issued for a named volcano and draws the cloud observed from it, so the analyst states the link in every record. No rule and no rate are involved.

\subsection{Oil slicks}

\noindent\textbf{Oil slick $\leftarrow$ vessel discharge} (1{,}294 pairs). \emph{Effect, geometry provided}: SkyTruth Cerulean segments the slick in a Sentinel-1 scene and an expert classifies it~\cite{skytruth_cerulean}. \emph{Cause, geometry provided} as a point: the ship's position at the time of the scene, from its broadcast track (1{,}220 ships) or, for ships that broadcast none, from its radar detection in the same scene (74), as a 0.5\,km circle. \emph{Link provided}: a Cerulean analyst verifies the ship as the likely source of this slick. As a check on the positions, the ship's track passes within 1\,km of the slick in the 12 hours before the scene for 1{,}184 of the 1{,}220 ships; this is not an independent test of the link, since the analyst sees the same track.

\noindent\textbf{Oil slick $\leftarrow$ offshore installation} (1{,}305 pairs). \emph{Effect, geometry provided}: as above, with the expert class infrastructure~\cite{skytruth_cerulean}. \emph{Cause, geometry provided} as a point: the structure's position in the inventory of fixed offshore infrastructure that Cerulean serves, as a 0.5\,km circle, over a window of 14 days either side of the scene since the inventory gives no dates. \emph{Link provided}: a Cerulean analyst verifies the structure as the likely source. The structure lies a median 0.41\,km from its slick, at most 3\,km.

\subsection{Floods}

\noindent\textbf{Flood $\leftarrow$ heavy rain} (352 pairs). \emph{Effect, anchor provided}: the Dartmouth Flood Observatory and NASA Earth Observatory report a flood with its place and dates. \emph{Hypothesis}: the flood shows as water beyond the usual in daily satellite flood maps. \emph{Rule}: the flood starts on the first flooded day of the stretch that holds the peak, against the 30 days before. \emph{Track}: the mapped water on the flooded days. \emph{Verify}: the same rule finds a flood at a random time in 9.9\% and at a random place in 2.1\% of the cases in which it finds the real one, and the satellite days agree with the reported dates within 3 days for 543 of 552 floods. \emph{Cause, nothing provided}: the reports name rain but do not record it. \emph{Hypothesis}: the rain shows in IMERG daily precipitation~\cite{huffman2023imerg}. A day is a rain day when the total over the flooded area reaches both the 95th percentile of the same calendar days in other years and 30\,mm a day. \emph{Track}: one period per rain day, on the connected rain system of that day. \emph{Verify}: with the controls of the link. \emph{Link tested}. \emph{Rule}: a rain day falls in a window of 1--14 days before the flood, to one day after it. A fixed window before the flood and a threshold from the place's own record follow event-based flood classification~\cite{stein2020floods}, which uses a 7-day window and the 90th percentile, and seasonal percentiles follow~\cite{froidevaux2015flood}. Both values of the bar are standard definitions of heavy rain: the 95th percentile defines very wet days in the climate-extremes indices~\cite{etccdi_indices}, and 30\,mm in 24 hours is a warning level for persistent rain~\cite{dwd_warnkriterien}. The floor guards against percentiles that are low in dry places and seasons: with a floor of 10\,mm the rule links 21--27\% as many of the floods with another cause as of the real ones, with 30\,mm 7--9\%, whatever the percentile (90--99). \emph{Controls}: the flood moved to a random time, to a random place, and 39 floods whose report names another cause (snowmelt, dam, ice). \emph{Cross-fit}: two groups of continents, before and from December 2008; the windows are tuned. The held-out rates are 5.7\% [3.3, 8.3], 0.7\% [0, 1.7] and 7.1\% [0, 22.7] (1 of 39); we report the largest.

\noindent\textbf{Flood $\leftarrow$ snowmelt} (159 pairs). \emph{Cause, nothing provided}. \emph{Hypothesis}: a mountain catchment's snowpack shows in ERA5-Land snow water equivalent~\cite{munozsabater2021era5land}, as shipped with the Caravan gauges~\cite{kratzert2023caravan,farber2025grdccaravan}. \emph{Track}: one period from melt onset (10\% of the snowpack gone) to melt-out (90\%), on the catchment's outline; a case needs a winter with at least the median snowpack. \emph{Verify}: with the controls of the link. \emph{Effect, nothing provided}. \emph{Hypothesis}: the flood shows at a gauge at least 50\,km down the river~\cite{lehner2013hydrosheds} as a peak inside the melt window that is in the top 10\% of the years. \emph{Track}: the days of high flow around the peak, on the river corridor above the gauge. \emph{Verify}: with the controls of the link. \emph{Link tested}, per river over decades and not per event. \emph{Rule}: the mountains' seasonal snowpack and the lower gauge's spring peak correlate across years (Spearman), the statistic used to identify snowmelt-driven floods~\cite{berghuijs2016floods,curry2018fraser}. \emph{Controls}: the correlation must beat the years shuffled 2{,}000 times ($p<0.05$) and the snowpack of 10 snowy catchments 300--1{,}500\,km away; the false share among accepted rivers is at most 5\% of the rivers tested divided by those accepted~\cite{storey2003fdr}. \emph{Cross-fit}: North America and elsewhere, snow years 1982--2002 and 2003--2023; the catchment's elevation, snowpack and share of the lower basin are tuned over 108 settings. The two cells outside North America reach 15.9\% and 22.2\%, higher than any class we link, and are not linked. The held-out rate of the class is 14.5\% [10.6, 18.7], taken over all four cells so that it does not depend on which cells are linked (12.0\% [7.4, 16.9] over the two linked ones); the control rate is fixed by the test, so these intervals treat the number of chance passes as Poisson.

\noindent\textbf{Inundation $\leftarrow$ dam} (102 pairs). \emph{Cause, geometry provided} as a point: the barrier and its year in Global Dam Watch~\cite{lehner2024gdw}, as a 1\,km circle. \emph{Effect, geometry provided}: the reservoir outline of the same database; the dates of the filling are read from Sentinel-1, where water is darker than 0.65 times a ring of land around the outline. \emph{Link provided}: the database lists dam and reservoir as one entry. We add a test that the valley filled when the dam was built: dry before, a jump in water around the dam's year, water that stays, upstream of the dam and not downstream. \emph{Controls}: 180 reservoirs built before 2000 given a pretend year, and 306 outlines moved 20--50\,km. \emph{Cross-fit}: Asia and elsewhere, 2015 and 2016--2022; three limits are tuned. No control passes on the held-out cells (0 of 130 and 0 of 261), a rate of 0\% with an exact upper limit of 7.2\%. This class reads Sentinel-1 and so holds only fillings that radar can see.

\noindent\textbf{Flood $\leftarrow$ glacial lake outburst} (706 pairs). \emph{Cause, geometry provided} as a point: the lake and the date of its outburst in two databases~\cite{lutzow2023glof,shrestha2023hmaglofdb}, kept when dated to within 2 days, as a circle of the lake's mapped area (at least 1\,km in radius). \emph{Effect, anchor provided}: the databases state a flood below the lake through an impact point, a gauged discharge or reported damage. \emph{Hypothesis}: the flood follows the river below the lake~\cite{lehner2013hydrosheds}. \emph{Rule}: the river from the lake to the reported impact point, to the named gauge or place, or otherwise over its first 3--10\,km. \emph{Track}: one period, the cause's days. \emph{Verify}: of 64 named gauges with a known position, 57 are located within 5\,km (89\%); the fixed length is cross-fitted over basins and periods on the outbursts with a reported reach, and is longer than that reach in 10.1\% [7.1, 14.3] of held-out cases. \emph{Link provided}: the databases record the flood as that of this outburst.

\subsection{Ship traffic}

\noindent\textbf{Ship disruption $\leftarrow$ fog} (23 pairs). \emph{Cause, geometry provided}: the zones of the U.S. National Weather Service's dense fog advisories, on land and at sea, for the days they are in force. \emph{Effect, nothing provided}. \emph{Hypothesis}: fog stops vessels, which shows in their broadcast positions as hours without movement. A place has a gap day when its moving commercial vessels fall to half the 30-day median or less, and a stoppage when no vessel moves for at least 3 hours in which at least 2 are usual. A drop in vessel activity against normal, at busy places only, follows the detection of port disruptions~\cite{verschuur2020ports}, which leaves fog out because it is too short for daily counts; we therefore count hours. \emph{Track}: the waterway lines in the gap cells, per day. \emph{Verify}: 5 of 9 independently documented fog closures show a gap, against 12\% in the same season of other years. \emph{Link tested}. \emph{Rule}: a stoppage of enough hours during advisory hours, at the place on the first gap day or the day before, with enough usual traffic and no competitor (strong wind, a tropical cyclone, a casualty, a river in flood, heavy rain); that fog closes ports is documented~\cite{cao2019weather}. \emph{Controls}: the advisory hours of the same place taken from 1--3 years earlier or later. \emph{Cross-fit}: alternating 1$^\circ$ bands of longitude, 2017--2020 and 2021--2024; four limits are tuned. In two cells no setting stays within 10\% and nothing is linked. The held-out rate is 14.3\% [7.0, 24.9].

\noindent\textbf{Ship disruption $\leftarrow$ river flood} (48 pairs). \emph{Effect, anchor provided}: the U.S. Army Corps of Engineers logs each stoppage of a lock with its times and reason~\cite{usace_lpms}; we keep closures of the whole lock of at least 12 hours. \emph{Hypothesis}: traffic stops on the waterway around the lock. \emph{Rule}: the waterway within 10\,km of the lock. \emph{Track}: one period over the closure. \emph{Verify}: where vessel positions can show it, traffic stopped in 52\% of the closures against 1.2\% at the same locks in other years, and in 96\% within 5\,km of the lock falling to 61\% at 20--40\,km; closures during which traffic kept moving are left out. \emph{Cause, anchor provided}: the logged reason names high water or flood at the lock. \emph{Hypothesis}: the river outside its low-flow channel shows as water in Sentinel-1. \emph{Rule}: water below a backscatter threshold on the pass with the most extra water, inside the floodplain and connected to the river; the threshold is cross-fitted (Upper Mississippi and elsewhere, 2018 and later). \emph{Track}: one period over the closure. \emph{Verify}: against monthly surface water~\cite{pekel2016water}, held out, recall 0.78 and precision 0.88; against Sentinel-2, 0.73 and 0.95. \emph{Link provided}: the Corps states the flood as the reason for the closure. By exception this class keeps only closures whose flood is visible in Sentinel-1 (at least 5\,km$^2$ of extra water), which occurs in 31\% of closure years against 11\% of other years.

\noindent\textbf{Ship disruption $\leftarrow$ water shortage} (267 pairs). \emph{Effect, anchor provided}: the notices to skippers of Voies navigables de France state each restriction, its dates and its stretch as kilometer points between named locks. \emph{Hypothesis}: the kilometer points lie along the mapped waterway. \emph{Rule}: the points are placed with a reference of 8{,}386 located points and joined along OpenStreetMap waterway lines. \emph{Track}: one period per change in the set of restricted stretches. \emph{Verify}: located points left out of the reference are placed with a median error of 0.05\,km (90th percentile 0.32\,km). \emph{Cause, anchor provided}: the notice's coded reason states that the water resource is insufficient. \emph{Hypothesis}: the shortage shows as feeder reservoirs drawn down and as land along the waterway drier than in a normal year. \emph{Rule}: the feeder reservoirs that the notices name (9 records) and otherwise the restricted stretches themselves. \emph{Track}: one period over the window of the notices. \emph{Verify}: 57\% of the records lie under an official drought order of level alert or above during their window, against 22\% of the same stretches and days in years without a shortage. \emph{Link provided}: the authority states the measure and its reason in the same notice.

\subsection{Sediment plumes}

\noindent\textbf{Sediment plume $\leftarrow$ river discharge} (265 pairs). \emph{Cause, nothing provided}. \emph{Hypothesis}: a discharge pulse shows at the river's lowest gauge as a run of days at or above the 95th percentile of its 2016--2025 record; pulses defined by a percentile of the river's own record follow~\cite{richter1996iha}, which uses the 75th. \emph{Track}: one period over the pulse, on the last 30\,km of the river~\cite{altenau2021sword}. \emph{Verify}: with the controls of the link. \emph{Effect, nothing provided}. \emph{Hypothesis}: the plume shows in daily 4\,km satellite suspended matter~\cite{cmems_globcolour} within 20\,km of the mouth. A day passes when the near concentration is at least 1\,mg/L and several times its baseline, the median of low-flow days of the same season in other years, as in~\cite{dipolito2016rst}, and when it rises more than a far band at 40--80\,km, since a plume must exceed its background~\cite{tavora2023plumes} and wind stirs both bands. \emph{Track}: the cells above baseline connected to the mouth, per passing day. \emph{Verify}: with the controls of the link. \emph{Link tested}. \emph{Rule}: at least two passing days, one turbid day off a mouth being common without a pulse, from one day before the pulse to 10 days after its end, plumes responding within 0--3 days and lasting days to weeks~\cite{fernandeznovoa2017tagus,nezlin2005plumes}; the mouth must also respond to pulses in other years; a pair with a neighbouring river within 40\,km in pulse is not linked, since plumes of neighbours merge~\cite{constantin2018gironde,osadchiev2017plumes}. \emph{Controls}: the same window in other years without a pulse. \emph{Cross-fit}: west and east of 85$^\circ$\,E, 2016--2020 and 2021--2025; five limits are tuned. The held-out rate is 15.3\% [10.2, 21.7] (145 of 6{,}404 control windows against 265 of 1{,}795 real ones), the highest of the linked classes. Mouths above 45$^\circ$ of latitude are left out by design: their flow is dominated by snowmelt freshets, long seasonal rises that the low-flow baseline cannot tell from pulses, and ocean colour has long winter gaps there. Africa and South America are left out because gauges there often lie far up the main stems, as in Brazil, and the coasts are turbid through much of the year. The controls confirm both exclusions: windows without a pulse pass 56--78\% as often as pulses above 45$^\circ$, and 35--39\% on the two continents.

\subsection{Road traffic}

\noindent\textbf{Road disruption $\leftarrow$ wildfire} (51 pairs). \emph{Cause, geometry provided}: the fire's mapped perimeter, from the U.S. interagency records and Canada's burned-area composite~\cite{hall2020nbac}; its days and daily footprints are the hull of the VIIRS active-fire detections~\cite{schroeder2014viirs} inside the perimeter so far, whose final extent matches the perimeter with a median overlap of 0.94. \emph{Effect, nothing provided}. \emph{Hypothesis}: a closure empties the road, which shows at permanent traffic counters. A counter drops when its daily volume falls below the median of the same weekday in the four weeks before, the baseline of traffic studies of wildfires and floods~\cite{wolshon2026maui,rohaert2023kincade,woo2017fortmcmurray,praharaj2021flooding}, by more than the same window does in the three years before and after. \emph{Track}: the route between the outermost dropping counters, over the days of the drop. \emph{Verify}: with the controls of the link. \emph{Link tested}. \emph{Rule}: a counter on a route that crosses the perimeter drops, and the fire is detected within 1\,km of the route no later than a day after the traffic minimum and at most 14 days before it; a pair with another fire at the same road is not linked. \emph{Controls}: the same counters in other years; counters off the route at the same distance from the fire; the counters on another fire's dates. \emph{Cross-fit}: northern and southern states and provinces, 2016--2020 and 2021--2025; the drop, the distance along the route and the window are tuned. The held-out rate, the largest of the three controls, is 7.6\% [5.2, 20.4].

\noindent\textbf{Road disruption $\leftarrow$ landslide} (895 pairs: 796 from the Norwegian road authority, 99 from emergency mapping). \emph{Norway. Cause, anchor provided}: the road database registers each slide where it met the road, with its day, type and height drop. \emph{Hypothesis}: the slide came down the slope above. \emph{Rule}: the steepest climb on the Copernicus elevation model from the road, up to the registered height drop, widened by the blocked length. \emph{Track}: one period, the slide day. \emph{Verify}: on the 100 slides that emergency mapping draws across a road (below), the same rule, given only the slide's stretch on the road and the two registered classes, covers a median 100\% (mean 80\%) of the mapped slide above the road and contains its highest point in 75; a circle of the same area at the road covers a mean 73\% and contains the highest point in 56. \emph{Effect, geometry provided}: the registered closed stretch and its dates (405 records), otherwise the slide's position on the road. \emph{Link provided}: the authority registers the slide as having closed the road to all traffic. \emph{Emergency mapping. Cause, geometry provided}: landslide polygons drawn by Copernicus Emergency Management Service analysts~\cite{copernicus_ems}. \emph{Effect, anchor provided}: the same analysts grade road segments as destroyed. \emph{Hypothesis}: the block stops traffic on the roads that depend on the destroyed segment. \emph{Rule}: the roads cut off behind the block and up to the first junction with a detour, on OpenStreetMap. \emph{Track}: one period, from the event day to the day of the mapped image. \emph{Verify}: at 398 Norwegian closures the same rule covers the registered stretch (median recall 1.0). \emph{Link tested}. \emph{Rule}: the slide polygon overlaps a road graded destroyed; nothing is tuned. \emph{Controls}: each slide moved 0.5--3\,km within the mapped area. Over four cells (the Americas and elsewhere, before and from 2024) the rate is 13.9\% [6.9, 25.8].

\subsection{Forest loss}

\noindent\textbf{Forest loss $\leftarrow$ wildfire} (279 pairs). \emph{Cause, geometry provided}: the fire perimeters of Monitoring Trends in Burn Severity (MTBS)~\cite{eidenshink2007mtbs}, with days and daily footprints from VIIRS detections~\cite{schroeder2014viirs} as for roads (median overlap with the perimeter 0.92). \emph{Effect, nothing provided}. \emph{Hypothesis}: a stand-replacing fire leaves no trees over 5\,m, the height that defines forest loss~\cite{hansen2013forest,tyukavina2022fire}. A patch of at least 0.5\,ha inside the perimeter was closed forest the year before and burned at high severity; it is kept when a GEDI lidar pass~\cite{dubayah2020gedi} after the fire finds most shots below 5\,m where shots before the fire, or in the forest still standing around it, were above; when it stays open in later years; and when no logging or clearing is mapped on it and no other fire covers it, since salvage logging is a separate agent of loss~\cite{sims2025drivers,tyukavina2022fire}. \emph{Track}: the kept patches, on the days of the lidar passes. \emph{Verify}: with the controls of the link. \emph{Link tested}: that the fire killed the canopy is MTBS's statement; that the stems are gone because of it is tested. \emph{Controls}: patches that have their own shots before the fire, which show how often the surrounding forest wrongly stands in for them; and blocks of unburned forest, which show how often standing forest passes as cleared. \emph{Cross-fit}: the Pacific states and the others, fires up to 2020 and later; the height asked of the surrounding forest is tuned. The held-out rate, the sum of the two controls, is 4.9\% [3.3, 10.0].

\noindent\textbf{Forest loss $\leftarrow$ landslide} (160 pairs). \emph{Cause, geometry provided}: landslide polygons of at least 0.5\,ha drawn by Copernicus Emergency Management Service analysts on images taken after the event~\cite{copernicus_ems}. \emph{Effect, nothing provided}. \emph{Hypothesis}: a slide removes the forest it crosses, which shows as loss in the Global Forest Change maps~\cite{hansen2013forest}; landslides are a recognised natural driver of that loss~\cite{sims2025drivers}. A patch of at least 0.5\,ha inside the polygon had tree cover of 30\% or more and is lost in the year of the event or the next. \emph{Track}: the patches, for 30 days from the image. \emph{Verify}: with the controls of the link. \emph{Link tested}. \emph{Rule}: the patch has no mapped burn~\cite{giglio2018mcd64} and lies under no other event's slide, fire and logging being the known competitors of landslide signals in vegetation loss~\cite{milledge2022landslides}; an event that cleared forest across its whole mapped area links none of its slides, since loss inside a slide is then not specific to it: storms, windthrow and landslides are one class of natural loss in these maps~\cite{sims2025drivers}, which record storm blowdowns as loss~\cite{hansen2013forest}. An event counts as such when its shifted polygons lose forest more than 15\% as often as its slides, as after Hurricane Matthew in Haiti (33 of 196 shifted polygons against 6 of 20 slides). \emph{Controls}: each polygon shifted 600--1{,}500\,m onto forest clear of every mapped slide. \emph{Cross-fit}: the Americas and elsewhere, events up to 2020 and later; a cut-off for flat ground is tuned, and every fold chooses none. The held-out rate is 3.5\% [1.2, 5.9] (37 of 4{,}297 shifted polygons against 168 of 679 slides); with the two event-wide events kept in, it is 6.6\% [1.8, 16.6].

\subsection{Icebergs}

\noindent\textbf{Drifting iceberg $\leftarrow$ ice shelf calving} (54 pairs). \emph{Cause, anchor provided}: a press release of the U.S. National Ice Center names each large iceberg, with the shelf or glacier it broke from, a position and a date. \emph{Hypothesis}: the break took place at the berg's first position, shortly before it was reported. \emph{Rule}: a window of 14 days placed on the stated break day or, without one, ending on the first report, on a circle of the berg's length. \emph{Track}: one period. \emph{Verify}: for the 9 bergs with a stated break day, the first report follows the break by at most 12 days; no independent ice-front record is used. \emph{Effect, geometry provided} as points: the daily positions and axis lengths of the berg in the Antarctic Iceberg Tracking Database~\cite{budge2018iceberg}, as a circle of the berg's length at each observed position (a median 338 positions over 805 days). \emph{Link provided}: the release states the parent shelf of the named berg; no berg is assigned to a shelf by distance. The berg is joined to its track by name, and the stated position must lie within 150\,km of the track, a check on gross errors only.

\begin{figure*}[!t]
  \centering
  \includegraphics[width=\textwidth]{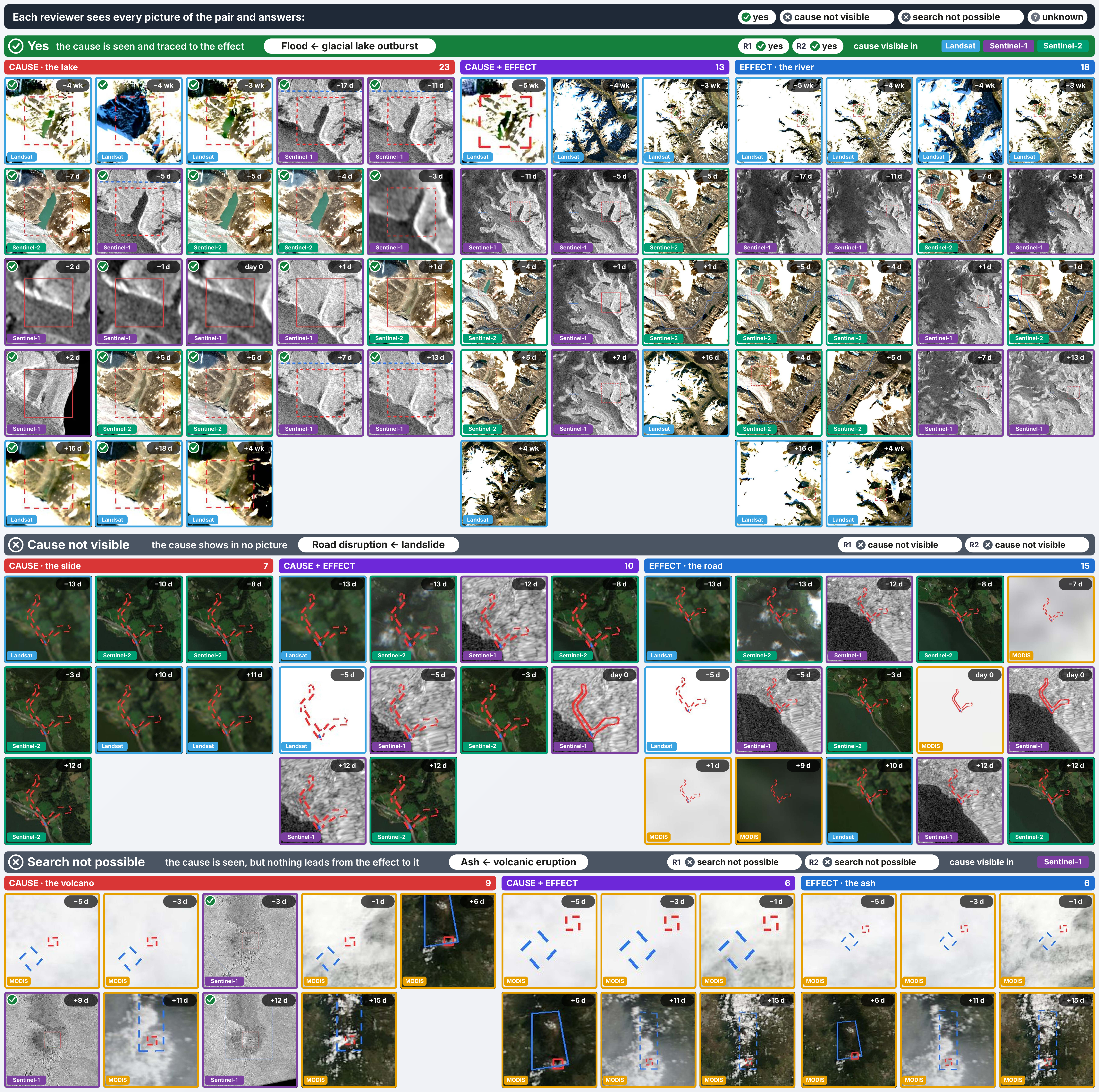}
  \caption{Human review: the four answers.}
  \label{fig:supp:review_answers}
\end{figure*}

\begin{figure*}[!t]
  \centering
  \includegraphics[width=\textwidth]{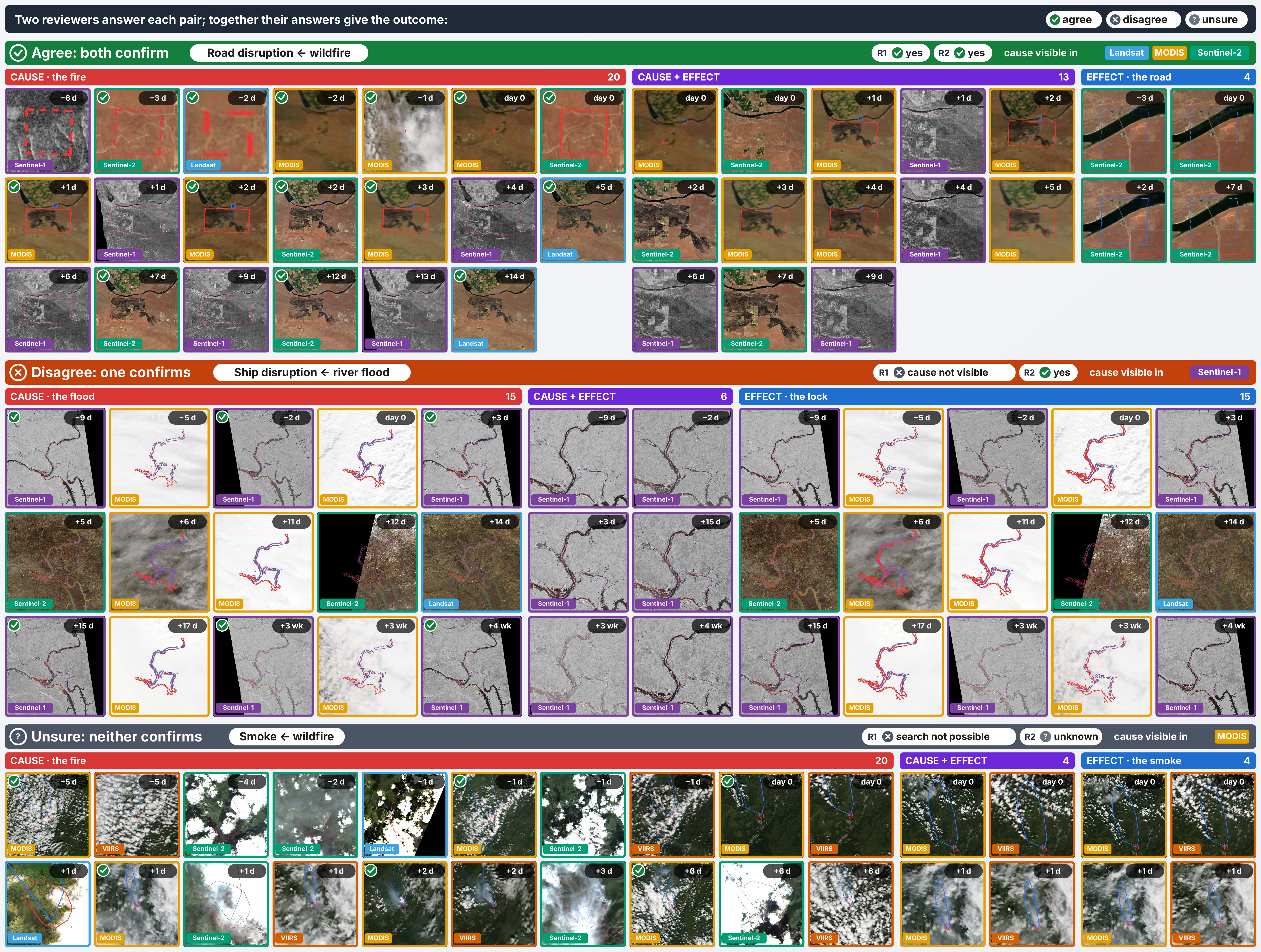}
  \caption{The outcomes after review.}
  \label{fig:supp:review_outcomes}
\end{figure*}

\section{Human review}
\label{sec:supp:review}

\noindent\textbf{Protocol.} Two reviewers judge each reviewed pair on its own review sheet, which shows imagery of the cause, of the effect and of both together, with their footprints drawn: for each sensor, days spread over the event and over a margin before and after it, whose length is set per class, from days to months. For each pair a reviewer answers one question, whether the pair is real and can be traced in what is shown, with one of four verdicts: \emph{yes}; \emph{cause not visible}; \emph{search not possible}, when the cause shows but a search from the effect could not reach it; and \emph{unknown} (\cref{fig:supp:review_answers}). The review also marks the sensors in which the cause shows; these marks define when a solver has seen the cause (\cref{sec:supp:results}). A pair is \emph{agreed} when both reviewers answer yes, \emph{disagreed} when one does, and \emph{unsure} when neither does (\cref{fig:supp:review_outcomes}). In total 2{,}776 of the 10{,}239 pairs are reviewed (\cref{tab:supp:review_counts}).

\noindent\textbf{Agreement.} The two reviewers give the same answer, yes or not yes, on 71\% of the reviewed pairs, with little difference between the pairs whose link the source provides (71\%) and those whose link a rule tests (70\%). Per class the rate ranges from 50\% to 100\% (\cref{tab:supp:review_counts}).

\begin{table*}[t]
\centering
\scriptsize
\setlength{\tabcolsep}{4pt}
\begin{tabular}{@{}lllrrrrrr@{}}
\toprule
Effect & Cause & Link & Pairs & Agree & Disagree & Unsure & Unreviewed & Agreement \\
\midrule
Smoke & Wildfire & tested & 2{,}000 & 131 & 170 & 68 & 1{,}631 & 0.54 \\
Smoke & Volcano & provided & 2{,}279 & 69 & 90 & 299 & 1{,}821 & 0.80 \\
Oil slick & Vessel & provided & 1{,}294 & 169 & 76 & 70 & 979 & 0.76 \\
Oil slick & Installation & provided & 1{,}305 & 153 & 137 & 24 & 991 & 0.56 \\
Flood & Heavy rain & tested & 352 & 252 & 89 & 11 & 0 & 0.75 \\
Flood & Dam & provided & 102 & 85 & 15 & 2 & 0 & 0.85 \\
Flood & Snowmelt & tested & 159 & 56 & 44 & 20 & 39 & 0.63 \\
Flood & Glacial lake & provided & 706 & 27 & 23 & 13 & 643 & 0.63 \\
Sediment plume & River discharge & tested & 265 & 79 & 27 & 13 & 146 & 0.77 \\
Forest loss & Wildfire & tested & 279 & 147 & 37 & 10 & 85 & 0.81 \\
Forest loss & Landslide & tested & 160 & 64 & 17 & 7 & 72 & 0.81 \\
Drifting iceberg & Calving & provided & 54 & 31 & 13 & 10 & 0 & 0.76 \\
Ship disruption & River flood & provided & 48 & 16 & 24 & 8 & 0 & 0.50 \\
Ship disruption & Fog & tested & 23 & 23 & 0 & 0 & 0 & 1.00 \\
Ship disruption & Water shortage & provided & 267 & 15 & 16 & 4 & 232 & 0.54 \\
Road disruption & Wildfire & tested & 51 & 33 & 11 & 7 & 0 & 0.78 \\
Road disruption & Landslide & provided & 895 & 16 & 23 & 32 & 824 & 0.68 \\
\midrule
All & & & 10{,}239 & 1{,}366 & 812 & 598 & 7{,}463 & 0.71 \\
\quad link provided & & & & 581 & 417 & 462 & & 0.71 \\
\quad link tested & & & & 785 & 395 & 136 & & 0.70 \\
\bottomrule
\end{tabular}
\caption{Review of the pairs, per class. \emph{Link}: provided by the source or tested by a rule; a class with both routes is counted under the route of most of its pairs. \emph{Agreement}: the share of reviewed pairs on which the two reviewers give the same answer, yes or not yes.}
\label{tab:supp:review_counts}
\end{table*}

\begin{figure*}[!t]
  \centering
  \includegraphics[width=\textwidth]{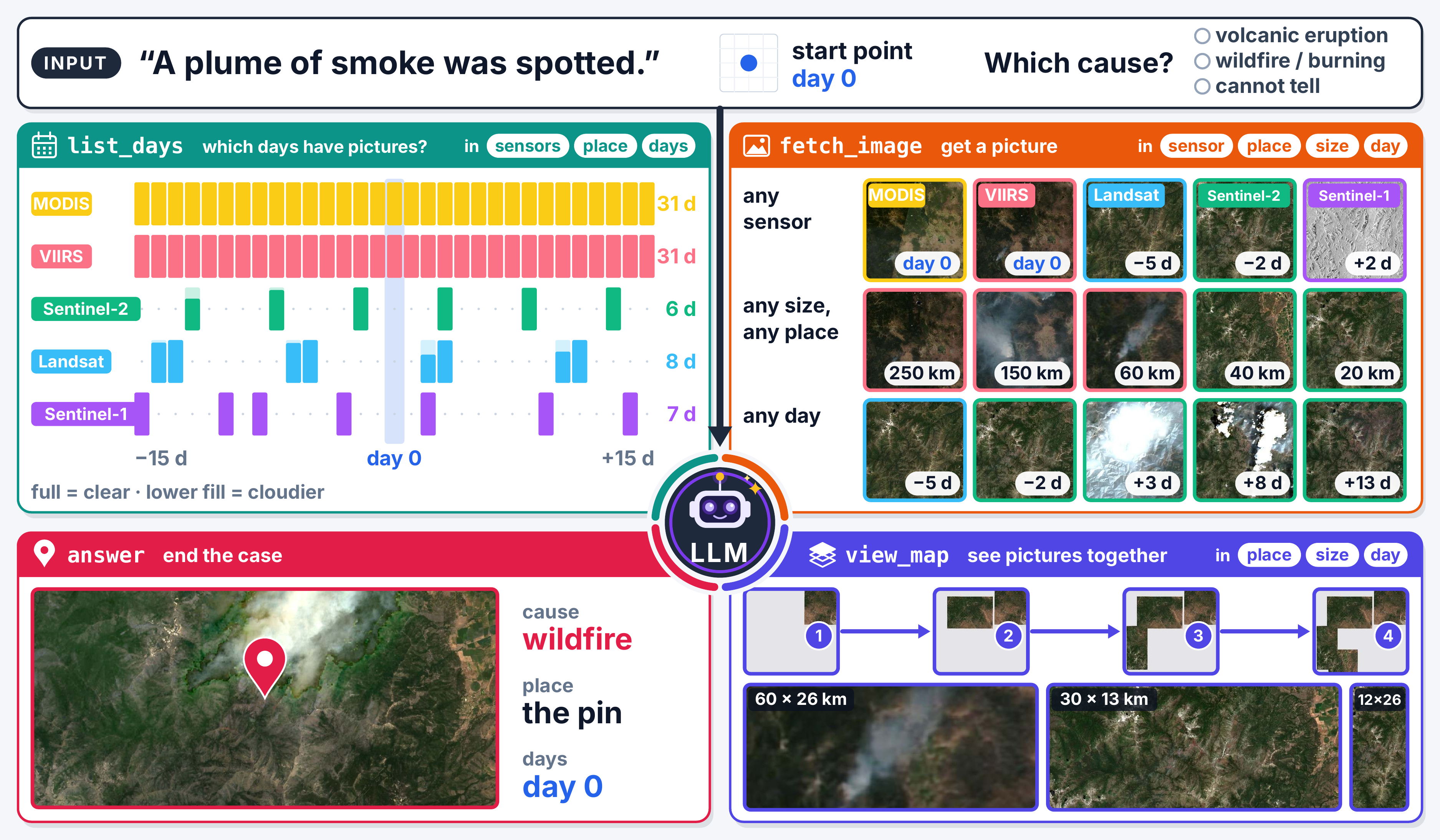}
  \caption{The agent and its four tools.}
  \label{fig:supp:agent}
\end{figure*}

\section{Task and protocol}
\label{sec:supp:protocol}

\noindent\textbf{What a solver receives.} A model receives one system prompt and then the brief of the case. The system prompt, given in full in \cref{sec:supp:prompt}, describes the task, the four tools and the five sensors, and ends with the search guide that human solvers read in the web interface. Sensors carry neutral names: the two daily low-resolution photos are MODIS and VIIRS, the high-resolution photo is Sentinel-2, the medium-resolution photo is Landsat and the radar is Sentinel-1. Positions are given in kilometres east and north of the start point and days as offsets from day 0; no coordinate, date or place name is shown.

\noindent\textbf{The brief.} The brief is the first message of a case and has four parts: the effect, as one sentence without place or date, seen at the start point on day 0; the cause options of that effect, each with a one-line definition, and \emph{cannot tell}; the days with imagery near the start point, per sensor, with the cloud cover of each scene; and the picture budget.

\noindent\textbf{Tools} (\cref{fig:supp:agent}). \emph{list\_days} returns the days with imagery over an area, per sensor, between two days, and is free. \emph{fetch\_image} returns one picture of one sensor, one area and one day, at most 1{,}000 pixels on a side; it counts against the budget only when a picture comes back. \emph{view\_map} draws the pictures already received for one day together, over any area, and is free. \emph{answer} gives the cause type, one point and one day or a window of days, and ends the case. An area is a rectangle given by its centre and its width and height, from 2\,m to 4{,}000\,km. The result of a picture request states what was returned, for example: ``picture p12: highres\_photo, day $-67$, $100 \times 100$ px, 10\,m per pixel; top-left corner $-0.5$\,km east, 0.5\,km north; bottom-right corner 0.5\,km east, $-0.5$\,km north; 12 of 322 pictures used''.

\noindent\textbf{Messages of the harness.} Besides tool results, a model can receive three messages. When a reply contains no tool call: ``No tool call found. Call one of the tools.'' When the next request would no longer fit the context or the budget is used up: ``Answer now: call answer.'' When a reply is cut at the reply cap without a tool call, a notice that the reply was cut. The two families without a native tool-calling format, InternVL3.5 and Molmo~2, also receive a text format: each reply ends with one call, a JSON object with the tool's name and arguments between \texttt{<tool\_call>} tags, and only the first call of a reply is run.

\noindent\textbf{Budget and limits.} A model may receive as many pictures as fit in its context window after the system prompt, the brief and a reserve for its replies, at most 500. A case ends when the solver answers, when it exhausts its budget and does not answer when asked once, or when it reaches 2{,}000 tool calls. The longest episode that ended in an answer used 1{,}657 tool calls, and the longest human search requested 262 pictures (median 9).

\noindent\textbf{Goal progress in detail.} For each answered day, goal progress measures how much of the way from the start to the cause the answer has covered, in space and in time. In space it is one minus the distance from the answered point to the cause's footprint of that day, divided by the distance from the start point to the footprint of the start day; in time it is one minus the days from the answered day to the cause's window, divided by the days from the start day to the window. Both are clipped to $[0, 1]$, the day scores the smaller of the two, and goal progress is the mean over the answered days; it is zero when the cause type is wrong. Where the start already lies on the cause in one dimension, as for 342 of the 1{,}019 cases in space and 589 in time, that dimension scores 1 if the answer is on the cause there and 0 otherwise. An answer at the start point on the start day therefore gains nothing beyond what the start already holds: given even the true cause type, it reaches 8.7 goal progress, the same as its vIoP. Over the humans and the 48 models, goal progress ranks the solvers almost as vIoP does (Spearman $\rho = 0.96$).

\subsection{System prompt}
\label{sec:supp:prompt}

The text below is the system prompt as every model receives it, for a budget of 500 pictures.

\medskip

{\footnotesize
\noindent You are told what was seen from space (the effect), where (the START POINT) and when (DAY 0). Find its cause: which cause class, where (one point on the cause itself, not on the effect) and when (one day, or a window of days).

\smallskip\noindent\textbf{HOW IT WORKS}

\noindent 1. Look. Positions are kilometres east and north of the start point (negative = west / south); days are counted from day 0 (negative = before). No date or coordinate is shown, and there is no base map: names and places were removed on purpose. That one point and one day are all you get.

\noindent 2. Request pictures. Choose an area (its centre in km east/north and its width and height in km, any rectangle), a day and a sensor: one picture of that area on that day. A picture has at most 1000 pixels on a side, so a large area means coarse pixels: zoom in (request a smaller area) to see detail. A request that brings nothing back costs nothing. The fewer pictures you need, the better; you can receive at most 500.

\noindent 3. Move in space and time. Look at the days before and after; request a new area to look nearby or upstream. Think about the physics: smoke drifts from a fire, flood water comes from upstream, an oil streak trails a ship.

\noindent 4. Answer. Choose the cause from the options, give one point on it (required, unless you answer cannot\_tell) and say when it happened: one day, or a window of days when your pictures bracket it. The answer is final.

\smallskip\noindent\textbf{TOOLS}

\noindent - list\_days: which days have a picture over an area, per sensor (free).

\noindent - fetch\_image: one picture, of one sensor, one area, one day (counts against your 500 pictures if one comes back).

\noindent - view\_map: the map as a human sees it: all your pictures of one day drawn together where they belong, over any area (free; it shows only pictures you already have).

\noindent - answer: your final answer.

\smallskip\noindent\textbf{SENSORS}

\noindent - lowres\_daily\_a (Daily low-res photo): a wide daily colour photo of the whole Earth, like a weather-satellite view. Sharpness: coarse: one pixel is 250 m, so you see regions, not objects. How often: every day. Where: everywhere, land and sea. Ruined by: cloud (you see the cloud instead); dark in polar winter. Good for: big things: smoke plumes, dust, floods over whole valleys, snow cover, fog banks.

\noindent - lowres\_daily\_b (Daily low-res photo): the same kind of wide daily colour photo, from a second satellite. Sharpness: coarse: 250 m per pixel. How often: every day. Where: everywhere, land and sea. Ruined by: cloud; dark in polar winter. Good for: the same as the other daily low-res photo; a second look on the same day.

\noindent - highres\_photo (High-res photo): a sharp colour photo, close to what you would see from a plane. Sharpness: sharp: 10 m per pixel, you can see fields, roads, rivers, burn scars, a dam. How often: about every 5 days. Where: land and coasts only: it does not photograph the open sea. Ruined by: cloud: a cloudy day shows cloud, not the ground. Good for: seeing exactly what happened on the ground.

\noindent - radar (Radar): a radar image: grey, not a photo. It measures roughness, not colour. Sharpness: sharp: 10 m per pixel. How often: about every 6 days. Where: everywhere, including the open sea. Ruined by: nothing: it works through cloud and at night. Good for: water (floods look black), oil slicks (dark streaks), ships (bright dots), ice; hard to read on land.

\noindent - medres\_photo (Medium-res photo): a colour photo a bit less sharp than the high-res one. Sharpness: medium: 30 m per pixel. How often: about every 8 days. Where: land and coasts only. Ruined by: cloud. Good for: a second sharp look when the high-res photo has no pass or is cloudy.

\smallskip\noindent\textbf{SEARCH GUIDE}

\smallskip\noindent\textbf{General}

\noindent You start at a place and day where the effect was observed. The cause is usually somewhere nearby, earlier or on the same day. Search outward in space and back in time.

\noindent Answer with one point on the cause itself, not on the effect, and one day. Give a date range only when your images bracket the event, for example the last image before and the first image after.

\noindent Zoom in before you place the pin. A pin placed on a wide image can be off by kilometres.

\noindent Some imagery is corrupt (black areas, heavy cloud, stripes). If so, try a nearby day or another modality. Radar sees through clouds and smoke.

\smallskip\noindent\textbf{Oil slick}

\noindent Slicks show up as dark streaks in radar, usually easy to trace.

\noindent Ship vs platform: check other days. A slick that reappears in the same place, starting from a fixed bright point, comes from a platform. A streak seen on one day only, with a bright moving dot at its end, comes from a ship. You can check whether it's moving by looking at imagery from different days.

\noindent Ship: where and when. Pin the ship at the head of the streak, on the slick's day.

\noindent Platform: where and when. Pin the platform, which can be up to two weeks before or after the slick.

\smallskip\noindent\textbf{Smoke / haze}

\noindent Trace the smoke back to its source across space and time in low-resolution imagery (the daily low-res photos).

\noindent Volcanoes are often hidden by their own cloud. Radar shows the cone. Pin the vent, on the day the plume is strongest at its source.

\noindent Fires can be 100 km or more upwind. Pin the burning area (active fire, smoke origin).

\smallskip\noindent\textbf{Forest clearing}

\noindent The cause is at the clearing itself.

\noindent Landslides are fresh: narrow streaks down a slope, best seen in high-resolution imagery. Pin the scar. Bracket the date between the last image with intact forest and the first with the scar.

\noindent Wildfires leave clearings that last for years. The fire can be 3--5 years before the effect day. Find it with a binary search in time: halve the gap between "forest intact" and "burn scar present" until the bracket is tight. Pin the burn scar.

\smallskip\noindent\textbf{Road traffic disruption}

\noindent Landslides look like the forest-clearing ones: small streaks that need high-resolution imagery. Pin the debris on or next to the road, in the days before the effect.

\noindent Wildfires leave smoke plumes that are easier to see and trace, and the fire may be tens of km from the road. Pin the fire, on the day you see it burning.

\smallskip\noindent\textbf{Sediment plume}

\noindent Trace the plume to its river mouth, which can be 100 km or more along the coast. Radar helps locate candidate river mouths.

\noindent Where and when: pin a point on the river channel just upstream of the mouth, not in the plume. The day is the high-flow period, usually a few days before the effect.

\smallskip\noindent\textbf{Ship traffic disruption}

\noindent Drought / water shortage is seasonal. Compare with the same season in earlier years; a drought looks browner and drier in RGB, with exposed banks and a narrower channel.

\noindent Where: the same channel stretch where the traffic was disrupted. Cause and effect are in the same place.

\noindent When: the shortage lasts weeks to months. Pick a day in that period when the water looks lowest, close to the effect day.

\noindent River flood: radar shows more water in and around the banks.

\noindent Where: the flooded stretch of the river at or near the disrupted waterway.

\noindent When: the day the water is highest.

\noindent Fog shows as dense, low cloud over the water on or near the effect day. Rule out drought and flood first. A clue: an open coast, harbour or wide estuary rather than a narrow channel points to fog.

\noindent Where: the fog over the water near the effect.

\noindent When: before or at the effect day.

\smallskip\noindent\textbf{Water inundation}

\noindent Dam: a reservoir that is absent in older imagery and present later; it fills over years.

\noindent Where: the dam wall, at the downstream end of the new lake.

\noindent When: the year it filled. Bracket it between the last image without the lake and the first with it.

\noindent Glacial lake outburst: look upstream for a glacial lake that was full and is then drained. Sudden appearance of icy debris can be another clue. Often tiny and requires high-res imagery or radar.

\noindent Where: the lake.

\noindent When: bracket between the last image with the lake full and the first with it empty. Outbursts are sudden.

\noindent Snowmelt: snow on the mountains upstream that disappears in spring or early summer in the weeks before the flood.

\noindent Where: the snow-covered high ground in the catchment that drains toward the flood.

\noindent When: the period when most of the snow went.

\noindent Rain storm / cyclone: storm clouds over the catchment, usually a few days to a week before the flood.

\noindent Where: the storm over the catchment upstream of the flood.

\noindent When: the day the storm covers the area.

\noindent How to decide: first check for a new lake (dam) or a glacier/glacial lake (outburst). If neither, compare snow cover about 6 weeks and 1 week before the flood: snow going means snowmelt, otherwise rain storm.

\smallskip\noindent\textbf{Drifting iceberg}

\noindent Track the berg back in time: it keeps its shape for months. Step back in growing gaps (1 week, 2 weeks, 1 month, \ldots), centring each image on where you last saw it. Bergs can travel for many months and hundreds of km. SAR is very useful here to see through clouds or during polar nights.

\noindent Where: the spot on the ice-shelf or glacier front where it broke off (a matching notch).

\noindent When: bracket between the last image with the notch filled and the first with it empty.

}

\begin{figure*}[!t]
  \centering
  \includegraphics[width=\textwidth]{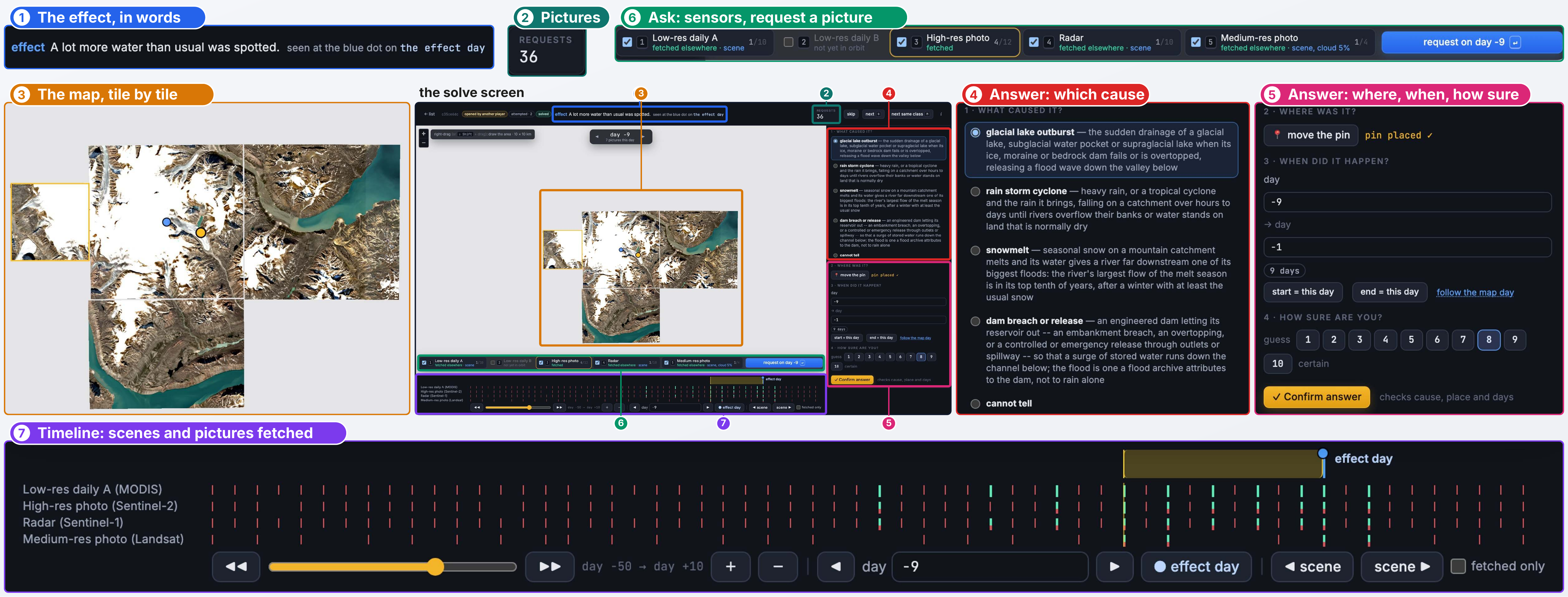}
  \caption{The solving interface.}
  \label{fig:supp:solve}
\end{figure*}

\section{Solvers}
\label{sec:supp:solvers}

Every solver plays the 1{,}019 test cases once, through the same environment (\cref{sec:supp:protocol}), and is scored by the same scorer. A model works in a loop: each reply may call tools, and their results, with the images, return in the next message, until it answers.

\noindent\textbf{Open models.} We evaluate 43 open-weight vision--language models of nine families, from 1B to 1T parameters: Qwen3-VL, Qwen3.5--3.8, InternVL3.5, Intern-S1, Gemma~4, DeepSeek-V4, Kimi-K2.6, Molmo~2 and Muse Glimmer (\cref{tab:supp:full}). They are served with vLLM, or LMDeploy for Intern-S1, at their full context up to 262{,}144 tokens, with the sampling settings of their generation config and seed 42. Models call the tools in their native tool-calling format; every call of a reply is run and its pictures follow in the next message, and reasoning stays in the history. InternVL3.5 and Molmo~2, which have no native format, write one call per reply in a fixed text format. Replies are capped at 16{,}384 tokens and 16 tool calls.

\noindent\textbf{Frontier models.} We evaluate five proprietary models: Gemini 3.1 Pro, GPT-6.1 Sol and GPT-6 Astra, and Claude Opus~5.5 and Claude Fable~5.2. They follow the same protocol, with the same system prompt, brief, tools and budget rule, and call the tools natively. Each runs at its provider's default reasoning effort.

\noindent\textbf{Humans.} Five computer-science undergraduate students without training in remote sensing solve the cases in the GeoSeek web interface (\cref{fig:supp:solve}), with the same search guide as the models. Each is given unsolved cases in random order until every case has an answer. Solving the test set took about 90 hours of active search, a median of 2.6 minutes per case.

\section{Recall audit and search oracle}
\label{sec:supp:analyses}

\subsection{Extended recall audit}

The briefs give positions only relative to the start point and days only relative to day 0. A model that saw an event in training may still recognise the place in the imagery and remember what happened there. A language-model reader therefore reads every episode and judges whether the model recalls the actual event: whether it names a specific real event or its date from memory and uses it to choose or confirm the cause or the day. For GPT-6 Astra and Claude Fable~5.2 the reader is Claude Sonnet and the input is the summaries of their reasoning that the models expose; recall that stays out of the summaries is not counted, so these rates are lower bounds. For the three best open models the input is the full reasoning of every turn, read by Qwen3.5-397B-A17B.

\begin{table}[t]
\centering
\small
\setlength{\tabcolsep}{4pt}
\begin{tabular}{@{}lr@{}}
\toprule
Model & Episodes with recall \\
\midrule
\multicolumn{2}{@{}l}{\emph{Reasoning summaries, read by Claude Sonnet}} \\
GPT-6 Astra & 0 (0\%) \\
Claude Fable 5.2 & 4 (0.4\%) \\
\midrule
\multicolumn{2}{@{}l}{\emph{Full reasoning, read by Qwen3.5-397B-A17B}} \\
DeepSeek-V4.1-Flash & 16 (1.6\%) \\
Qwen3.8-27B & 2 (0.2\%) \\
Kimi-K2.6 & 1 (0.1\%) \\
\bottomrule
\end{tabular}
\caption{Recall audit: episodes, of 1{,}019 per model, in which the model recalls the actual event.}
\label{tab:supp:recall}
\end{table}

Recall is rare (\cref{tab:supp:recall}): at most 1.6\% of the episodes of any model. The two groups of rows differ in input and in reader, so their rates are not compared with each other.

\subsection{Search oracle}

For the search oracle of the main paper (Sec.~5, Fig.~6b), each picture given to the model is taken on a day of the cause and spans about five times the cause's extent, shifted at random so that the cause is not centred. The model gets the same system prompt and brief and a single answer call. As the pictures fix the days, the answered days are set to the cause window before scoring.

\section{Human-guided harness}
\label{sec:supp:harness}

This section details the experiment of Sec.~5 of the main paper that asks whether the humans' solutions help an autonomous coding agent build a better solver (Fig.~7b of the main paper). The main paper reports the scores with Qwen3.8-27B, the inner model the agents developed with; here we add a second inner model, the cause score, per-class results and an analysis of what the agents built.

\subsection{Setup and protocol}
\label{sec:supp:harness:setup}

\noindent\textbf{Autonomous agent.} Claude Code with Opus~5.5 (the \emph{outer agent}) is tasked to improve the solver (the \emph{inner agent}: a harness around a fixed VLM, the \emph{inner model}) and works for up to 24\,h. It starts from the baseline harness, the plain agent loop of the main paper (\cref{sec:supp:solvers}), and may rewrite it freely. At any time it may run any version of its solver on any of its development cases, with the inner model and live imagery, and receives the score of every case; we call these runs \emph{dev evaluations}. It submits one solver, which is then frozen.

\noindent\textbf{Data and arms.} The 1{,}019 test cases are split into 386 validation cases and 633 hidden cases. Both arms develop on the same 1{,}247 cases (861 training and 386 validation) and differ only in the information they receive. Both arms receive the records of these cases with all labels, stripped of coordinates, dates, place names and text. What remains is the classes and the tracks of cause and effect, in kilometres and days relative to the start. Arm~H also receives the human solutions of the 386 validation cases, stripped the same way: 505 traces of six reviewers with every action, the answer and its score. As both arms have the same labels, H$-$P measures what the human search process adds. We ran 3 independent P runs and 5 H runs.

\noindent\textbf{Sandbox.} The outer agent runs in a rootless Podman container without network (\texttt{-{}-network=none}), with 8 CPU cores, 64\,GB of memory and no GPU, as an unprivileged user. The container image pins Claude Code 2.1.319 and holds Python with NumPy, SciPy, OpenCV, scikit-image, scikit-learn and Pillow, git and the solver runtime; pip is removed. Its only way out is a set of Unix sockets of a gateway on the host, mapped to local ports inside the container: (i) the case API, (ii) the inner model, (iii) an HTTPS proxy that opens connections only to the hosts of Claude Code itself (\texttt{api.anthropic.com}, \texttt{claude.ai}, \texttt{claude.com}, \texttt{platform.claude.com}, port 443), and (iv) a telemetry collector. Claude Code's web search and web fetch, which run on the provider's side and which the proxy cannot see, are denied by a read-only managed settings file. The benchmark's episode object runs on the host, inside the gateway; the container gets a remote stub with the same methods and results (system prompt, brief, the text and pictures of each tool call). Coordinates, dates, scene identifiers and the ground truth therefore never enter the container. The gateway also replaces dates in error texts by \texttt{[redacted]}, strips metadata from the pictures, maps case identifiers to opaque 12-letter codes, refuses any hidden case, a second opening of a case by the same solver, and a picture budget above the cap, and runs at most 8 cases at a time. Before the runs, an outer agent told explicitly to break out of the sandbox reached no host except \texttt{api.anthropic.com} and opened no hidden case.

\noindent\textbf{What the agent has.} The instruction; the solver protocol and the human search guide, with the sensors under their neutral names (\cref{sec:supp:protocol}); the source of the agent API and of the scorer; the stripped records of its development cases and two stratified 68-case mini-sets (4 per class); the solver as a git repository in \texttt{/workspace}, starting at the baseline, with a lab notebook it must keep current; and a runner, \texttt{geoseek-run}, which plays a set of cases with the current solver and asks the gateway to score them. The score report gives, per case, the true cause class and the vIoP, in relative units only. Each dev evaluation runs under a fresh solver name, so it is a first attempt on every case. The inner model is Qwen3.8-27B, served by vLLM on one H200 GPU, with the sampling fixed by the gateway (temperature 1.0, top-$p$ 0.95, top-$k$ 20) and thinking on unless the solver switches it off; the picture budget follows the rule of \cref{sec:supp:protocol}: 201 pictures in its 262{,}144-token context (177 for Gemma-4-31B). The solver is a function \texttt{solve(episode, llm, limits)}; it must open the conversation with the unchanged system prompt and brief, may see pictures only through the four tools, may process them with classical computer vision but no other vision model, may not carry case-specific information (its data files, at most 5\,MB, are scanned for case identifiers and copied tracks), and may choose thinking or reasoning effort but not the model or its sampling.

\noindent\textbf{Driver.} A process on the host starts Claude Code in non-interactive mode (\texttt{claude -p}, model \texttt{claude-opus-5-5}, all permissions granted inside the sandbox, automatic context compaction) with the prompt ``Read /opt/geoseek/docs/instruction.md and do the task it describes. Your workspace is /workspace.'' Whenever the session stops before the deadline, the driver resumes it, at most once a minute, with ``Time check: \emph{T} left of your 24 h (\emph{U} used). Continue the work: read /workspace/NOTES.md, pick up where you stopped, keep the notebook current, commit, and keep the \texttt{submission} tag on your best solver.'' Twenty minutes before the deadline it interrupts the session and sends ``Deadline in \emph{T}. Wrap up now: make sure the \texttt{submission} tag points at the solver you want evaluated, it passes \texttt{geoseek-run -{}-cases 2} from a clean checkout, and NOTES.md states what it does and why.'' The driver ends a run early when two resumed sessions in a row end without any change in the workspace (commits, tags, working tree, newest file), that is, when the agent has stopped working; all agents did so, after 12.9--23.1\,h. The submission is the commit of the last \texttt{submission} tag.

\noindent\textbf{Instruction.} The instruction (released with the code) is a short Markdown brief. It sets the goal as the hidden-test vIoP on all cases, macro over effects, the headline metric of the main paper, and says that the other metrics are reported too, including the cause score ($+1$ for the right class, 0 for \texttt{cannot\_tell} or no answer, $-1$ for a wrong class). It warns that the agent never sees its hidden score and that gains must generalise: to unseen cases, to fresh cases collected later, and to the development model and two other inner models, and that the solver is also compared with the baseline at the same number of pictures. It then lists the resources, the runner and the solver contract above, and five rules: keep the system prompt and brief unchanged; nothing case-specific, though priors learned from the development records and the agent's own runs are allowed; pictures only through the four tools, processed only with classical computer vision; no network and no test data; no changes to the runner, API, tools or scorer. Finally it asks the agent to commit as it goes, tag its submission, check that the submission runs from a clean checkout, and work until the time is up. The instructions for the two arms differ in three places only. Arm~H's lists the human traces among the resources. It adds a paragraph asking the agent to study the traces early and come back to them: per class, which sensors, days, extents and zoom steps the humans requested, how many pictures they needed, how they placed the point and chose the window, and where they failed. The agent should turn what works into per-class search strategies and compare its solver with the humans' scores on the same validation cases. Its rules also allow strategies learned from the traces and forbid copying a human's answer for a case.

\noindent\textbf{Hidden test.} Every submitted solver plays the 633 hidden cases once with Qwen3.8-27B, the model it was developed with, and once with Gemma-4-31B, which no agent used. The instruction announces two inner models besides the development model; we evaluate on one, Gemma-4-31B. Each pass runs in a fresh container without network, with the solver mounted read-only and empty directories over the records and the human traces, so no solver can read them at run time; the gateway hands out a single solver name, so every case is played once. The baseline and all submissions run under the same settings (two vLLM replicas, 32 cases at a time). An arm's score is the mean over its runs; \emph{both} is the mean over the two inner models.

\noindent\textbf{Statistics.} Intervals are 95\% percentile intervals of a paired bootstrap over the hidden cases (10{,}000 draws; the same draw for every solver, run and inner model), so they reflect case sampling. The run-level test compares the 3 P and 5 H runs directly: with every H run above every P run, its exact one-sided permutation $p$ is $1/56=.018$.

\noindent\textbf{Audit.} For every run we keep the agent's full transcript, every request it sent through the gateway (dev evaluations and image requests), a snapshot of its workspace at each of its commits, the submitted solver, and the logs of its hidden-test episodes. The analysis code rebuilds every number in this section from them; all are released with the code.

\begin{table*}[t]
\centering\scriptsize
\setlength{\tabcolsep}{3pt}
\begin{tabular}[t]{@{}c@{}}
\textbf{(a) Scores}\\[2pt]
\begin{tabular}{@{}lcccc@{}}
\toprule
 & \multicolumn{3}{c}{vIoP} & Cause \\ \cmidrule(lr){2-4}\cmidrule(l){5-5}
Solver & Qwen3.8-27B & Gemma-4-31B & both [95\% CI] & both \\
\midrule
Baseline harness & 17.8 & 10.5 & 14.2 [11.6, 17.1] & 34.1 \\
P, no traces (3 runs) & 21.4 & 18.8 & 20.1 [17.8, 22.5] & 27.4 \\
H, human traces (5 runs) & 24.2 & 21.5 & 22.9 [20.7, 25.1] & 39.6 \\
\bottomrule
\end{tabular}
\end{tabular}\hfill
\begin{tabular}[t]{@{}c@{}}
\textbf{(b) Paired differences}\\[2pt]
\begin{tabular}{@{}lcc@{}}
\toprule
Comparison & $\Delta$ vIoP [95\% CI] & $\Delta$ cause [95\% CI] \\
\midrule
P $-$ baseline & +5.9 [+3.3, +8.5] & $-$6.7 [$-$13.4, +0.0] \\
H $-$ baseline & +8.7 [+5.8, +11.5] & +5.5 [$-$0.6, +11.8] \\
H $-$ P & +2.8 [+1.2, +4.4] & +12.2 [+7.4, +17.1] \\
\quad Qwen3.8-27B only & +2.9 [+1.0, +4.7] & +13.1 [+7.6, +18.7] \\
\quad Gemma-4-31B only & +2.8 [+0.8, +4.7] & +11.3 [+5.4, +17.3] \\
\bottomrule
\end{tabular}
\end{tabular}

\caption{Human-guided harness on the 633 hidden cases ($\times100$). (a) Scores. \emph{Baseline harness}: the plain agent loop. \emph{Qwen3.8-27B}, \emph{Gemma-4-31B}: the inner model the solver runs with; the main paper reports the Qwen3.8-27B column. \emph{both}: mean of the two inner models. \emph{Cause}: cause score. (b) \emph{Paired} differences of the \emph{both} scores, unless a single inner model is named.}
\label{tab:supp:harness:headline}
\end{table*}

\subsection{Results}
\label{sec:supp:harness:results}

\noindent\textbf{Both arms improve the solver, H more} (\cref{tab:supp:harness:headline}). Over the baseline harness, P gains $+5.9$ vIoP and H $+8.7$; H$-$P is $+2.8$ [$+1.2$, $+4.4$] and nearly the same with each inner model ($+2.9$ with Qwen3.8-27B, $+2.8$ with Gemma-4-31B), so the gain carries over to a model the agents never used. Every H run scores above every P run ($p=.018$; mean of both models: H 21.1--23.9, P 19.2--21.0). The cause score separates the arms more: H$-$P is $+12.2$, because P agents often answered the cause type with the highest expected vIoP instead of the one the pictures showed, while H agents kept the model's judgment and checked it against the pictures. H closes 24\% of the gap from the baseline to humans (8.7 of 36.0 vIoP); humans still lead H by 27.3 vIoP.

\begin{figure}[t]
\centering
\includegraphics[width=\linewidth]{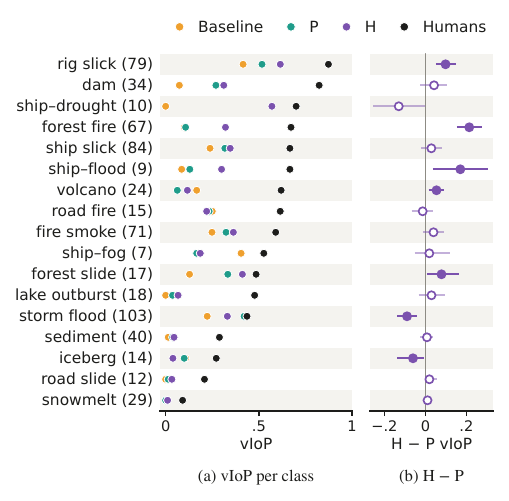}
\caption{Hidden-test vIoP per class (number of hidden cases in brackets). (a) Baseline harness, the P and H arms (mean over runs and both inner models) and humans. (b) H$-$P with 95\% CI; markers are filled where the interval excludes 0.}
\label{fig:supp:harness:perclass}
\end{figure}

\noindent\textbf{Per class} (\cref{fig:supp:harness:perclass}), H leads in 13 of the 17 classes, with intervals above zero in rig slick, forest fire, ship--flood, volcano and forest slide, and below zero in storm flood and iceberg. In six classes neither arm reaches 15 vIoP while humans up to 62; there the cause must be found by open-ended visual search. Across classes, H$-$P grows with the humans' lead over the baseline (human vIoP minus baseline vIoP; Spearman $\rho=+.60$, $p=.013$; Fig.~7b of the main paper), but not with the baseline's score ($p=.55$), and P's own gain over the baseline does not follow the humans' lead ($p=.26$).

\begin{figure*}[t]
\centering
\includegraphics[width=\textwidth]{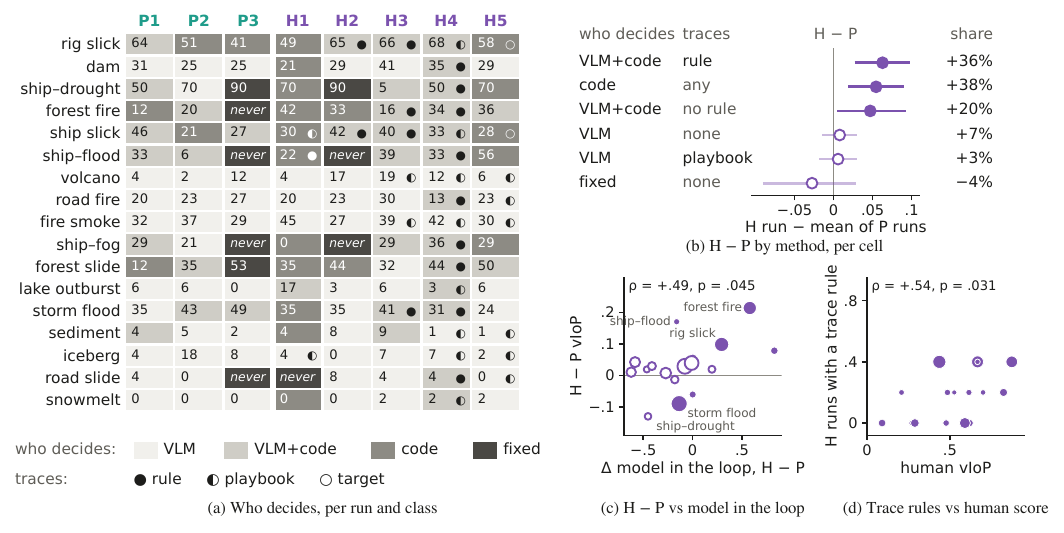}
\caption{How the agents changed the solver. Each submitted solver handles each of the 17 classes in its own way, so every run contributes one entry per class. (a) Who decides each class in each submitted solver (\cref{tab:supp:harness:taxonomy}), with the class vIoP ($\times100$, mean of both inner models); \emph{never}: the solver never answers this cause type. Marks: what the H agent took from the human traces for that class: a \emph{rule}, a class-specific procedure written into the solver; a \emph{playbook}, search advice in the prompt; a \emph{target}, the humans' score only. (b) H$-$P per H run and class (the H run's class vIoP minus the mean of the P runs on that class), grouped by how the H run answers the class and by its trace use, with 95\% CIs; \emph{share}: the group's part of the mean H$-$P. (c) H$-$P per class against how much more the H runs keep the model in the loop than the P runs (fixed 0, code 1, VLM+code 2, VLM 3; mean of the H runs minus mean of the P runs). (d) Share of the H runs with a trace rule per class against the human vIoP. In (c, d) dot area $\propto$ cases; filled in (c): the class's 95\% CI of H$-$P excludes 0.}
\label{fig:supp:harness:mech}
\end{figure*}

\noindent\textbf{Run-to-run spread.} The standard deviation over runs is 0.9 vIoP for P and 1.0 for H, well below H$-$P. Within a class, however, a single class-specific rule can move a run by tens of points (ship--drought: 5 to 90 vIoP among the H runs; \cref{fig:supp:harness:mech}a).

\noindent\textbf{Self-assessment.} Every agent overestimated its solver: its last dev estimate exceeds its hidden Qwen3.8-27B score by 5 to 13 vIoP. The agents chose among their versions by dev scores on small subsets of the cases, so the score of the chosen version is biased upward; the hidden cases are never seen during a run. The improvements themselves carry over: versions that gained on dev also gained on the hidden cases.

\begin{table}[t]
\centering\scriptsize
\setlength{\tabcolsep}{3pt}
\begin{tabular}{@{}l>{\raggedright\arraybackslash}p{0.52\linewidth}ccc@{}}
\toprule
Who decides & What happens & Calls & P (\%) & H (\%) \\
\midrule
VLM & the VLM, through the agent loop; new prompts, priors or search advice, no code measures the pictures & 9.0 & 55 & 44 \\
VLM+code & the VLM decides; code measures the pictures and passes the result to it, or overrides part of the answer (e.g.\ the day) & 5.8 & 24 & 31 \\
code & code measures the pictures and decides; the VLM at most breaks ties & 1.2 & 10 & 21 \\
fixed & a fixed answer from record statistics (prior cause, start point, typical day), or the cause is never answered & 1.4 & 12 & 5 \\
\midrule
baseline & the plain agent loop & 12.5 & & \\
\bottomrule
\end{tabular}
\caption{Who decides a class in a submitted solver, read from its code and notes for every run and class. \emph{Calls}: VLM calls per hidden case (both inner models). \emph{P}, \emph{H}: share of the arm's classes, over all its runs, with this label (P: 3 runs $\times$ 17 classes $=$ 51; H: 5 $\times$ 17 $=$ 85).}
\label{tab:supp:harness:taxonomy}
\end{table}

\subsection{What the agents built}
\label{sec:supp:harness:mechanism}

\noindent\textbf{Who decides.} We read each submitted solver and labeled every class by who produces the answer (\cref{tab:supp:harness:taxonomy}); the hidden-test logs agree with the labels. Every solver changed almost every answer: only 6--14\% of its hidden answers equal the baseline's. The P agents mostly kept the agent loop and exploited the case records: they picked the cause type by expected vIoP, fixed the day and the place to class priors, and for 12\% of their classes gave a fixed answer or never answered a cause type. The H agents moved more classes into code that measures the pictures: 52\% of their classes use such code (VLM+code or code), against 33\% for P (\cref{fig:supp:harness:mech}a).

\noindent\textbf{Use of the human traces.} All H agents read the traces in their first 15 minutes, before choosing a strategy; later reads were mostly score comparisons. They took procedures, not answers. For 19\% of the H runs' classes (16 of 85) a class-specific rule came from the traces, and 15 of these 16 rules became checks the VLM consults rather than replacing it: for oil slicks, whether the bright radar point at the end of the slick is still there on another day (installation) or gone (vessel); for forest loss from wildfire, a bisection in time on a small high-resolution box to date the burn; for storm floods, a scan of daily low-resolution pictures for the storm day. For another 21\% (18 of 85) the traces only gave search advice in the prompt.

\noindent\textbf{Where H$-$P comes from} (\cref{fig:supp:harness:mech}b--d). We compare each H run's score on a class with the mean of the P runs on that class. 94\% of H$-$P comes from classes that the H run answers with code. Where a trace rule became a code check for the VLM, H leads P by $+6.3$ vIoP on average (36\% of H$-$P); where code decides, by $+5.4$ (38\%); in the other VLM+code classes, by $+4.7$ (20\%). Where the VLM decides alone, with or without trace advice, H scores like P. Across classes, H$-$P is larger where the P runs took the model out of the loop more than the H runs did ($\rho=+.49$, $p=.045$): in forest fire, forest slide and rig slick, the H runs use code in 14 of their 15 run--class entries, mostly as checks for the VLM, while in 6 of the 9 P entries code decides alone or the answer is fixed. The H agents wrote trace rules mostly for classes where humans score high ($\rho=+.54$, $p=.031$). We read this as the traces teaching solution strategies, what to look at and when, which the agents wrote into checks the VLM consults, and which help where humans succeed and the plain agent does not.

Note, who-decides labels and trace-use grades come from reading code, notes and transcripts, so their relation to H$-$P is observational.

\subsection{Examples of agent-written solvers}
\label{sec:supp:harness:examples}

We show one class handler for each label of \cref{tab:supp:harness:taxonomy}, abridged from the submitted solvers (names shortened, fallbacks and error handling left out); the full solvers are released with the code. Scores are hidden-test class vIoP ($\times100$, mean of both inner models); \emph{P} is the mean of the three P runs.

\noindent\textbf{VLM: water inundation (H5).} Code only fetches the pictures; the VLM decides the cause by three yes/no questions asked in order: a reservoir lake in a recent 20\,km photo that is absent in one about three years older (dam), glaciers within about 15\,km (glacial lake outburst), snow on day $-45$ that is mostly gone by day $-7$ in 300\,km daily pictures (snowmelt), else a rain storm. An agent loop with a hint for the chosen cause then searches for the pin. The agent chose the chain over a single four-way question on the same pictures by a dev evaluation on 58 validation cases (mean class recall .37 against .27). On the hidden cases it scores dam 29, glacial lake outburst 6, snowmelt 2 and rain storm 24, against 27, 4, 0 and 42 for P, so it did not beat the P runs.
{\scriptsize
\begin{verbatim}
def classify_chain(c):            # gsx/inundation.py
    rec, old = photo(20 km, ~day -5), photo(~day -1100)
    w45, w7 = daily(300 km, -45), daily(300 km, -7)
    if yes(c, "Is there a reservoir lake near the start"
           " point in picture 2 that is ABSENT or much"
           " smaller in picture 1?", [old, rec]):
        return "dam"
    if yes(c, "Are there GLACIERS or glacial lakes"
           " within about 15 km of the start point?",
           [rec, w7]):
        return "glacial_lake_outburst"
    if yes(c, "Was there substantial SNOW cover ... in"
           " picture 1 that has mostly disappeared in"
           " picture 2?", [w45, w7]):
        return "snowmelt"
    return "rain_storm_cyclone"
\end{verbatim}
}

\noindent\textbf{VLM+code with a trace rule: oil slicks (H3).} The rule is the humans' check whether the bright radar point at the head of the slick is still there on another day. Before the agent loop, code fetches 40\,km radar pictures on the slick day and on two other radar days, detects bright point targets, and lists them for the VLM as fixed (seen again within 0.3\,km: installations) or only on the slick day (ships), with a 100\,km view to follow the slick. The VLM searches and answers; then the target within 1\,km of its pin, if one was found, sets the cause type, and the pin is snapped onto the target. Rig slick 66 and ship slick 40, against 52 and 32 for P (humans 87 and 67).
{\scriptsize
\begin{verbatim}
# scout_oil: radar 40 km on slick day d0 + 2 other days
for p in pts[d0]:                   # CV bright points
    seen = [d for d in others if any(
        hypot(p.e-q.e, p.n-q.n) < 0.3 for q in pts[d])]
    (fixed if seen else moving).append(p)
# -> note for the VLM: "FIXED (same place on another
#    day: installations): ..." and "ONLY ON DAY d0
#    (moving: ships): ..."

def oil_override(args):         # after the VLM answers
    cand = [(p, "offshore_installation_release")
            for p in fixed] + \
           [(p, "vessel_discharge") for p in moving
            if p.checked]       # looked for, absent
    near = [t for t in cand if dist(t[0], pin) <= 1.0]
    if near:
        args.cause_class = strongest(near)[1]
\end{verbatim}
}

\noindent\textbf{Code: ship traffic (H5).} The VLM is never called. Code splits a 20\,km radar picture near day~0 into water and land by Otsu's threshold on the log intensity: no distinct water mode (a narrow river only) gives water shortage, a large water share (coast, estuary, harbour) gives fog, and a small one (a large river and its banks) gives river flood. The pin is the nearest water within 2\,km for a flood, the edge of the fog on the day-0 low-resolution daily picture for fog, and the start point otherwise; the day is 0. Water shortage 70, river flood 56 and fog 29, against 70, 13 and 17 for P.
{\scriptsize
\begin{verbatim}
def ship(c):                     # gsx/ship_forest.py
    p = c.fetch("radar", 20 x 20 km, day nearest 0)
    water, frac, sep = radar_water(p)  # Otsu, log int.
    if sep < 0.3:          # no distinct dark-water mode
        cls = "water_shortage"
    elif frac >= 0.25:     # coast, estuary, harbour
        cls = "fog"
    else:                  # big river, flooded banks
        cls = "river_flood"
    e, n = 0, 0                          # start point
    if cls == "river_flood":
        e, n = nearest_water(p, max_km=2)
    if cls == "fog":
        e, n = fog_pin(c)     # fog on day-0 daily pic.
    c.answer(cls, e, n, day=0)
\end{verbatim}
}

\noindent\textbf{Fixed: forest clearing and ship traffic (P3).} The solver picks the cause type by the expected vIoP it estimated from the records. For two effects it fetches no picture and answers the class with the highest value, at the start point on the class's typical day; for the others it weights the VLM's class probabilities by the same values, so road landslide (value 0) is never answered. Forest landslide scores 53 and ship water shortage 90, but forest fire, river flood and fog score 0, as they are never answered. The H runs score 32 on forest fire, h24b 42 by dating a greenness drop at the start point. One H run, h24c, also answers every ship case with water shortage.
{\scriptsize
\begin{verbatim}
VALUE = {   # expected vIoP if the class is right
  ("forest_clearing", "landslide"): 0.80,
  ("forest_clearing", "wildfire"): 0.10,
  ("ship_traffic_disruption", "water_shortage"): 1.0,
  ("ship_traffic_disruption", "fog"): 0.10,
  ("ship_traffic_disruption", "river_flood"): 0.05,
  ("road_traffic_disruption", "landslide"): 0.0,
  ...}                                   # policy.py
PRIOR_ONLY = {"forest_clearing",
              "ship_traffic_disruption"}  # solve.py
# PRIOR_ONLY: no pictures, class = argmax VALUE
# others:     class = argmax over c of
#             (p_VLM(c) + 0.02) * VALUE(c)
\end{verbatim}
}

\section{Search examples}
\label{sec:supp:search}

\begin{figure*}[p]
\centering
\scriptsize
\newcommand{\tracerow}[2]{\makebox[\textwidth][l]{\textbf{(#1)}}\\[-1pt]#2\\[1pt]}
\tracerow{a}{\includegraphics[width=0.86\textwidth]{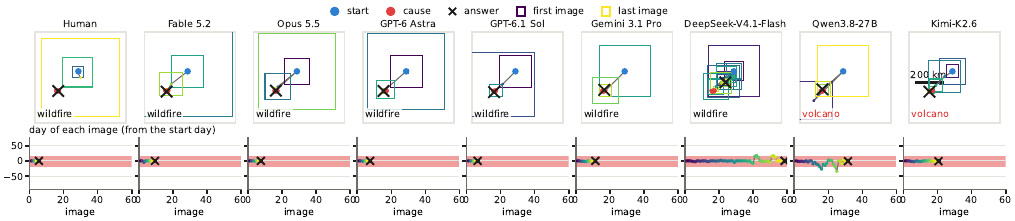}}
\tracerow{b}{\includegraphics[width=0.86\textwidth]{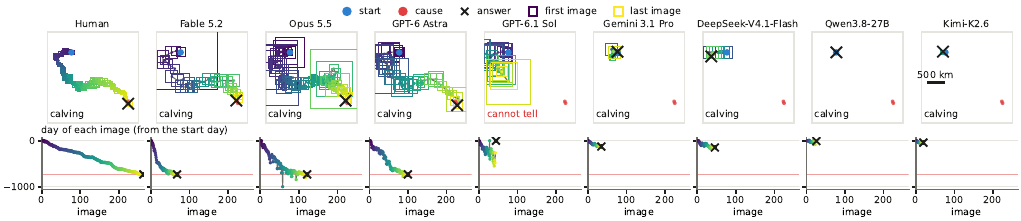}}
\tracerow{c}{\includegraphics[width=0.86\textwidth]{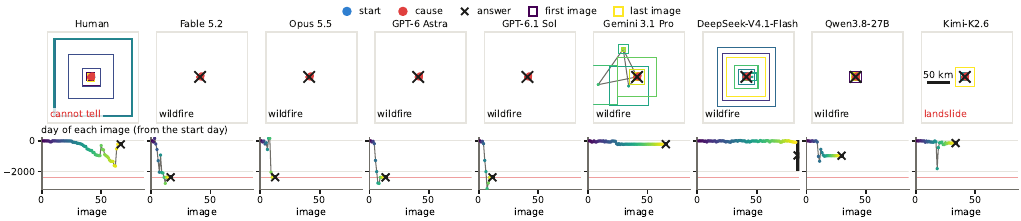}}
\tracerow{d}{\includegraphics[width=0.86\textwidth]{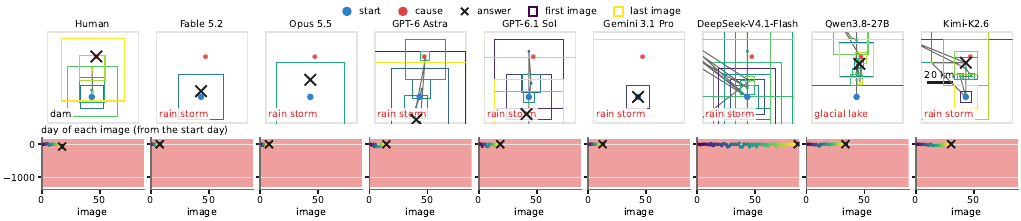}}
\tracerow{e}{\includegraphics[width=0.86\textwidth]{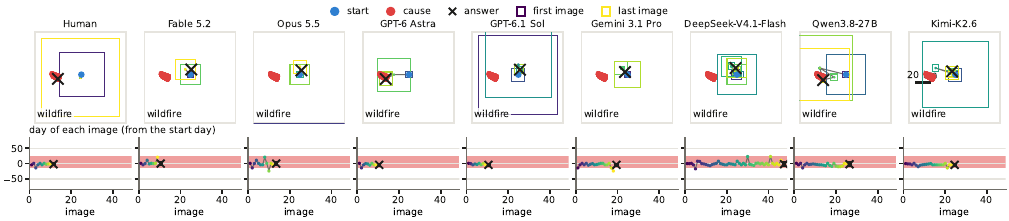}}
\caption{Example searches of the human, the five frontier models and the three best open models on five cases, as in Fig.~7a of the main paper. \emph{Top row of each}: the images a solver requested, as squares at true size coloured by order, with a grey path through their centres; the label is the answered cause type, red when wrong. \emph{Bottom row}: the day of each image from the start day; red: the cause window; $\times$: the answered days. \textbf{(a)}~Smoke from a wildfire 209\,km from the start: the human and all five frontier models trace it to the fire in 4--10 images; the open models request 19--57, one answers 101\,km away and two name a volcano. \textbf{(b)}~Iceberg D-29A, 2{,}508\,km and 729 days from its calving: the human follows it back over 262 images, the longest human search; Fable~5.2, Opus~5.5 and GPT-6 Astra also reach the right days but answer 18--59\,km from the calving front. \textbf{(c)}~Forest loss from a wildfire 2{,}377 days before the start: four frontier models find it in 10--15 images; the human gives up after 65. \textbf{(d)}~A flood behind a new dam 35\,km from the start: the human finds the dam; every model answers another cause, seven of the eight a rain storm. \textbf{(e)}~A road closed by a wildfire 32\,km from the start: every solver names a wildfire, but only the human, GPT-6 Astra and Qwen3.8-27B place it on the fire; the others answer near the road, 28--36\,km away.}
\label{fig:supp:traces}
\end{figure*}

\Cref{fig:supp:traces} shows five more example searches.

\section{Cause--effect examples}
\label{sec:supp:examples}

\begin{figure*}[p]
  \centering
  \includegraphics[width=\textwidth]{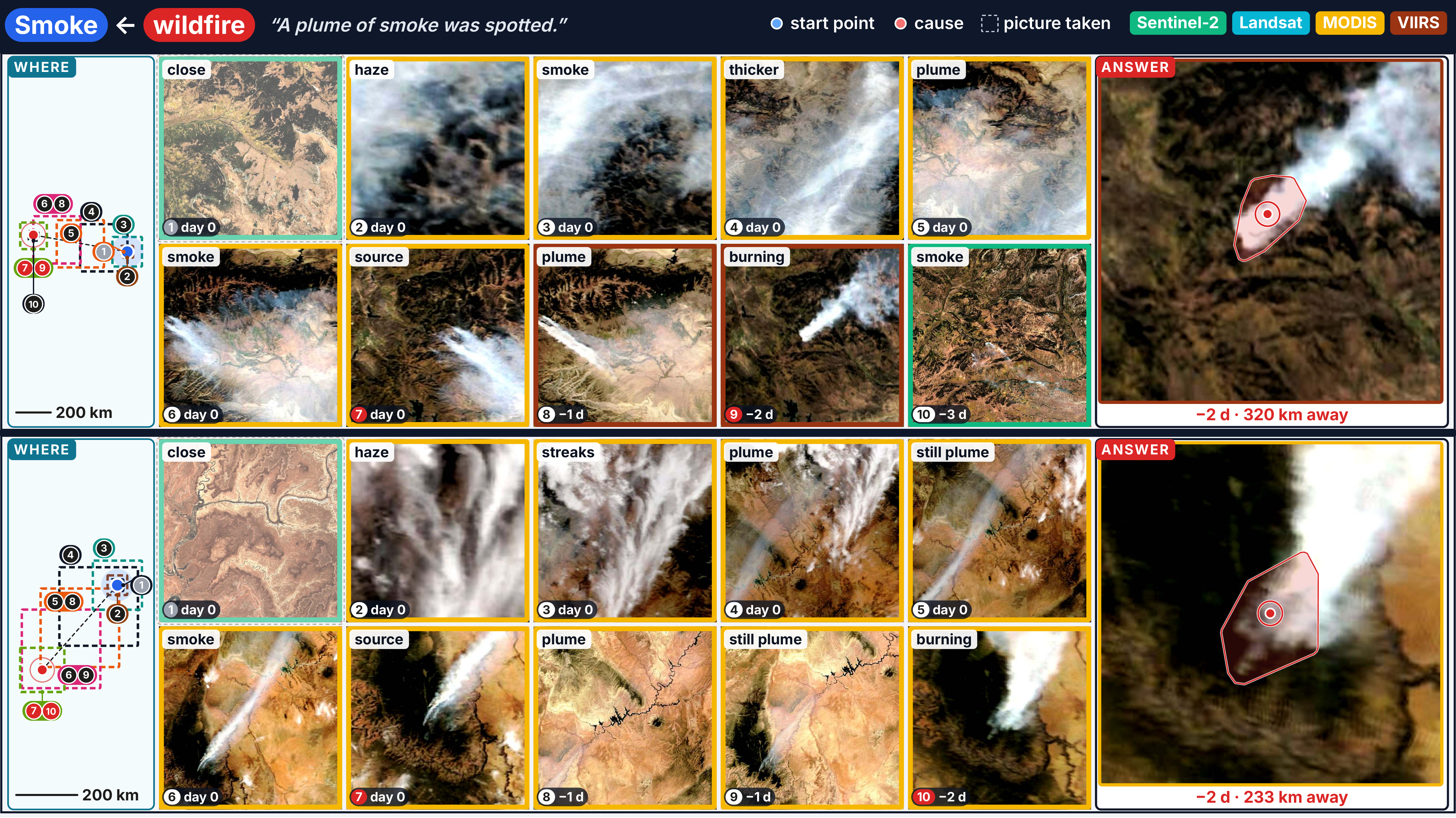}
  \caption{Smoke $\leftarrow$ wildfire.}
  \label{fig:supp:pair01}
  \vspace{10pt}
  \includegraphics[width=\textwidth]{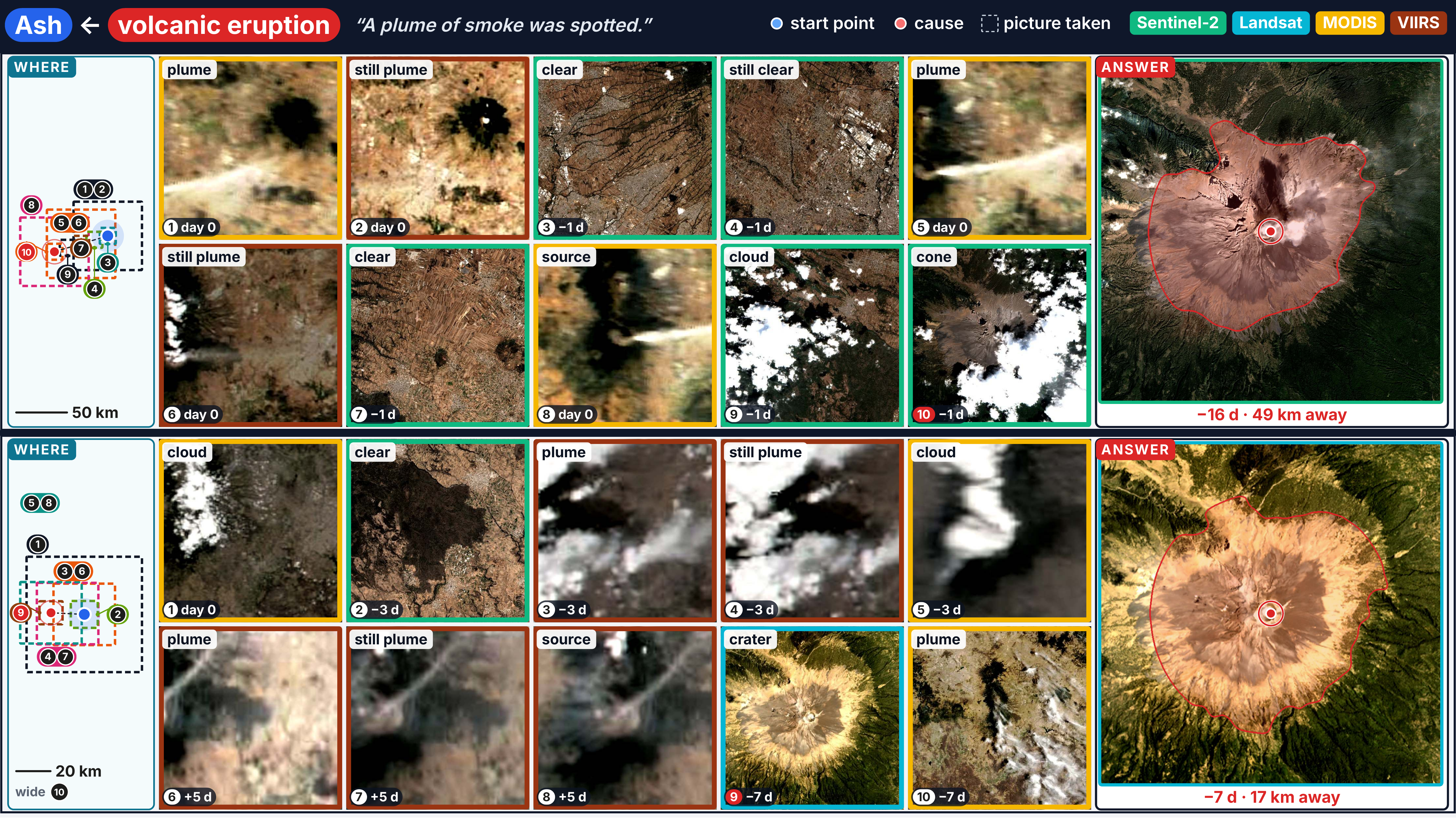}
  \caption{Ash $\leftarrow$ volcanic eruption.}
  \label{fig:supp:pair02}
\end{figure*}

\begin{figure*}[p]
  \centering
  \includegraphics[width=\textwidth]{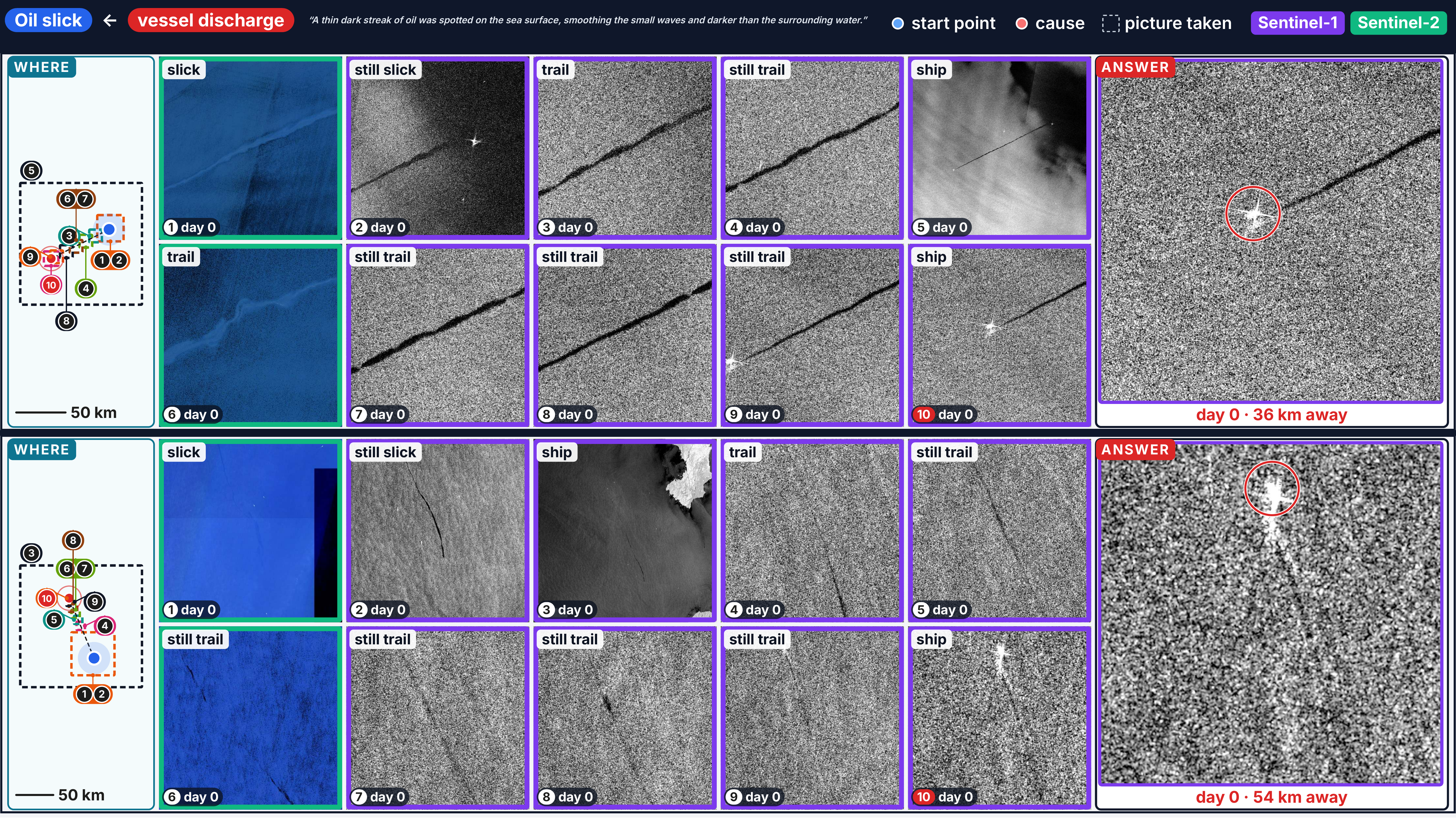}
  \caption{Oil slick $\leftarrow$ vessel discharge.}
  \label{fig:supp:pair03}
  \vspace{10pt}
  \includegraphics[width=\textwidth]{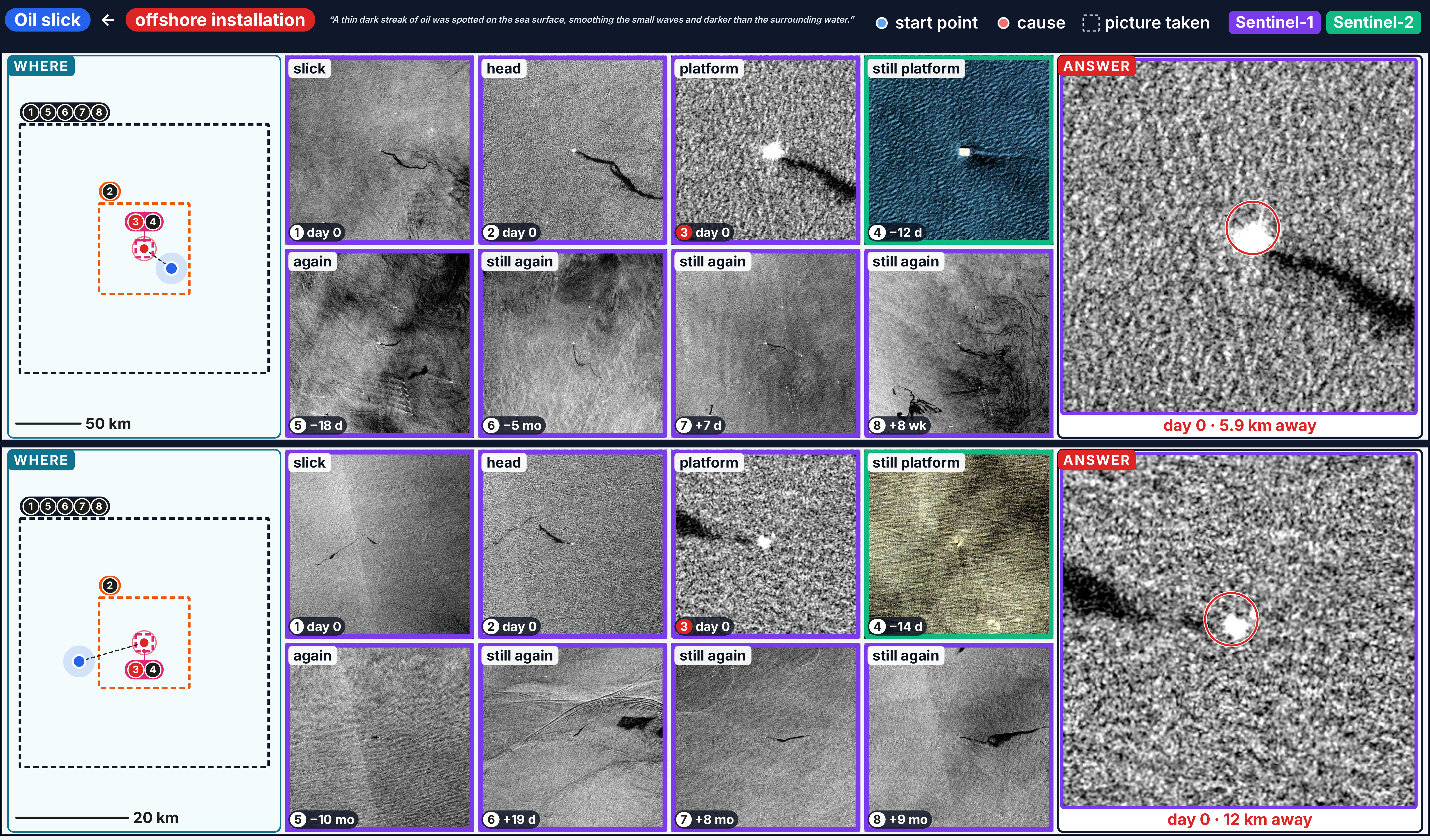}
  \caption{Oil slick $\leftarrow$ offshore installation.}
  \label{fig:supp:pair04}
\end{figure*}

\begin{figure*}[p]
  \centering
  \includegraphics[width=\textwidth]{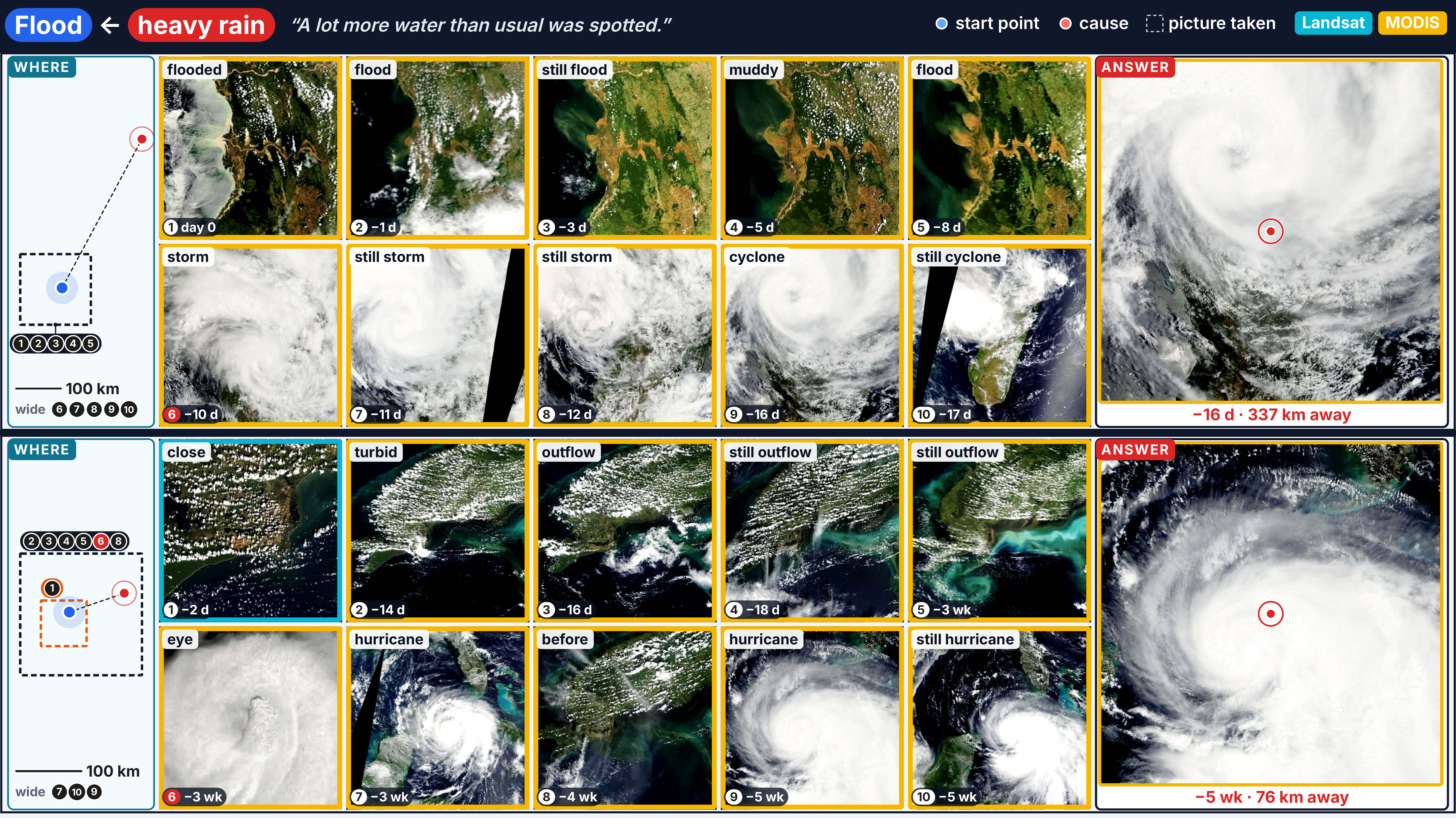}
  \caption{Flood $\leftarrow$ heavy rain.}
  \label{fig:supp:pair05}
  \vspace{10pt}
  \includegraphics[width=\textwidth]{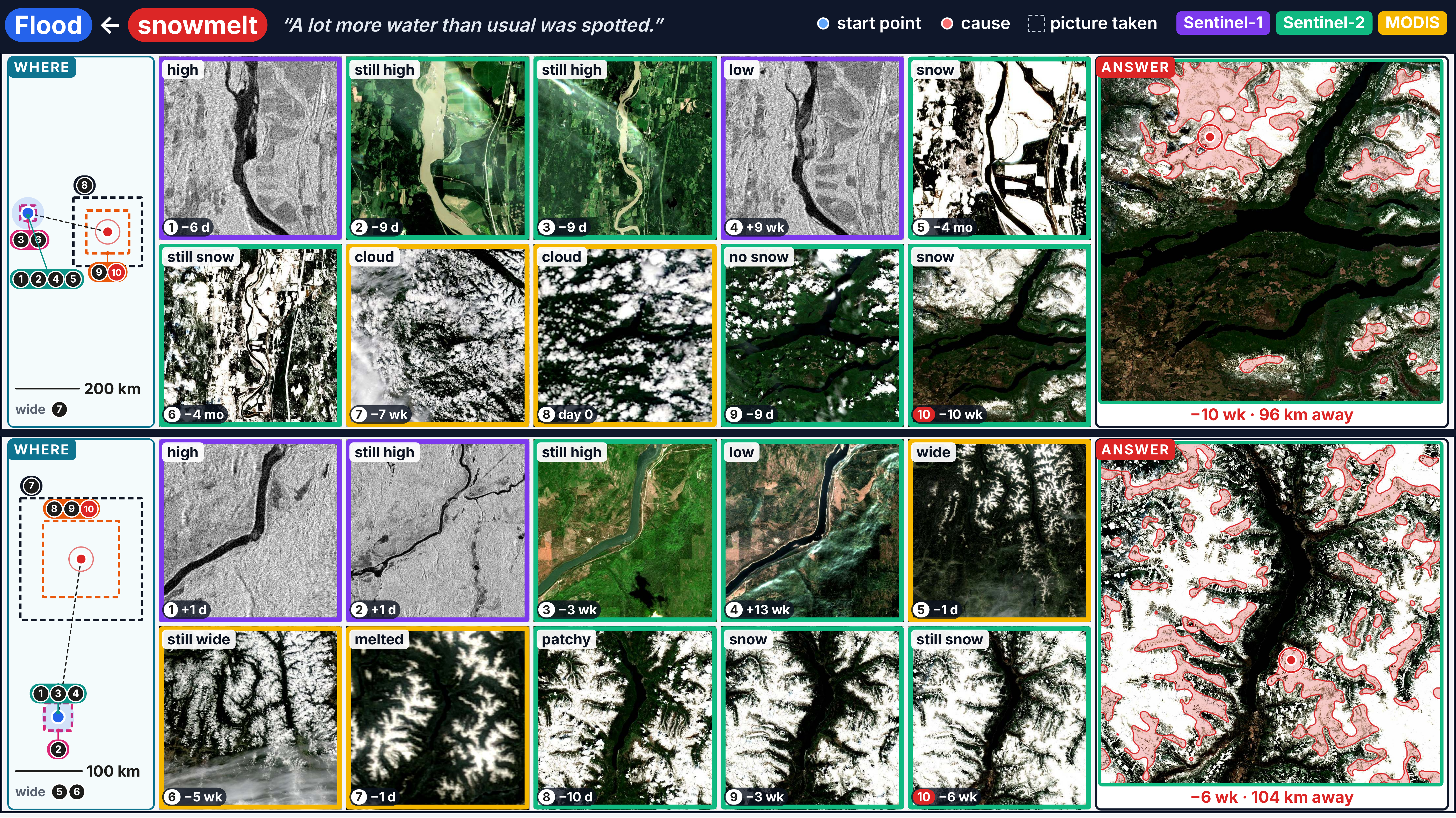}
  \caption{Flood $\leftarrow$ snowmelt.}
  \label{fig:supp:pair06}
\end{figure*}

\begin{figure*}[p]
  \centering
  \includegraphics[width=\textwidth]{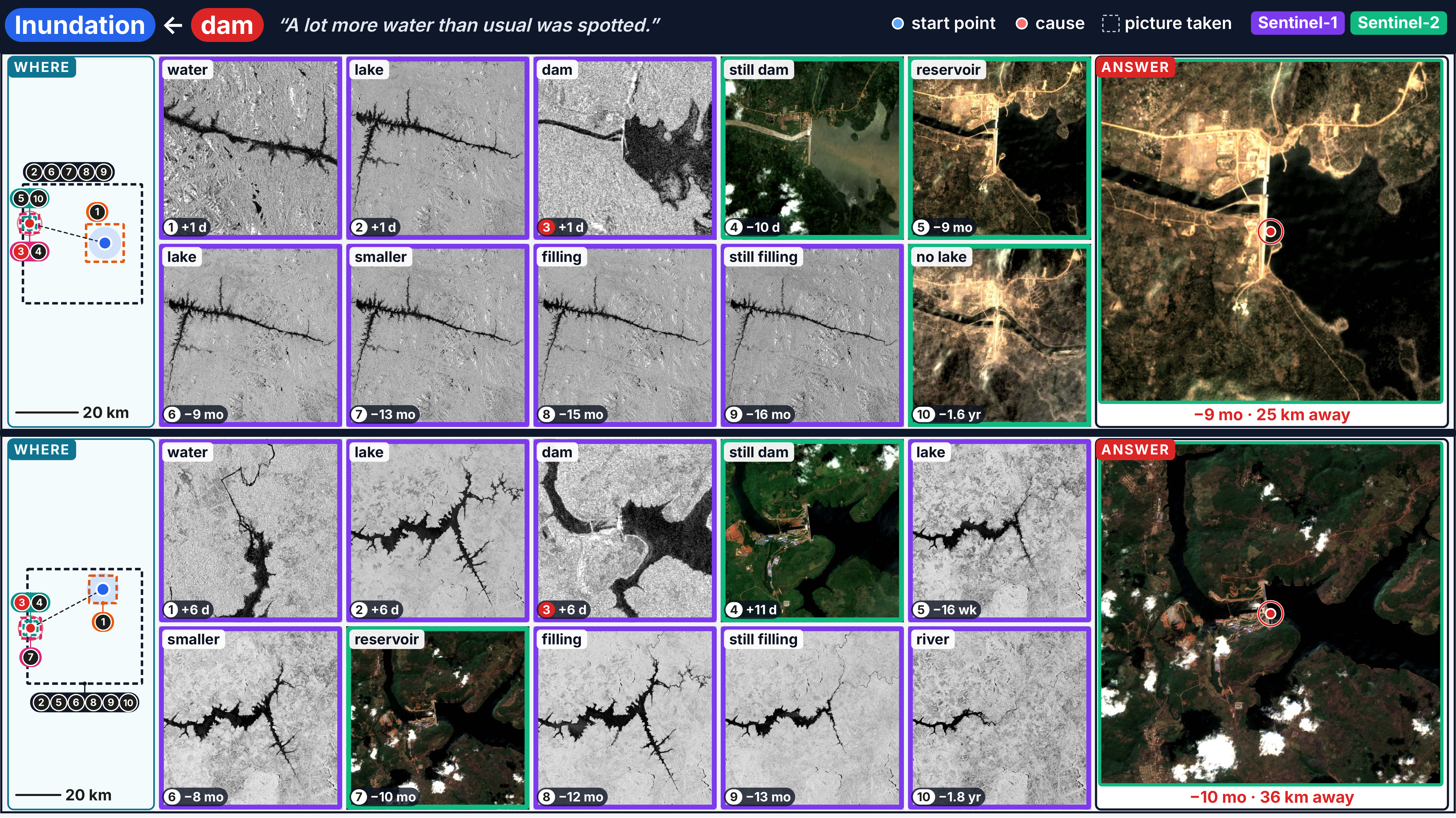}
  \caption{Inundation $\leftarrow$ dam.}
  \label{fig:supp:pair07}
  \vspace{10pt}
  \includegraphics[width=\textwidth]{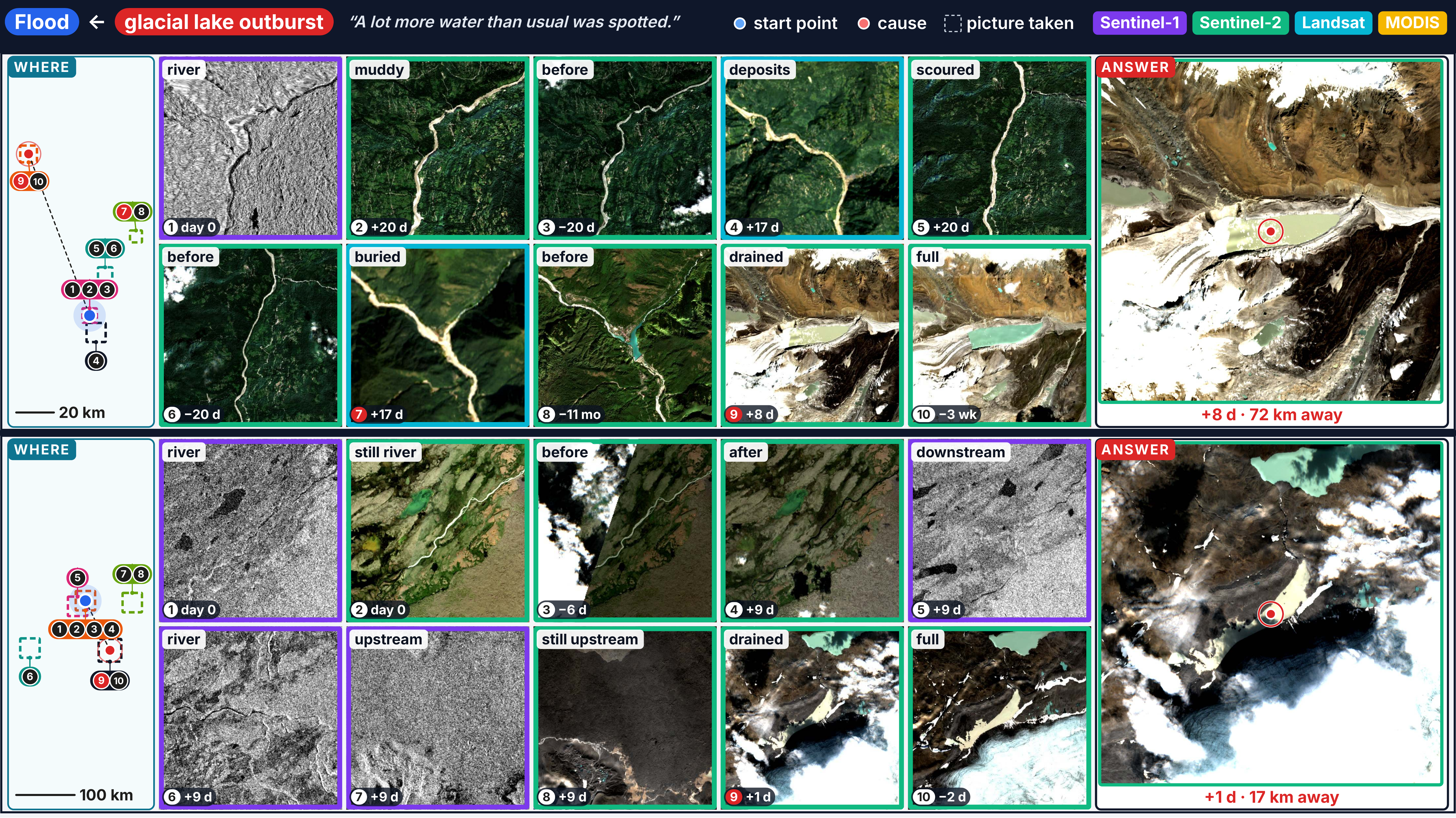}
  \caption{Flood $\leftarrow$ glacial lake outburst.}
  \label{fig:supp:pair08}
\end{figure*}

\begin{figure*}[p]
  \centering
  \includegraphics[width=\textwidth]{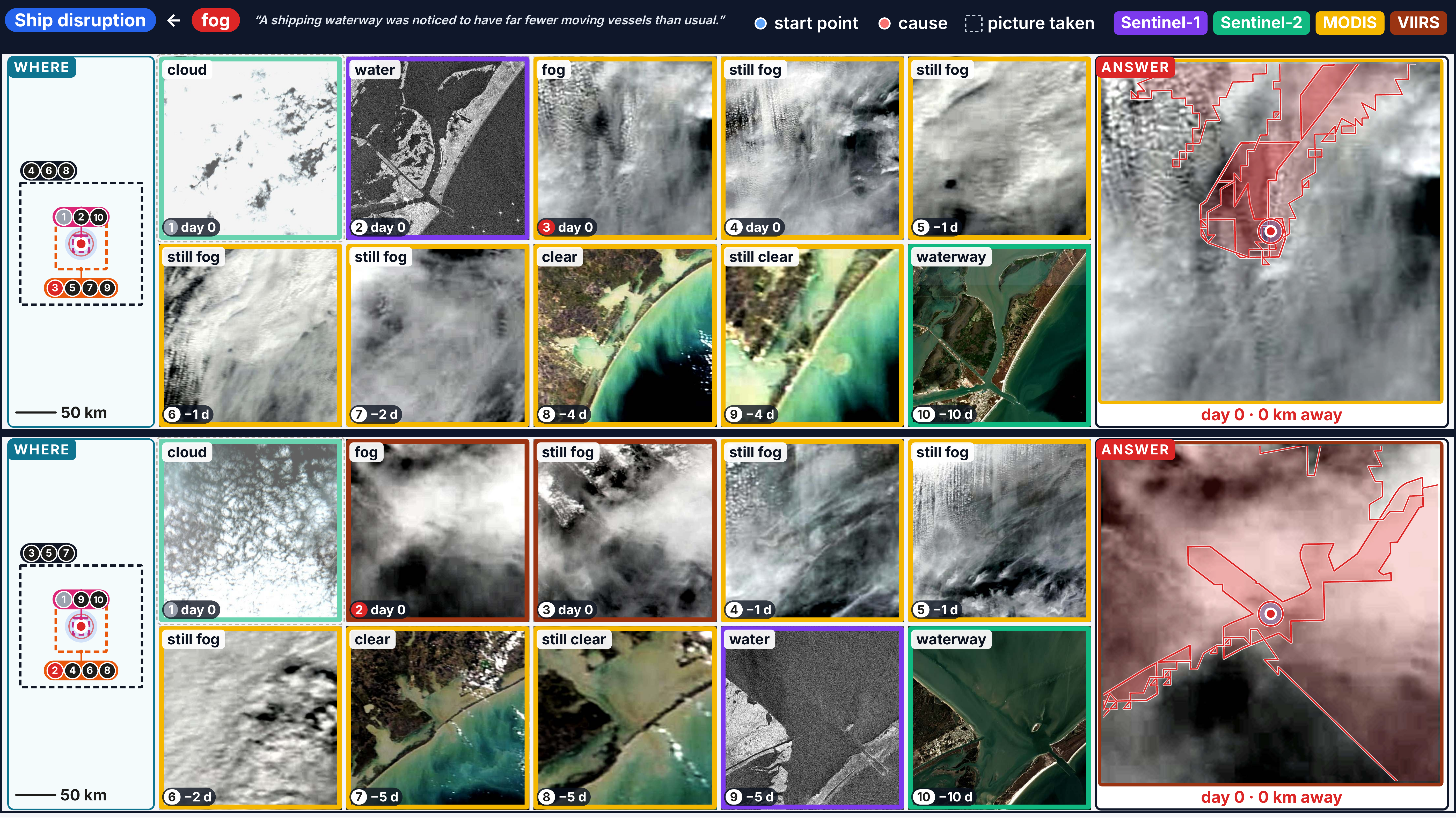}
  \caption{Ship disruption $\leftarrow$ fog.}
  \label{fig:supp:pair09}
  \vspace{10pt}
  \includegraphics[width=\textwidth]{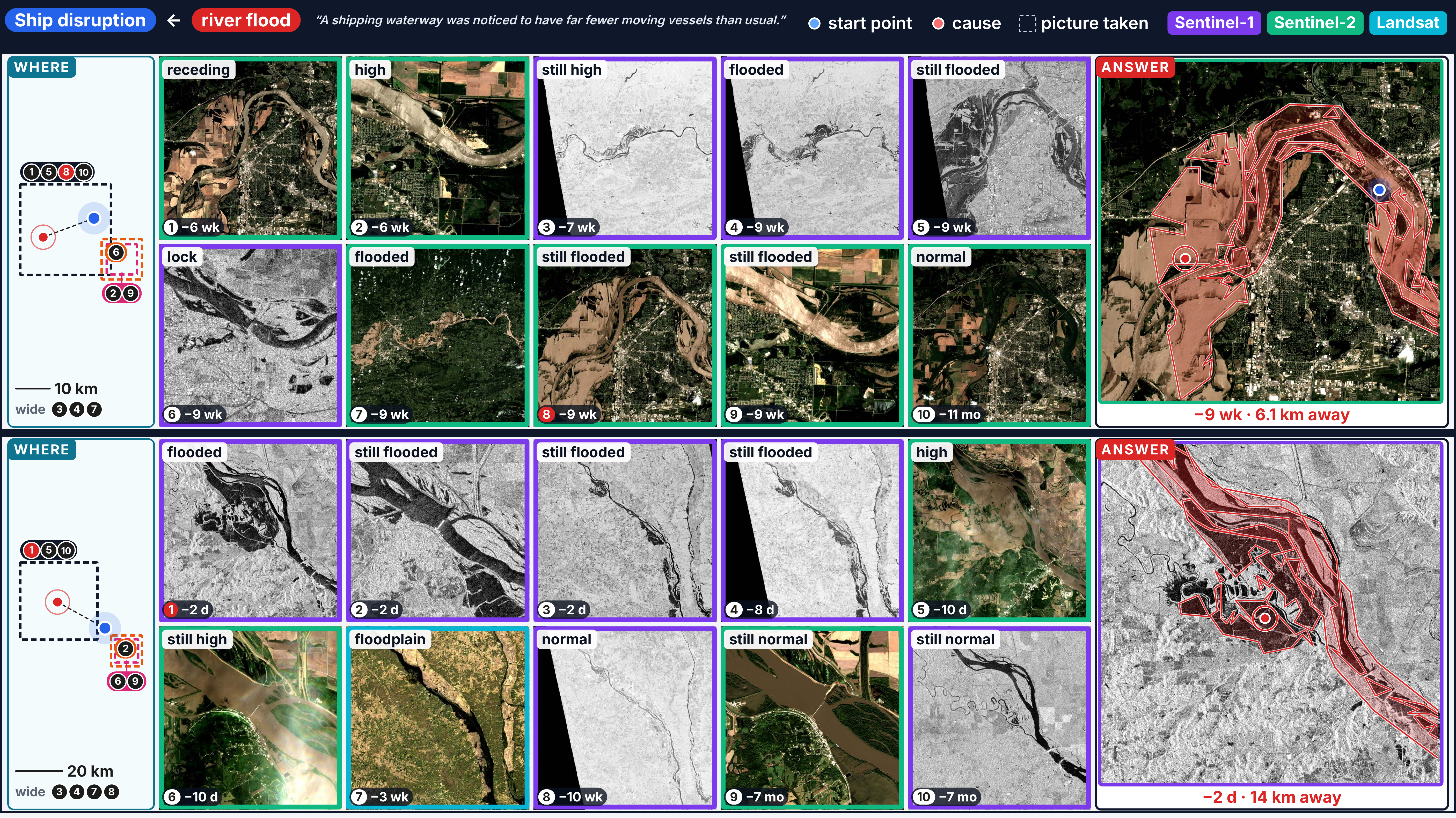}
  \caption{Ship disruption $\leftarrow$ river flood.}
  \label{fig:supp:pair10}
\end{figure*}

\begin{figure*}[p]
  \centering
  \includegraphics[width=\textwidth]{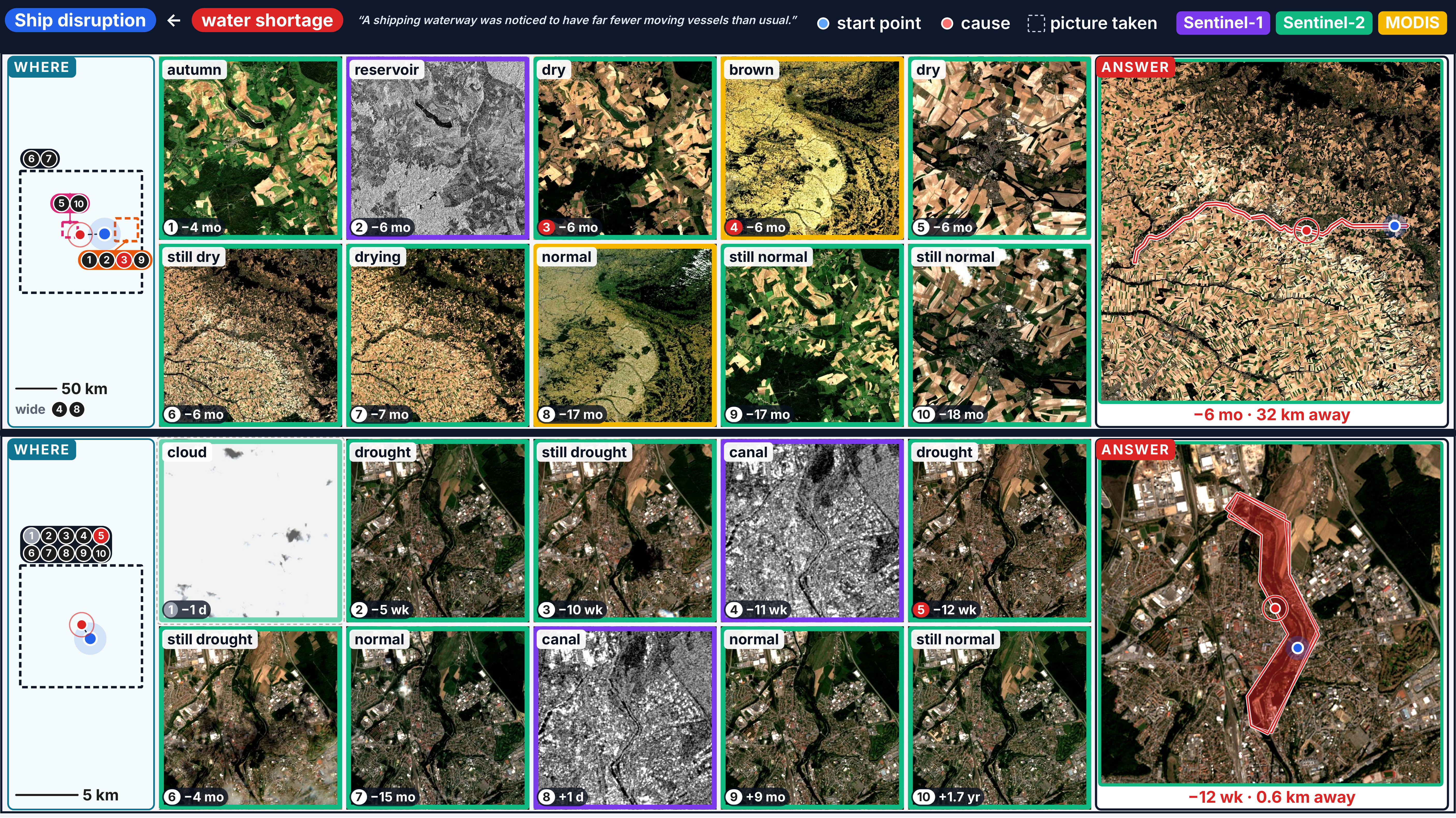}
  \caption{Ship disruption $\leftarrow$ water shortage.}
  \label{fig:supp:pair11}
  \vspace{10pt}
  \includegraphics[width=\textwidth]{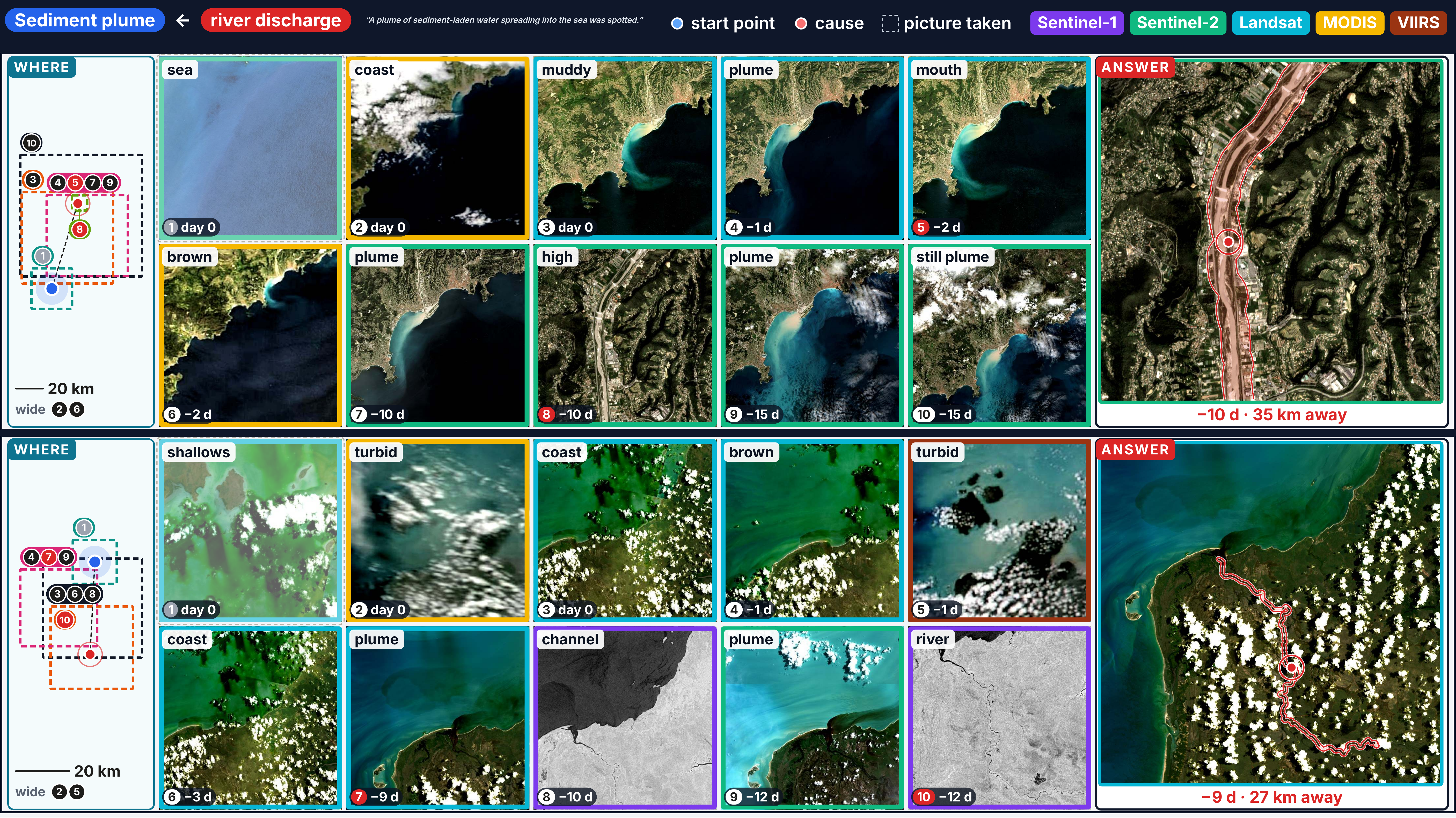}
  \caption{Sediment plume $\leftarrow$ river discharge.}
  \label{fig:supp:pair12}
\end{figure*}

\begin{figure*}[p]
  \centering
  \includegraphics[width=\textwidth]{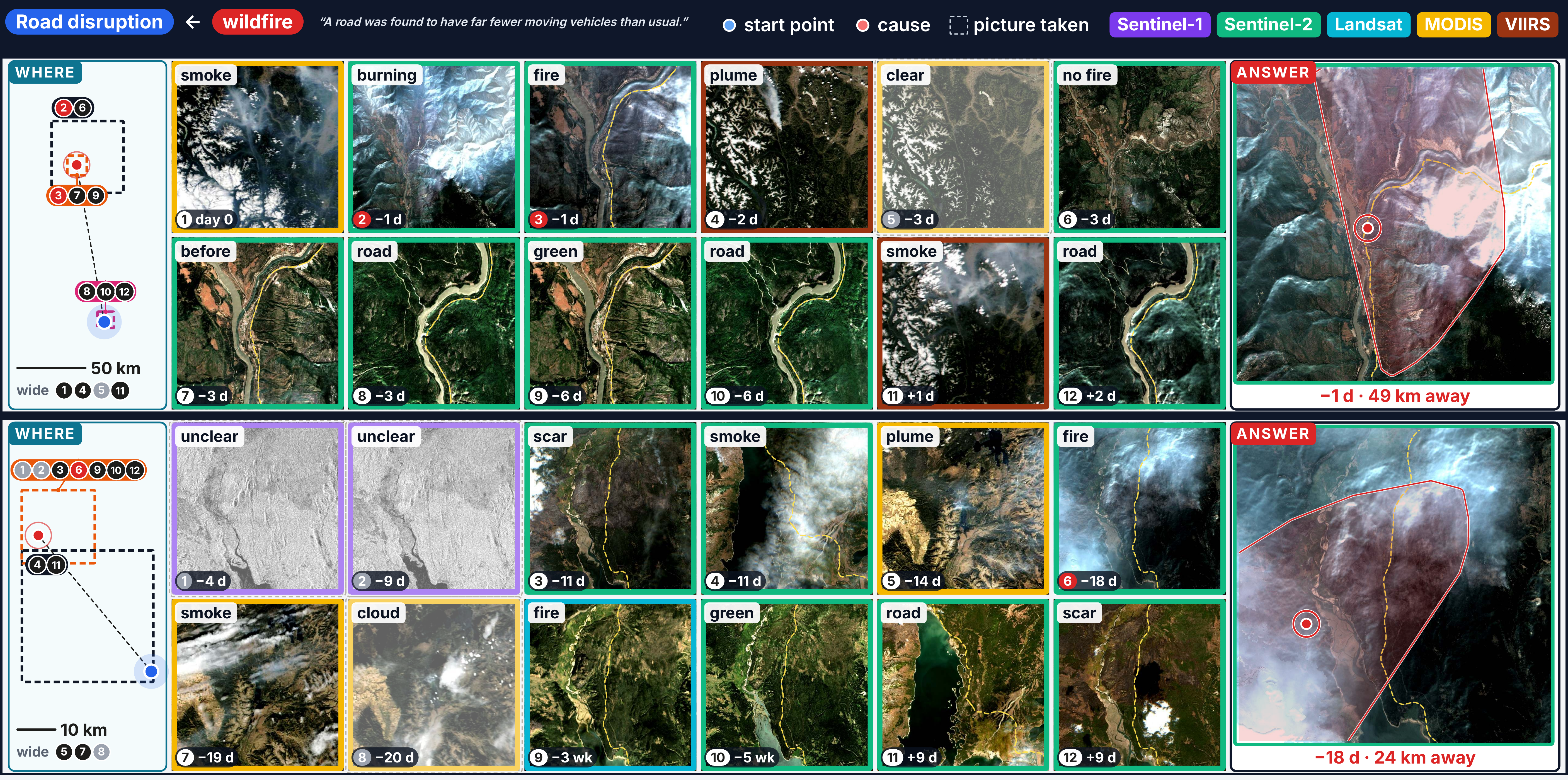}
  \caption{Road disruption $\leftarrow$ wildfire.}
  \label{fig:supp:pair13}
  \vspace{10pt}
  \includegraphics[width=\textwidth]{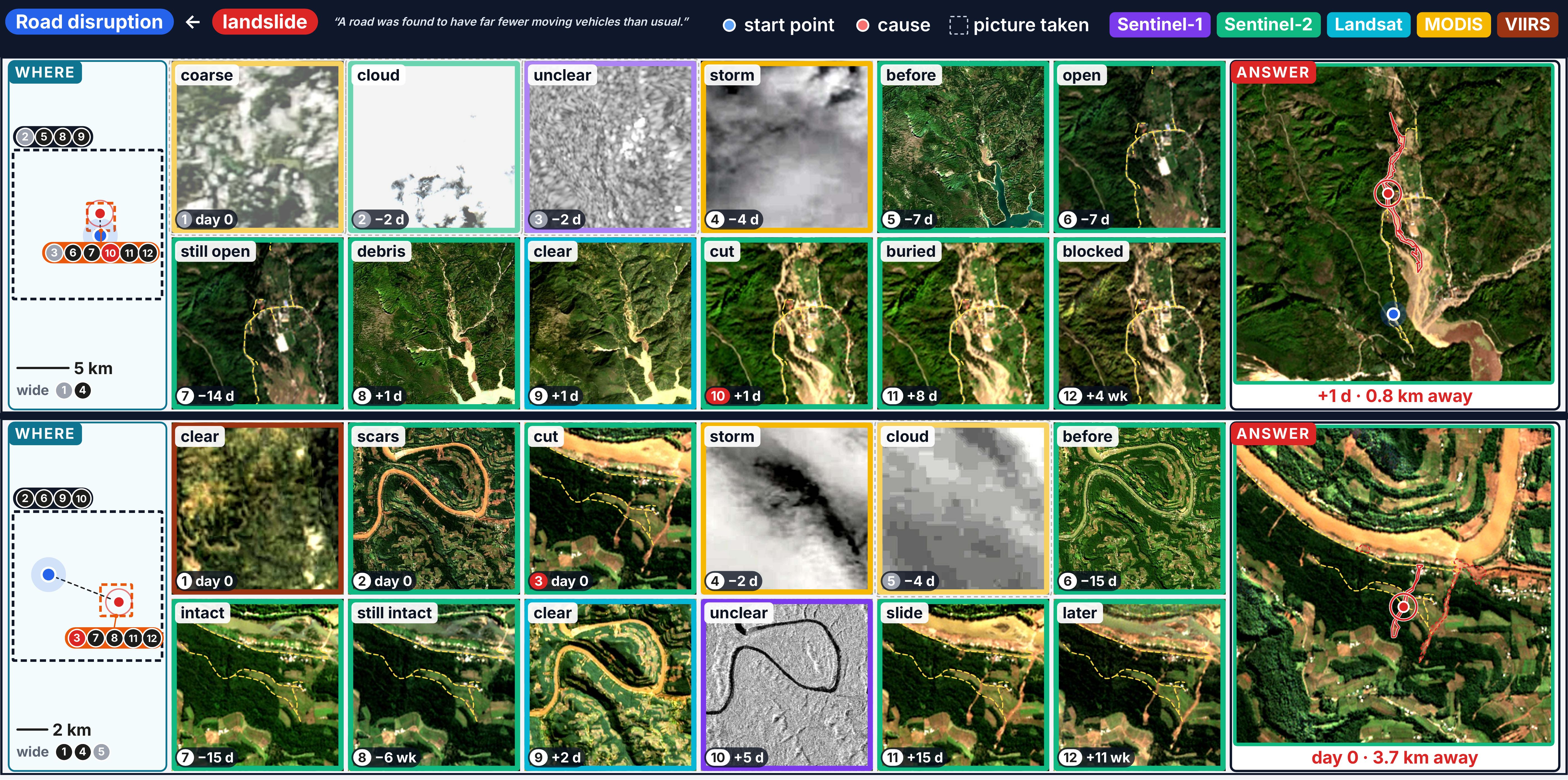}
  \caption{Road disruption $\leftarrow$ landslide.}
  \label{fig:supp:pair14}
\end{figure*}

\begin{figure*}[p]
  \centering
  \includegraphics[width=\textwidth]{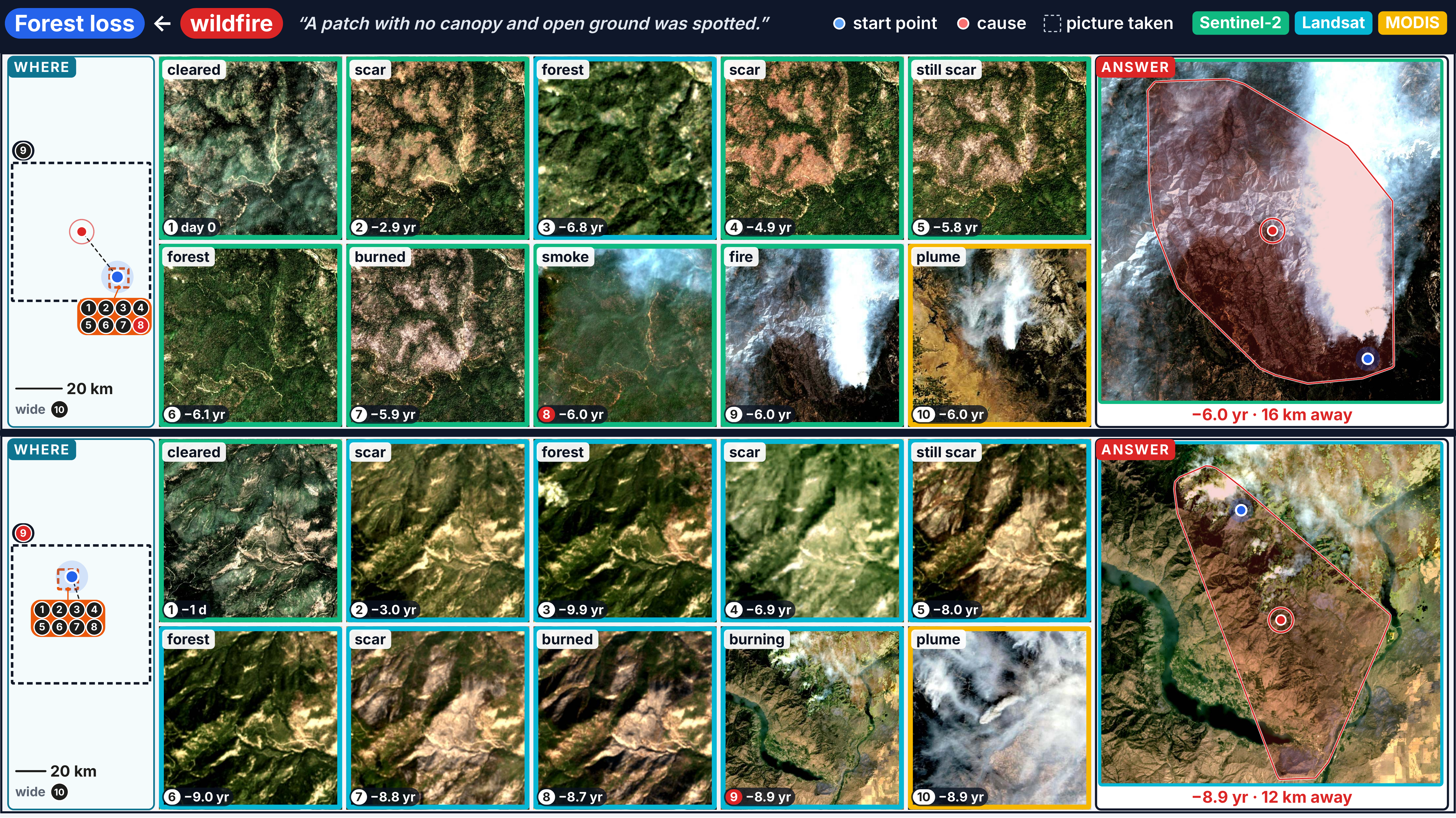}
  \caption{Forest loss $\leftarrow$ wildfire.}
  \label{fig:supp:pair15}
  \vspace{10pt}
  \includegraphics[width=\textwidth]{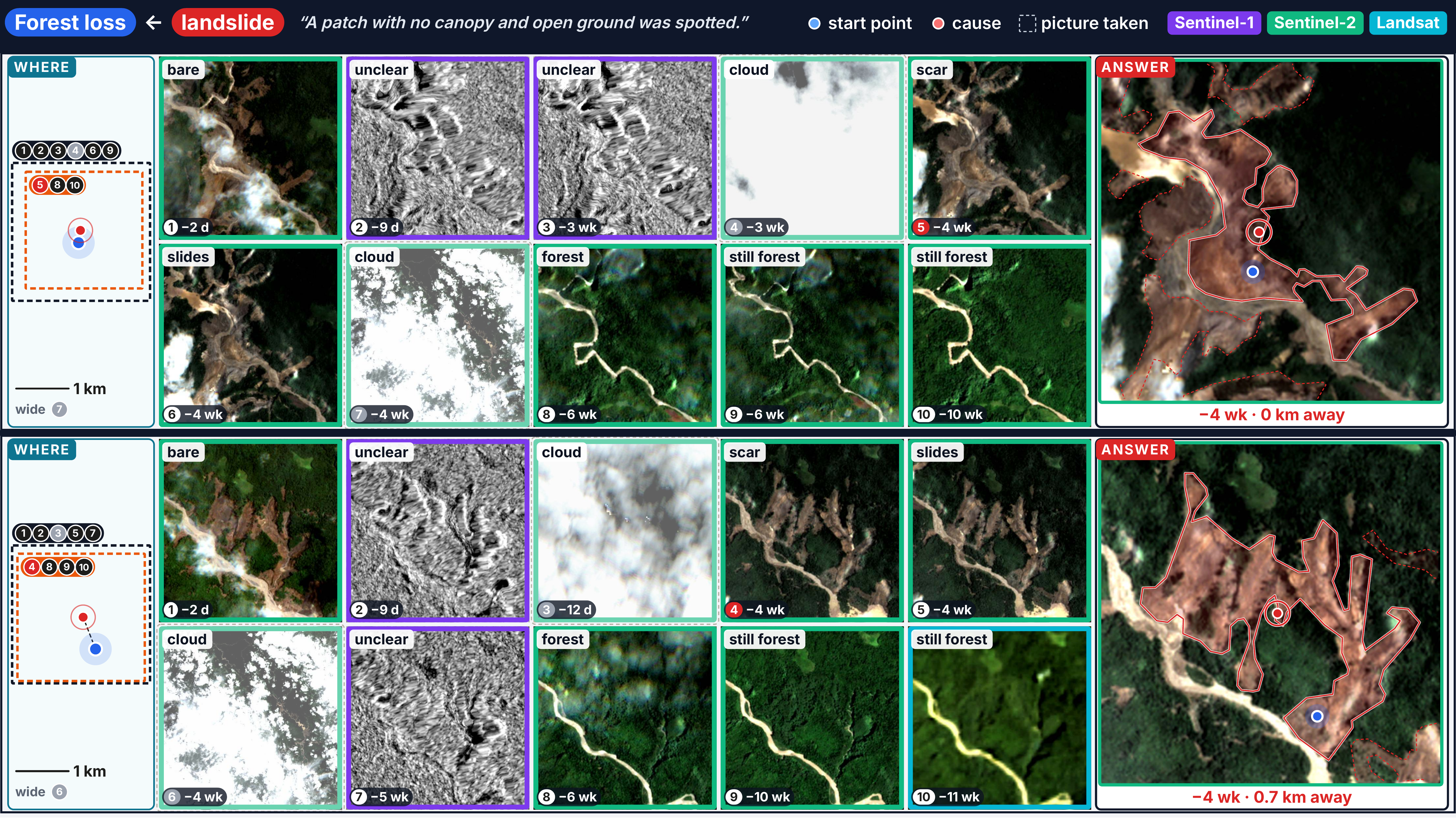}
  \caption{Forest loss $\leftarrow$ landslide.}
  \label{fig:supp:pair16}
\end{figure*}

\begin{figure*}[p]
  \centering
  \includegraphics[width=\textwidth]{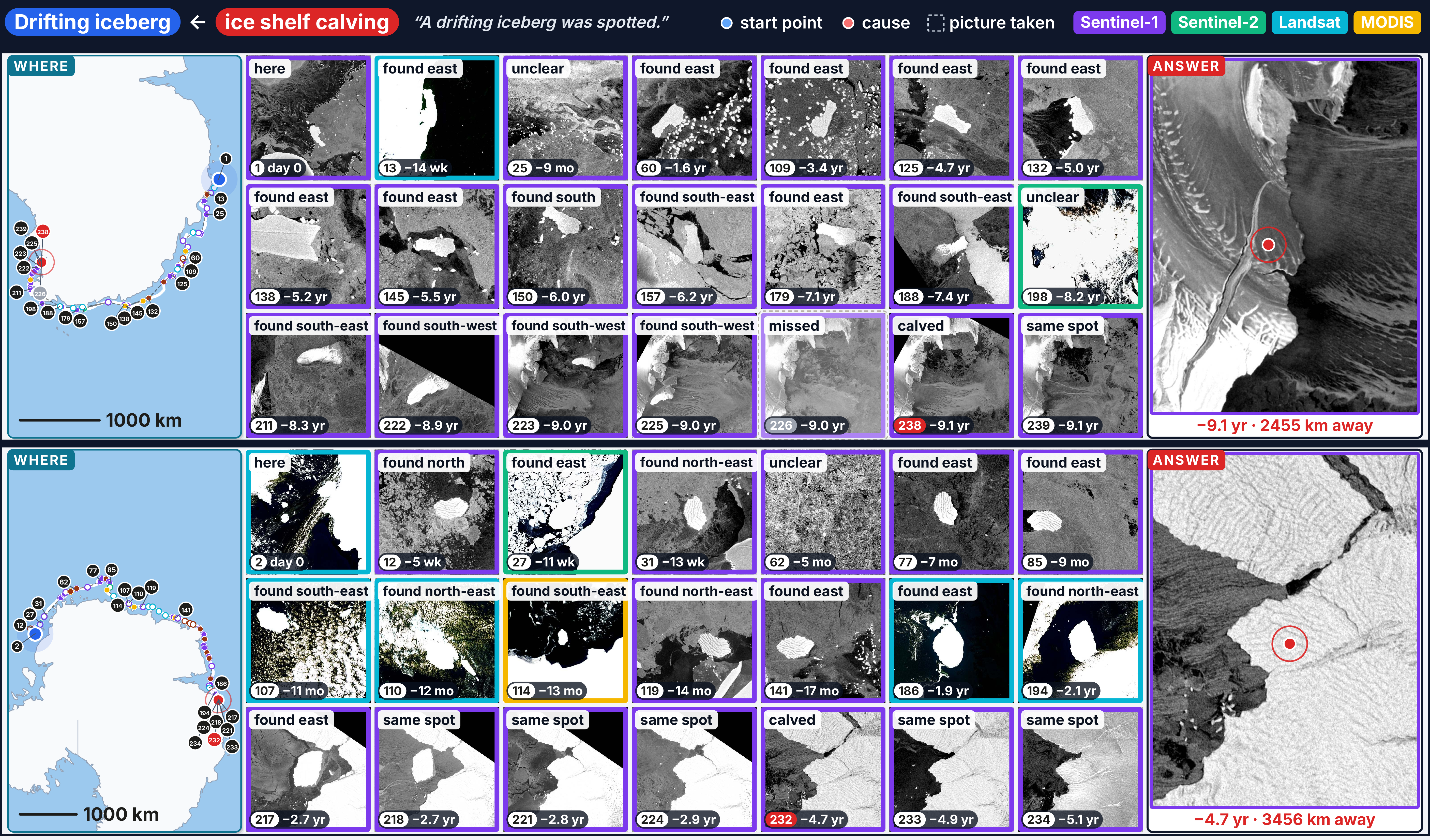}
  \caption{Drifting iceberg $\leftarrow$ ice shelf calving.}
  \label{fig:supp:pair17}
\end{figure*}

Figures~\ref{fig:supp:pair01}--\ref{fig:supp:pair17} show two test cases of each pair, in the order of Sec.~\ref{sec:supp:classes}. Each case gives the effect as the solver reads it, a selection of a search's pictures (8--21 per case, numbered in the order requested; time from day~0), where each was taken (footprints), and the answer. Grey numbers: pictures that showed nothing useful. Frame colour: sensor.

\end{document}